\documentclass[11pt,letterpaper]{article}

\usepackage[margin=1in]{geometry}
\usepackage[T1]{fontenc}
\usepackage[utf8]{inputenc}
\usepackage{newtxtext}
\usepackage{microtype}

\usepackage{amsmath}
\usepackage{amsthm}
\usepackage{mathtools}
\usepackage{nicefrac}
\usepackage{newtxmath}

\DeclareMathOperator*{\argmax}{arg\,max}
\DeclareMathOperator*{\argmin}{arg\,min}

\usepackage{xcolor}
\definecolor{linkaccent}{HTML}{7A2E2E}
\definecolor{citeaccent}{HTML}{3D4849}
\usepackage[hyphens]{url}
\usepackage[authoryear,round]{natbib}

\usepackage{graphicx}
\usepackage{booktabs}
\usepackage{caption}
\usepackage{algorithm}
\usepackage[noEnd=true,indLines=true]{algpseudocodex}
\usepackage{tikz}
\usetikzlibrary{arrows.meta,calc,positioning}

\usepackage[
  colorlinks=true,
  linkcolor=linkaccent,
  citecolor=citeaccent,
  urlcolor=linkaccent
]{hyperref}

\newtheorem{theorem}{Theorem}
\newtheorem{lemma}{Lemma}
\newtheorem{corollary}{Corollary}
\newtheorem{assumption}{Assumption}
\newtheorem{definition}{Definition}

\newtheorem{proposition}{Proposition}
\newtheorem{observation}{Observation}

\AddToHook{cmd/appendix/after}{}

\newtheorem*{reptheorem}{Theorem \ref{\repthmlabel}}
\newenvironment{repthm}[1]{\def\repthmlabel{#1}\begin{reptheorem}}{\end{reptheorem}}
\newtheorem*{repproposition}{Proposition \ref{\repthmlabel}}
\newenvironment{repprop}[1]{\def\repthmlabel{#1}\begin{repproposition}}{\end{repproposition}}
\newtheorem*{replemma}{Lemma \ref{\repthmlabel}}
\newenvironment{replem}[1]{\def\repthmlabel{#1}\begin{replemma}}{\end{replemma}}
\newtheorem*{repcorollary}{Corollary \ref{\repthmlabel}}
\newenvironment{repcor}[1]{\def\repthmlabel{#1}\begin{repcorollary}}{\end{repcorollary}}

\newcommand{\R}{\mathbb{R}}
\newcommand{\E}{\mathbb{E}}
\newcommand{\bP}{\mathbb{P}}
\newcommand{\1}{\mathbf{1}}

\newcommand{\KL}{\mathrm{KL}}
\newcommand{\TV}{\mathrm{TV}}

\newcommand{\cS}{\mathcal{S}}
\newcommand{\cA}{\mathcal{A}}

\newcommand{\cC}{\mathcal{C}}
\newcommand{\cU}{\mathcal{U}}
\newcommand{\cL}{\mathcal{L}}

\newcommand{\cE}{\mathcal{E}}

\newcommand{\minorize}{t_{\mathrm{minor}}}

\newcommand{\V}{\mathbb{V}}

\newcommand{\rob}{\mathrm{rob}}

\title{Sublinear Regret for Online Distributionally Robust Average-Reward MDPs}
\author{
  Brenden Latham \qquad Mehrdad Moharrami\\[4pt]
  \small Department of Computer Science, University of Iowa\\
  \small Iowa City, IA 52242\\
  \small \texttt{brenden-latham@uiowa.edu} \qquad \texttt{mehrdad-moharrami@uiowa.edu}
}
\date{}

\begin{document}
\maketitle

\begin{abstract}
    {We study online distributionally robust reinforcement learning in finite tabular MDPs under the infinite-horizon average-reward criterion. Despite progress under discounted objectives and with generative models, online regret guarantees for robust average-reward MDPs remain limited. We develop an online algorithm based on episodic optimism for state-action rectangular Kullback--Leibler (KL) ambiguity sets defined with a prescribed divergence radius. The main challenge is to control the worst-case planning error caused by estimating the unknown transition model from a single continuing trajectory. Under the quantitative support condition that the square of every nominal transition probability is at least eight times the KL radius, we bound this error and prove that the robust Bellman operator is a one-step span contraction. Assuming each optimistic planning problem is solved exactly, the algorithm achieves expected robust policy regret that grows sublinearly with time. We further show that no uniform Lipschitz bound exists for the KL-robust continuation values as the minimum nominal transition probability approaches zero, explaining why a quantitative support condition appears in our analysis. Finally, under known transition supports and a uniform policywise Doeblin condition, we extend the analysis to models without full support.}
\end{abstract}

\section{Introduction}
Reinforcement learning (RL) has achieved great theoretical and empirical success in simulated domains \citep{sutton2018reinforcement,mnih2015human}, yet its deployment in real-world systems is frequently held back by the fragility of learned policies to environmental perturbations or model mismatch \citep{dulacarnold2021challenges}. To address this mismatch, robust Markov decision processes (RMDPs) optimize policies against worst-case transition dynamics within a specified uncertainty set \citep{iyengar2005robust,nilim2005robust,wiesemann2013robust}. While robust RL has been studied extensively under discounted rewards \citep{panaganti2022robust,wang2024sample,shi2024distributionally}, the infinite-horizon average-reward formulation remains underexplored. Average reward measures sustained performance, such as
throughput or net operating reward, without selecting a terminal
horizon or discount factor. Without a discount factor or a fixed horizon, the effects of transition-estimation errors can persist indefinitely, and the average-reward Bellman operator is not generally a contraction in the supremum norm \citep{puterman1994markov}.

Early work on robust average-reward MDPs established Blackwell optimality, robust Bellman equations, planning methods, and asymptotically convergent model-free algorithms \citep{tewari2007bounded,wang2024robust}. Recent finite-sample guarantees for robust control and policy evaluation rely on generative-model access \citep{roch2025reduction,chen2025sample,roch2026model,xu2025finite,xu2026efficient} and therefore do not address exploration from a single continuing trajectory. Sublinear robust policy regret is known for episodic finite-horizon RMDPs \citep{lu2024interactive,he2025sample,ghosh2026orvit}, but not for the average-reward setting.

{We study precisely this online average-reward problem. The reward function is known, while the learner observes a single continuing trajectory generated by an unknown nominal transition kernel $P$. Every policy is evaluated against the worst-case transition kernel in a KL-divergence uncertainty set centered at $P$. The robust average-reward objective is
\begin{align*}
    \max_{\pi \in \Pi} \min_{Q \in \cU^P} \limsup_{T \to \infty} T^{-1} \E_{Q}^\pi \left[ \sum_{t=0}^{T-1} r(S_t, A_t) \right],
\end{align*}
subject to the state-action rectangular uncertainty set:
\begin{align*}
\cU^P
:=
\left\{
Q:
D_{\mathrm{KL}}\!\left(
Q(\cdot\mid s,a)\,\middle\|\,P(\cdot\mid s,a)
\right)
\leq\delta,
\quad
\forall(s,a)
\right\}.
\end{align*}
Our main contributions are:
\begin{itemize}
\item Under the quantitative full-support condition $\eta_P\geq\sqrt{8\delta}$, we establish a one-step span contraction for the robust and optimistic Bellman operators and obtain the expected robust policy-regret bound $\widetilde{\mathcal O}\!\left(\min\{T,\sqrt{|\cA|T/\delta}\}\right)$.

\item We obtain an expected robust optimality gap of at most $\varepsilon$ after
$\widetilde{\mathcal O}(|\cA|/(\delta\varepsilon^2))$
time steps, without access to a generative model.

\item We show that the KL-robust continuation values can become arbitrarily ill-conditioned as the nominal kernel approaches the boundary of the probability simplex, even along full-support kernels.

\item We further extend the sublinear-regret analysis beyond full support under known transition supports and a uniform policywise $(m,p)$-Doeblin condition, using a chosen $\epsilon>2$ with $\delta\leq\mathfrak p_\land^2/\epsilon$ and the uniform reference distribution.

\end{itemize}
The quantitative support condition in our main analysis reflects a genuine difficulty of online robust learning. A generative model can sample any state-action pair, while an online learner following a single trajectory can estimate only the pairs that it reaches. Finite horizons and discounting limit the temporal propagation of transition-estimation errors \citep{wang2024sample,ghosh2026orvit}. The average-reward objective has no such built-in horizon, so control of transition-estimation errors must instead come from the environment's long-run structural connectivity. As established in Theorem~\ref{main-no-Lipschitz}, full support alone is not enough: as some nominal transition probabilities approach zero, small estimation errors can be amplified arbitrarily in the KL-robust Bellman update. This motivates the stronger quantitative condition $\eta_P\geq\sqrt{8\delta}$ in our main analysis and the extension beyond full support under known transition supports and a uniform policywise $(m,p)$-Doeblin condition.

\emph{To our knowledge, we provide the first sublinear expected robust policy-regret guarantee for online average-reward RL from a single continuing trajectory.}}

\section{Related Work}
We organize the literature into robust RL, robust average-reward RL, and nominal average-reward RL.

\textbf{Robust RL.}
Foundational work developed robust dynamic programming under state-action rectangular uncertainty \citep{nilim2005robust,iyengar2005robust}. Discounted robust RL has been studied with single-trajectory, generative-model, and offline data \citep{liang2024single,wang2024sample,shi2024distributionally}. For finite-horizon online RMDPs, recent work identified support-shift hardness and established sublinear robust policy regret under structural or visitation assumptions \citep{lu2024interactive,he2025sample,ghosh2026orvit}. \citet{sun2025online} considered a distinct finite-prototype setting with regret measured under the true kernel.

\textbf{Robust average-reward RL.}
Early work established Blackwell optimality, robust Bellman equations, planning methods, and asymptotic model-free convergence \citep{tewari2007bounded,wang2024robust}. Recent work has also broadened average and Blackwell optimality theory \citep{grandclement2026beyond}. Finite-sample results rely on generative-model access and study reductions, anchoring, Halpern iteration, policy evaluation, and model-free control \citep{roch2025reduction,chen2025sample,roch2026model,xu2025finite,xu2026efficient}. Related online results instead consider realized-reward regret or prescribed nonrectangular ambiguity sets \citep{lim2016reinforcement,wang2026nonrectangular}, rather than robust policy regret with an unknown ambiguity-set center.

\textbf{Average-reward RL.}
Nominal results progress from diameter-dependent UCRL2 \citep{jaksch2010near} to model-free $\sqrt{T}$ regret \citep{zhang2023sharper} and tractable minimax-optimal regret \citep{boone2024achieving}. Under a generative model, minimax sample complexity is known for uniformly ergodic and weakly communicating MDPs \citep{wang2024optimal,zurek2024span}.

\begin{table*}[ht!]
    \centering
    \small
    \setlength{\tabcolsep}{4pt}
    \resizebox{\textwidth}{!}{\begin{tabular}{@{} l l l p{2.8cm} l l @{}}
        \toprule
        \textbf{Method} & \textbf{Obj.} & \textbf{Setting} & \textbf{Assumptions} & \textbf{Guar.} & \textbf{Bounds} \\
        \midrule
        \citet{jaksch2010near} & Nom. & On, Avg & Communicating & Regret & $\widetilde{\mathcal{O}}(D |\mathcal{S}| \sqrt{|\mathcal{A}| T})$ \\
        \citet{boone2024achieving}   & Nom. & On, Avg & Weakly Comm. & Minimax & $\widetilde{\mathcal{O}}(\sqrt{c |\mathcal{S}| |\mathcal{A}| T})$ \\
        \citet{wang2024sample} & Rob. & Gen, Disc & $\delta<\mathfrak p_\land/24$ & Fin-Samp & $\widetilde{\mathcal{O}}(|\mathcal{S}| |\mathcal{A}| (1-\gamma)^{-4} \epsilon^{-2}\mathfrak p_\land^{-3})$ \\
        \citet{shi2024distributionally} & Rob. & Off, Disc & Coverage & Fin-Samp & $\widetilde{\mathcal{O}}(|\mathcal{S}| C^*_{\text{rob}} (1-\gamma)^{-4} \epsilon^{-2}\sigma^{-2}(P^*_{\min})^{-1})$ \\
        \citet{ghosh2026orvit}         & Rob. & On, Fin-Hor & Support LB & Regret & $\widetilde{\mathcal{O}}(H^2e^{H^2}\sqrt{|\mathcal{S}||\mathcal{A}|K/P^*_{\min}}/\sigma)$ \\
        \citet{xu2025finite}    & Eval. & Gen, Avg & \raggedright Irreducible, aperiodic nominal chain & Fin-Samp & $\widetilde{\mathcal{O}}(|\mathcal{S}| |\mathcal{A}| t_{\text{mix}}^2 \epsilon^{-2}(1-\gamma)^{-2})$ \\
        \citet{chen2025sample}         & Rob. & Gen, Avg & Support LB, Uniform Ergodic, small radius & Fin-Samp & $\widetilde{\mathcal{O}}(|\mathcal{S}| |\mathcal{A}| t_{\text{minorize}}^2 \epsilon^{-2}\mathfrak{p}_{\land}^{-1})$ \\
        \citet{roch2026model}       & Rob. & Gen, Avg & All induced chains irreducible & Fin-Samp & $\widetilde{\mathcal{O}}(|\mathcal{S}| |\mathcal{A}| \mathcal{H}^2 \epsilon^{-(2+o(1))})$ \\
        \citet{sun2025online} & Nom & On, Fin-Hor & Finite comparable prototypes & Regret & $\widetilde{\mathcal{O}}(L^2\gamma\sqrt{|\mathcal{S}||\mathcal{A}|T})$ \\
        \midrule
        \textbf{Ours}                    & \textbf{Rob.} & \textbf{On, Avg} & $\eta_P\geq\sqrt{8\delta}$ & \textbf{Regret} & $\widetilde{\mathcal O}\!\left(\min\{T,\sqrt{|\cA|T/\delta}\}\right)$\\
        \bottomrule
    \end{tabular}}
    \caption{Comparison to other works in Average-Reward and Robust MDPs. Bounds show leading terms in each cited work's notation. \textit{Abbreviations: Nom.=Nominal, Rob.=Robust (Control), Eval.=Robust (Evaluation), On=Online, Off=Offline, Gen=Generative, Avg=Average, Disc=Discounted, Fin-Hor=Finite Horizon, LB=Lower Bound, Fin-Samp=Finite-Sample.}}
    \label{tab:comparison}
\end{table*}

For \citet{boone2024achieving}, $0<c\leq T^{1/5}$ and $\operatorname{sp}(h^*)\leq c$; their theorem also includes a lower-order term in $T$. For \citet{wang2024sample}, the accuracy is $\epsilon\leq1$ in sup norm for $Q^*$, and $\mathfrak p_\land$ covers positive reward and transition probabilities. In \citet{xu2025finite}, $\gamma$ is the seminorm contraction modulus. Their bounds also require restrictions on the ambiguity radius that depend on the uncertainty set. For the KL case in \citet{chen2025sample}, the radius satisfies $\delta\leq\mathfrak p_\land/(8m_\vee^2)$. The prototype comparison condition of \citet{sun2025online} compares row discrepancies within each layer.

\section{Preliminaries}
For a finite set $X$, $\Delta(X)$ denotes its probability simplex. We assume $|\cS|\geq2$; with one state and known rewards, choosing a reward-maximizing action is trivial.
An MDP is defined by a tuple $(\cS,\cA,r,Q)$, where $\cS$ and $\cA$ are finite state and action spaces, $r:\cS\times\cA\to[0,1]$ is a deterministic reward function, and $Q:\cS\times\cA\to\Delta(\cS)$ is a transition kernel. The reward function is known to the learner, whereas the transition kernel is unknown. At time $t$, after choosing action $A_t$ in state $S_t$, the learner receives $R_t=r(S_t,A_t)$. Let $\Pi$ denote the set of stationary policies $\pi:\cS\to\Delta(\cA)$. For $Q$ and $\pi\in\Pi$, define the induced Markov kernel
\begin{align*}
    Q_\pi(s'\mid s)
    :=
    \sum_{a\in\cA}\pi(a\mid s)Q(s'\mid s,a).
\end{align*}
The long-run average reward starting from $s$ is
\begin{align}
\label{eq:average_reward}
    g_Q^\pi(s)
    :=
    \limsup_{T\to\infty}
    \frac{1}{T}
    \E_Q^\pi\left[
        \sum_{t=0}^{T-1}r(S_t,A_t)
        \,\middle|\,S_0=s
    \right].
\end{align}

A Markov kernel $K$ on $\cS$ is uniformly ergodic if it has a stationary distribution $\mu_K$ such that
\begin{align*}
    \max_{s\in\cS}
    \left\|K^n(s,\cdot)-\mu_K\right\|_{\mathrm{TV}}
    \longrightarrow 0.
\end{align*}
Here $n$ counts transitions and $K^n$ is the $n$-step transition kernel; the limit is as $n\to\infty$.
For finite $\cS$, this is equivalent to an $(m,p)$-Doeblin condition: there exist $m\geq1$, $p\in(0,1]$, and $\psi\in\Delta(\cS)$ such that
\begin{align*}
    K^m(s,\cdot)\geq p\psi(\cdot),
    \qquad \forall s\in\cS.
\end{align*}
Define the minorization time of $K$ by
\begin{align*}
    \minorize(K)
    \!:=\!
    \inf\!\left\{
    \frac{m}{p}:
    K \text{ is $(m,p)$-Doeblin}
    \right\},\!\quad \inf\varnothing\!:=\!\infty.
\end{align*}
We define
\(
   \mathcal M
    :=
    \left\{
    Q:
    \sup_{\pi\in\Pi}\minorize(Q_\pi)<\infty
    \right\}.
\)
For a transition kernel $Q$, $(s,a)\in\cS\times\cA$, and $\delta>0$, define
\begin{align*}
    \cU_{s,a}^Q(\delta)
    &:=
    \left\{
    q\in\Delta(\cS):
    D_{\mathrm{KL}}\!\left(
    q\middle\|Q(\cdot\mid s,a)
    \right)
    \leq\delta
    \right\},\\
    \cU^Q(\delta)
    &:=
    \left\{
    \widetilde Q:
    \widetilde Q(\cdot\mid s,a)\in\cU_{s,a}^Q(\delta)
    \text{ for every }(s,a)
    \right\}.
\end{align*}
We use $\cU^Q:=\cU^Q(\delta)$ when $\delta$ is fixed. Such ambiguity sets are called state-action rectangular.
The learner observes a single continuing trajectory generated by an unknown nominal kernel $P$. To account for model mismatch at deployment, policies are evaluated against transition kernels $\widetilde Q\in\cU^P$. For a transition kernel $Q$, let
\(
    \eta_Q
    := \!
    {\min}_{s,s'\in\cS,\ a\in\cA}
    Q(s'\mid s,a).
\)

\begin{assumption}
\label{strong_assumption}
The nominal kernel satisfies
\(
    \eta_P\geq\sqrt{8\delta}.
\)
\end{assumption}

Define
\(
\overline{\mathcal M}
:=
\left\{
Q:\eta_Q\geq\sqrt{8\delta}
\right\}.
\) We have the following.

\begin{proposition}
\label{prop:Mbar-properties}
For every $Q\in\overline{\mathcal M}$ and $\pi\in\Pi$, the induced kernel $Q_\pi$ is $(1,|\cS|\eta_Q)$-Doeblin with minorization measure $\psi=\operatorname{Unif}(\cS)$. Consequently,
\begin{align*}
    \minorize(Q_\pi)
    \leq
    \frac{1}{|\cS|\eta_Q}.
\end{align*}
In particular, $\overline{\mathcal M}\subseteq\mathcal M$. Moreover, setting $\underline \eta_Q := \eta_Q - \sqrt{\delta/2}$, every $\widetilde Q \in \cU^Q$ satisfies $\eta_{\widetilde Q} \geq \underline \eta_Q \geq \frac{3}{4} \eta_Q > 0$, and hence
\begin{align*}
    \minorize(\widetilde Q_\pi) \leq \frac{1}{|\cS|\underline \eta_Q} \leq \frac{4}{3|\cS|\eta_Q}.
\end{align*}
\end{proposition}
Consequently, for every $Q\in\overline{\mathcal M}$, $\widetilde Q\in\cU^Q$, and $\pi\in\Pi$, the limit in \eqref{eq:average_reward} exists and is independent of the initial state; we denote it by $g_{\widetilde Q}^\pi$.  For $Q\in\overline{\mathcal M}$, define the robust gain and optimal robust gain by
\begin{align*}
    g_{\rob}^{\pi}(Q)
    &:=
    \min_{\widetilde Q\in\cU^Q}
    g_{\widetilde Q}^{\pi},
    &
    g_{\rob}^{*}(Q)
    &:=
    \max_{\pi\in\Pi}
    g_{\rob}^{\pi}(Q).
\end{align*}
The learner's objective is  $g_{\rob}^{*}(P)$. For $u\in\R^{\cS}$, define
\begin{align*}
    \sigma_{s,a}^Q(u)
    &:=
    \min_{q\in\cU_{s,a}^Q(\delta)}
    q^\top u,\\
    \cL_Q^{\rob}u(s)
    &:=
    \max_{a\in\cA}
    \left\{
    r(s,a)+\sigma_{s,a}^Q(u)
    \right\}.
\end{align*}
The optimal gain and a corresponding bias function satisfy
\begin{align*}
    g_{\rob}^{*}(Q)\mathbf 1+h_Q^*
    =
    \cL_Q^{\rob}h_Q^*.
\end{align*}
To measure the learner's performance, we analyze robust policy regret and the realized robust-benchmark shortfall:
\begin{align*}
    &\operatorname{Reg}(T)
    :=
    \sum_{t=0}^{T-1}
    \left(
    g_{\rob}^{*}(P)-g_{\rob}^{\pi_t}(P)
    \right),
    &
    &\widehat{\operatorname{Reg}}(T)
    :=
    Tg_{\rob}^{*}(P)
    -
    \sum_{t=0}^{T-1}R_t,
\end{align*}
where $\pi_t\in\Pi$ denotes the stationary policy used at time $t$.

To encourage exploration, the learner acts optimistically over a confidence set around an empirical estimate of $P$. We use a visitation-doubling rule with an initial threshold of two visits. Let $N_{k-1}(s,a)$ denote the number of visits to $(s,a)$ before episode $k$, with $N_0(s,a)=0$, and let $n_k(s,a)$ denote its running number of visits during episode $k$. Episode $k$ ends at the first time when, for some $(s,a)$,
\(
    N_{k-1}(s,a)+n_k(s,a)
    \geq
    \max\left\{
    2,2N_{k-1}(s,a)
    \right\}.
\)
At termination, set
\begin{align*}
    N_k(s,a)
    :=
    N_{k-1}(s,a)+n_k(s,a),
    \qquad
    \tau_k
    :=
    \sum_{s,a}n_k(s,a).
\end{align*}
\begin{proposition}
\label{Kmax}
For every horizon $T \geq 1$, the number of episodes $K(T)$ that start before time $T$ satisfies
\begin{align*}
    K(T) \leq K_{\max}(T) := 1 + |\cS||\cA|\lceil \log_2(2T) \rceil
\end{align*}
\end{proposition}
Let $N_k(s,a,s')$ denote the cumulative number of observed transitions $(s,a,s')$ through episode $k$. The empirical kernel used during episode $k$ is
\begin{align*}
\widehat P_{k-1}(\cdot\mid s,a)
:=
\begin{cases}
\dfrac{N_{k-1}(s,a,\cdot)}{N_{k-1}(s,a)},
& N_{k-1}(s,a)>0,\\
\operatorname{Unif}(\cS),
& \text{otherwise}.
\end{cases}
\end{align*}
For $|\cS| \geq 2$ and $\alpha\in(0,1)$ let
$C_\alpha:=|\cS||\cA|(2^{|\cS|}-2)/\alpha$.
For an integer $n\geq0$, let $\bar n:=\max\{1,n\}$ and define
\begin{align*}
\beta_\alpha(n)
:=
\min\left\{
2,\
\sqrt{2\log\bigl(C_\alpha\,\bar n(\bar n+1)\bigr)\big/\bar n}
\right\}.
\end{align*}
\begin{lemma}
\label{lem:kernel-concentration}
For every $\alpha\in(0,1)$, with probability at least $1-\alpha$, simultaneously for all $(s,a)$ and episodes $k$,
\begin{align*}
    &\left\|
    \widehat P_{k-1}(\cdot\mid s,a)
    -
    P(\cdot\mid s,a)
    \right\|_1
    \leq
    \beta_k'(s,a),\\
    &\beta'_k(s,a) :=\beta_\alpha\bigl(N_{k-1}(s,a)\bigr)
        \end{align*}
        \end{lemma}
\section{Algorithm}
\begin{algorithm}[htbp]
\caption{Online Robust Extended Value Iteration}
\label{alg:online-robust-evi}
\begin{algorithmic}[1]
\State \textbf{Input:} time horizon $T$, confidence level
$\alpha$, robustness radius $\delta$, initial state $S_0$,
and reference state $s_\circ$
\State Set $t=0$ and $k=1$ and initialize $N_0(s,a)=0$ and $N_0(s,a,s')=0$
for all $(s,a,s')$
\While{$t<T$}
    \State Set $t_k=t$; initialize $n_k(s,a)=0$ and $n_k(s,a,s')=0$ for all $(s,a,s')$
    \State Construct $\widehat P_{k-1}$, $\beta'_k$, and $\cC_k$
    \If{$\cC_k=\varnothing$}
        \State Choose any deterministic stationary policy $\pi_k$
\State Set $g_k=0$ and $h_k=\mathbf0$
    \Else
        \State Define $\cL_k$; solve $g_k\1+h_k=\cL_kh_k$, $h_k(s_\circ)\!=\!0$
        \State Extract an optimistic kernel $Q_k$ and policy $\pi_k$
    \EndIf
    \newcommand{\DoKeyword}{\textbf{do}}
    \algrenewcommand\algorithmicdo{}
    \While{\parbox[t]{\dimexpr\linewidth-5em\relax}{
        $t<T$ and $N_{k-1}(s,a)+n_k(s,a) < \max\{2,2N_{k-1}(s,a)\}$ for all $(s,a)$ \DoKeyword
        }}
        \let\algorithmicdo\DoKeyword
        \State Play $A_t=\pi_k(S_t)$
        \State Observe $(R_t,S_{t+1})$
        \State Increment $n_k(S_t,A_t)$ and $n_k(S_t,A_t,S_{t+1})$
        \State Set $t\gets t+1$
    \EndWhile
    \State Set $N_k(s,a)=N_{k-1}(s,a)+n_k(s,a)$ for all $(s,a)$
    \State Set $N_k(s,a,s')=N_{k-1}(s,a,s')+n_k(s,a,s')$ for all $(s,a,s')$
    \State Set $k\gets k+1$
\EndWhile
\end{algorithmic}
\end{algorithm}
{ At the beginning of episode $k$, Algorithm~\ref{alg:online-robust-evi}
constructs the empirical kernel $\widehat P_{k-1}$ and the confidence set
\begin{gather*}
\cC_k
:=
\Bigl\{
Q\in\overline{\mathcal M}\!:\!
\left\|
Q(\cdot\mid s,a)-\widehat P_{k-1}(\cdot\mid s,a)
\right\|_1
\!\!\leq\beta_k'(s,a), \
\text{for all }(s,a)
\Bigr\}.
\end{gather*}
For $\cC_k\neq\varnothing$, define
\begin{align*}
\cL_k u(s)
:=
\max_{Q\in\cC_k}\cL_Q^\rob u(s).
\end{align*}
The algorithm computes $g_k\in\R$ and $h_k\in\R^{\cS}$ satisfying
\begin{align*}
g_k\1+h_k=\cL_kh_k,
\qquad
h_k(s_\circ)=0.
\end{align*}
By compactness and state-action rectangularity of $\cC_k$, there exists
$Q_k\in\cC_k$ such that
\begin{align*}
\sigma_{s,a}^{Q_k}(h_k)
=
\max_{Q\in\cC_k}\sigma_{s,a}^{Q}(h_k),
\qquad
\forall(s,a).
\end{align*}
Hence, $\cL_kh_k=\cL_{Q_k}^\rob h_k$. The algorithm then selects policy $\pi_k$ satisfying
\begin{align*}
\pi_k(s)
\in
\argmax_{a\in\cA}
\left\{
r(s,a)+\sigma_{s,a}^{Q_k}(h_k)
\right\}
\end{align*}
and follows $\pi_k$ throughout episode $k$ while updating the visitation
counts. If $\cC_k=\varnothing$, the algorithm uses any deterministic stationary policy. Set $g_k=0$ and $h_k=\mathbf0$ in this case. On the simultaneous confidence event of Lemma~\ref{lem:kernel-concentration}, $P\in\cC_k$ for every $k$, so this case does not occur in the regret analysis.}
\subsection{Robust Bellman operators}
{We now formalize the robust Bellman operator used by the algorithm. Although supremum-norm contraction is standard in discounted MDPs, average-reward analysis relies on the span seminorm. Any two nominal rows of $Q$ share mass at least $|\cS|\eta_Q$, while each adversarial row is within total variation $\sqrt{\delta/2}$ of its nominal center. Their overlap is therefore at least $|\cS|\eta_Q-\sqrt{2\delta}$, yielding the following span contraction.

\begin{theorem}
\label{thm:robust-bellman-fixed-point}
For every $Q\in\overline{\mathcal M}$ and $u,v\in\R^{\cS}$,
\begin{align*}
    &\gamma_Q:=|\cS|\eta_Q-\sqrt{2\delta}\in(0,1], \\
    &\operatorname{span}(\cL_Q^\rob u-\cL_Q^\rob v)\leq(1-\gamma_Q)\operatorname{span}(u-v).
\end{align*}
Consequently, $\cL_Q^\rob$ admits a unique additive
eigenvalue $g_\rob^*(Q)$ and a bias function $h_Q^*$,
unique up to an additive constant, satisfying
\(g_\rob^*(Q)\1+h_Q^*
    =
    \cL_Q^\rob h_Q^*.
\)
Moreover,
\begin{align*}
    &\operatorname{span}(h_Q^*)\leq\frac{\operatorname{span}(r_{\max})}{\gamma_Q}\leq\frac{1}{|\cS|\sqrt{2\delta}},\\
    &r_{\max}(s):=\max_{a\in\cA}r(s,a).
\end{align*}
Any deterministic stationary policy that selects an action attaining
the maximum in $\cL_Q^\rob h_Q^*$ at every state is robust-optimal.
\end{theorem}
The scalar $g_\rob^*(Q)$ is the optimal robust average reward under $Q$, while $h_Q^*$ is the associated bias function. The bound on
$\operatorname{span}(h_Q^*)$ controls transient terms in the regret analysis.

Since every center considered by $\cL_k$ satisfies the same coordinate lower bound, the same overlap argument gives span contraction for the extended operator.

\begin{proposition}
\label{prop:extenden_robust_bellman_op}
For $\cC_k \not= \emptyset$, set $\underline \eta_k := \min_{Q \in \cC_k}\eta_Q$ and $\gamma_k := |\cS|\underline \eta_k - \sqrt{2\delta} \in (0,1)$, so that $\gamma_k \geq \gamma_\delta := |\cS|\sqrt{2\delta}$. Then
\begin{align*}
    \operatorname{span}(\cL_k u - \cL_k v) \leq (1-\gamma_k)\operatorname{span}(u-v).
\end{align*}
Consequently, $\cL_k$ admits a unique additive eigenvalue $g_k$
and a bias function $h_k$, unique up to an additive constant,
satisfying
\begin{align*}
    g_k \1 + h_k = \cL_k h_k, \qquad \operatorname{span}(h_k) \leq \frac{1}{|\cS|\sqrt{2\delta}}
\end{align*}
\end{proposition}
To establish optimism, we use the following standard comparison
principle.

\begin{proposition}
\label{prop:gain-comparison}
Let $\cL,\cL':\R^{\cS}\to\R^{\cS}$ be operators, and suppose
$\cL$ is monotone and additively homogeneous.
Suppose they admit additive eigenpairs
\(
g\1+h=\cL h
\)
and
\(
g'\1+h'=\cL'h'.
\)
If $\cL u\geq\cL'u$ componentwise for every
$u\in\R^{\cS}$, then $g\geq g'$.
\end{proposition}

Let $g_\rob^*:=g_\rob^*(P)$. When $\cC_k\neq\varnothing$,
$\cL_kh_k=\cL_{Q_k}^\rob h_k$, and hence
$g_k=g_\rob^*(Q_k)$. Moreover, on the event $P\in\cC_k$,
\(
\cL_k u\geq\cL_P^\rob u
\)
componentwise for every $u\in\R^{\cS}$. The comparison principle gives the following optimism guarantee.

\begin{corollary}
\label{cor:optimism}
On the event $P\in\cC_k$, $g_k \geq g_\rob^*$.
\end{corollary}
}
\subsection{Computability}\label{sec:computability}
{
The regret analysis assumes exact planning only for simplicity. Starting from $v^{(0)}=0$,
normalized relative value iteration
\[
v^{(n+1)}
=
\cL_kv^{(n)}-(\cL_kv^{(n)})(s_\circ)\1
\]
satisfies
\(
\operatorname{span}(v^{(n)}-h_k)
\leq
{(1-\gamma_\delta)^n}/{\gamma_\delta}.
\)
Hence, span error at most $\varepsilon$ is guaranteed by
$O\bigl(\gamma_\delta^{-1}
\log\!\frac{1}{\gamma_\delta\varepsilon}\bigr)$ iterations.
Under Assumption~\ref{strong_assumption}, with exact Bellman evaluations and exact greedy policy
selection, stopping normalized relative value iteration from zero
at $\operatorname{span}(\cL_kv-v)\leq\varepsilon_{\mathrm{pl}}$
adds at most $T\varepsilon_{\mathrm{pl}}$ to the expected robust
policy-regret upper bound in
Theorem~\ref{thm:robust-regret-upper}.
Thus $\varepsilon_{\mathrm{pl}}=1/T$ adds at most one.
The contraction estimate above gives
$O(\gamma_\delta^{-1}\log(T/\gamma_\delta))$ iterations,
each requiring $|\cS||\cA|$ row optimizations of the form
described below. See the planning accuracy argument in Appendix~\ref{app:regret-proofs}, page~\pageref{app:planning-accuracy}.

Each Bellman update also requires evaluating a worst-case expectation
over a KL ball. For $q\in\Delta(\cS)$ with full support,
$u\in\R^{\cS}$, and $\delta>0$, define
\begin{align*}
\sigma_\delta(q,u)
:=
\min_{p\in\Delta(\cS)}
\left\{
p^\top u:
D_{\KL}(p\|q)\leq\delta
\right\}.
\end{align*}
Since $p=q$ is strictly feasible, Slater's condition yields the
following one-dimensional dual representation.
\begin{proposition}
\label{prop:strong-duality}
It holds that
\begin{align*}
\sigma_\delta(q,u)
=
\sup_{\lambda>0}
\left\{
-\lambda\delta
-\lambda\log\left(
\sum_j q_j e^{-u_j/\lambda}
\right)
\right\}.
\end{align*}
\end{proposition}
The limiting value at $\lambda=0$ is $\min_i u_i$, so the supremum also covers constant value iterates.

If $u$ is nonconstant and $q_i\geq\sqrt{8\delta}$ for every $i$,
the supremum is attained at a unique $\lambda^*>0$. The corresponding
worst-case distribution is
\begin{align*}
p_i^*
=
\frac{q_i e^{-u_i/\lambda^*}}
{\sum_{j\in\cS}q_j e^{-u_j/\lambda^*}}.
\end{align*}
For each $(s,a)$, define the row confidence set
\(
\cC_k(s,a)
:=
\left\{
Q(\cdot\mid s,a):
Q\in\cC_k
\right\}.
\)
For $\cC_k\neq\varnothing$, interchanging the maximizations and using
that $-\log$ is decreasing gives,
\begin{align*}
\max_{Q\in\cC_k}\sigma_{s,a}^Q(u)
=
\sup_{\lambda>0}
\bigl\{
-\lambda\delta
-\lambda\log\bigl(
\min_{q\in\cC_k(s,a)}
\sum_j q_j e^{-u_j/\lambda}
\bigr)
\bigr\}.
\end{align*}
For fixed $\lambda$, the inner objective is linear in $q$ and $\cC_k(s,a)$ is a polytope, so the inner problem is a linear program. Thus, the optimistic robust expectation in each Bellman update reduces to a one-dimensional supremum whose objective is evaluated by a rowwise linear program. Further details are given in the appendix.}

\section{Regret}
{
For each deterministic stationary policy $\pi$, fix a worst-case kernel $M^\pi\in\cU^P$ attaining $g_{\rob}^{\pi}(P)$ and let $\nu^\pi$ be the stationary distribution of $(M^\pi)_\pi$. Throughout the regret arguments, set $M_k=M^{\pi_k}$ and $\nu_k=\nu^{\pi_k}$ whenever episode $k$ starts, including on fallback histories. These objects are measurable at episode start.
Set $K(0):=0$. For $1\leq n\leq T$, let
\(
K(n):=\max\{k\geq1:t_k<n\},
\)
so that $K(n)$ is the index of the episode containing time $n-1$.
At horizon $T$, take $t_{K(T)+1}:=T$ for the final truncated episode and update its cumulative counts accordingly.
For $1\leq k\leq K(n)$, define
$\bar\tau_k(n):=\min\{t_{k+1},n\}-t_k$. Since $t_1=0$,
\(
\sum_{k=1}^{K(n)}\bar\tau_k(n)=n.
\)
For any episode-indexed quantity $(z_{k,t})$, define
\[
\sum_{k,t}^{(n)}z_{k,t}
:=
\sum_{k=1}^{K(n)}\,
\sum_{t=t_k}^{t_k+\bar\tau_k(n)-1}z_{k,t}.
\]
In particular, if $z_k$ does not depend on $t$, then
\[
\sum_{k,t}^{(n)}z_k
=
\sum_{k=1}^{K(n)}\bar\tau_k(n)z_k.
\]
For notational convenience, define
\begin{align*}
    H_\delta := \frac{1}{|\cS|\sqrt{2\delta}} = \frac{1}{\gamma_\delta}, \quad \Sigma_\beta(T) := \sum_{k,t}^{(T)}\beta'_k(S_t,A_t).
\end{align*}
The following deterministic bound controls the cumulative confidence radius along the realized trajectory.
\begin{proposition}\label{prop:beta-sum}
    For every trajectory of length $T$,
    \begin{align*}
    \Sigma_\beta(T)
    \leq
    \min\left\{2T,\ 4\sqrt{|\cS||\cA|T\log\bigl(C_\alpha T(T+1)\bigr)}\right\}
    =
    \widetilde{\mathcal O}\bigl(|\cS|\sqrt{|\cA|T}\bigr).
    \end{align*}
\end{proposition}
Set $B^{\mathrm{pre}}(0):=0$. For $1\leq n\leq T$, define
\[
B^{\mathrm{pre}}(n)
:=
\sum_{k,t}^{(n)}(g_k-R_t),
\qquad
B(T)
:=
\max_{0\leq n\leq T}B^{\mathrm{pre}}(n).
\]
\begin{theorem}\label{thm:B-upper-bound}
    There is an event of probability at least $1-2\alpha$, contained in the event of Lemma~\ref{lem:kernel-concentration}, on which
    \begin{align*}
        B(T) \leq H_\delta\left( K(T) + \sqrt{\frac{T}{2}\log(1/\alpha)} + \Sigma_\beta(T)\right).
    \end{align*}
\end{theorem}
On the same event, Corollary~\ref{cor:optimism} gives
$g_k\geq g_\rob^*$ for every $k\leq K(T)$. Consequently, for every
$1\leq n\leq T$,
\begin{align*}
n g_\rob^*-\sum_{t=0}^{n-1}R_t
&\leq
\sum_{k,t}^{(n)}(g_k-R_t)
=
B^{\mathrm{pre}}(n)
\leq B(T).
\end{align*}
In particular, on this event, $B(T)$ upper-bounds the realized robust-benchmark shortfall, $\widehat{\operatorname{Reg}}(T)$. Thus, Theorem~\ref{thm:B-upper-bound} uniformly controls the realized reward shortfall relative to the optimal robust gain.

The preceding result bounds the realized reward shortfall along the trajectory generated by $P$. We next bound the robust policy regret, which evaluates each deployed policy according to its worst-case average reward. If $\pi_k$ denotes the policy used during episode $k$, then the robust policy regret up to horizon $T$ can be written as
\begin{align*}
    \operatorname{Reg}(T)
    =
    \sum_{k=1}^{K(T)}
    \bar\tau_k(T)
    \left(
    g^*_{\rob}(P)-g^{\pi_k}_{\rob}(P)
    \right).
\end{align*}

To control robust policy regret, we compare the KL-robust continuation values associated with the optimistic and nominal transition rows. This requires controlling the sensitivity of $\sigma_\delta(q,u)$ to the ambiguity-set center $q$. The next result shows that no uniform $\ell_1$-Lipschitz bound exists as $q$ approaches the boundary of the probability simplex. Thus, near the boundary, the ratio between the error in the KL-robust continuation value and the corresponding $\ell_1$ model error can become arbitrarily large. Consequently, the uniform Lipschitz argument used in our regret analysis cannot be applied without an additional structural condition.

\begin{theorem}
\label{main-no-Lipschitz}
Fix $\delta>0$. Even on $\cS=\{0,1\}$, there is no finite constant
$L_\delta$ such that
\[
\left|
\sigma_\delta(q,u)-\sigma_\delta(\widehat q,u)
\right|
\leq
L_\delta\|q-\widehat q\|_1
\]
holds for all full-support
$q,\widehat q\in\Delta(\{0,1\})$ and all
$u\in\R^2$ satisfying $\operatorname{span}(u)\leq1$.
Specifically, for
\(
q^{(\eta)}=(\eta,1-\eta)
\)
with $\eta\downarrow0$ and $u=(0,1)$,
\begin{align*}
\kappa_{\mathrm{loc}}(q^{(\eta)},u,\delta)
&:=
\lim_{\varepsilon\downarrow0}
\frac{1}{\varepsilon}
\sup_{\substack{\bar q\in\Delta(\{0,1\})\\
\|\bar q-q^{(\eta)}\|_1\leq\varepsilon}}
\left|
\sigma_\delta(\bar q,u)
-
\sigma_\delta(q^{(\eta)},u)
\right|\\
&\sim
\frac{\delta}{2\eta\log^2(1/\eta)}
\longrightarrow\infty
\qquad\text{as }\eta\downarrow0.
\end{align*}
\end{theorem}
Thus, to obtain an $\ell_1$-Lipschitz bound uniform over our model class,
we restrict ambiguity-set centers away from the boundary of the
probability simplex. Under Assumption~\ref{strong_assumption}, and since
$\cC_k\subseteq\overline{\mathcal M}$, every transition row $q$ of $P$
or of a kernel $Q\in\cC_k$ satisfies
\[
\min_i q_i\geq\sqrt{8\delta}.
\]
For any two such rows $q,\widehat q$ and every $u\in\R^{\cS}$,
\[
\left|
\sigma_\delta(q,u)-\sigma_\delta(\widehat q,u)
\right|
\leq
\frac{5}{8}\operatorname{span}(u)
\|q-\widehat q\|_1.
\]
In particular, since $\operatorname{span}(h_k)\leq H_\delta$, we may take
\[
L_\delta:=\frac{5}{8}H_\delta.
\]
This Lipschitz bound controls the operator differences that enter the
episodewise robust gain gap.
\begin{theorem}
\label{thm:robust-regret-upper}
Suppose Assumption~\ref{strong_assumption} holds. Let $T\geq2$ and run
Algorithm~\ref{alg:online-robust-evi} with $\alpha=T^{-1}$. Then
\[
\E[\operatorname{Reg}(T)] \leq \widetilde{\mathcal O}\!\left(\min\{T,\sqrt{|\cA|T/\delta}\}\right).
\]
\end{theorem}
The regret bound yields the following online-to-batch guarantee.

\begin{corollary}
\label{cor:online-to-batch-sample-complexity}
Suppose the assumptions of Theorem~\ref{thm:robust-regret-upper} hold. Draw $U_T\sim\operatorname{Unif}\{0,\ldots,T-1\}$ independently of the trajectory and the learner's randomization, and let $K_T$ denote the episode containing time $U_T$. Output the stationary policy $\pi_{K_T}$. Then
\[
    \mathbb E\!\left[
    g^*_{\rob}(P)-g^{\pi_{K_T}}_{\rob}(P)
    \right]
    \leq
    \widetilde{\mathcal O}\!\left(\min\{1,\sqrt{|\cA|/(\delta T)}\}\right).
\]
Consequently, to ensure
$\mathbb E[
g^*_{\rob}(P)-g^{\pi_{K_T}}_{\rob}(P)]
\leq\varepsilon$,
it suffices to take
\begin{align*}
    T = \widetilde{\mathcal O}\!\left(\frac{|\cA|}{\delta\varepsilon^2}\right).
\end{align*}
\end{corollary}
Existing finite-sample guarantees for distributionally robust average-reward control assume generative-model access \citep{chen2025sample,roch2026model}. In contrast, our guarantee is obtained from a single online trajectory.
}
\section{Relaxing the Full-Support Assumption}
For a stationary policy $\pi$, let $r_\pi(s):=\sum_{a\in\cA}\pi(a\mid s)r(s,a)$. For deterministic $\pi$, this reduces to $r(s,\pi(s))$.

Throughout this section, let $\Pi_{\det}$ denote the set of
deterministic stationary policies $\pi:\cS\to\cA$, and fix a reference
state $s_\circ\in\cS$. For each $(s,a)$, define
\[
J_{s,a}
:=
\operatorname{supp}\bigl(P(\cdot\mid s,a)\bigr),
\]
and assume that the support sets $\{J_{s,a}\}_{s,a}$ are known to the learner. Let
\[
\mathfrak p_\land
:=
\min_{(s,a)\in\cS\times\cA}
\min_{s'\in J_{s,a}}
P(s'\mid s,a).
\]

\begin{assumption}
\label{ass:2}
There exist an integer $m_\land\geq1$ and a constant $p_\land\in(0,1]$ such that,
for every $\pi\in\Pi_{\det}$,
\[
P_\pi^{m_\land}(s,s')
\geq
\frac{p_\land}{|\cS|}
\qquad
\text{for all }s,s'\in\cS,
\]
where $P_\pi(s,s'):=P(s'\mid s,\pi(s))$.
\end{assumption}

Fix $\epsilon>2$ and suppose
\(
\delta\leq{\mathfrak p_\land^2}\big/{\epsilon}.
\)
Define
\[
\overline{\mathcal M}_\land
:=
\left\{
Q:\!\!\!
\begin{array}{l}
Q(s'\mid s,a)=0
\quad\text{for }s'\notin J_{s,a},\\[1mm]
Q(s'\mid s,a)\geq\sqrt{\epsilon\delta}
~~\text{for }s'\in J_{s,a}
\end{array}
\quad\forall(s,a)
\right\}.
\]
The radius condition implies that $P\in\overline{\mathcal M}_\land$.
Under the full-support assumption, Proposition~\ref{prop:Mbar-properties} yields a one-step Doeblin condition. The following result extends the fixed-policy contraction argument to the $m_\land$-step setting.
\begin{theorem}
\label{robust-m-span}
Suppose Assumption~\ref{ass:2} holds. Define
\[
c_{\delta,\epsilon}
:=
\sqrt{\delta}
\left(
\sqrt{\epsilon}-\frac{1}{\sqrt{2}}
\right),
\qquad
p_\rob := |\cS|\, c_{\delta,\epsilon}^{m_\land}.
\]
For every $\pi\in\Pi_{\det}$ and
$Q\in\overline{\mathcal M}_\land$, define
\[
\cL_{Q,\pi}^{\rob}u(s)
:=
r(s,\pi(s))
+
\sigma^Q_{s,\pi(s)}(u).
\]
Then, for all $u,v\in\R^{\cS}$,
\[
\operatorname{span}\!\left(
(\cL_{Q,\pi}^{\rob})^{m_\land}u
-
(\cL_{Q,\pi}^{\rob})^{m_\land}v
\right)
\leq
(1-p_\rob)\operatorname{span}(u-v).
\]
Consequently, for the fixed reference state $s_\circ$, there is a
unique normalized pair
\(
\bigl(g_{\rob}^{\pi}(Q),h_{\rob}^{\pi,Q}\bigr)
\)
satisfying
\[
g_{\rob}^{\pi}(Q)\mathbf1+h_{\rob}^{\pi,Q}
=
\cL_{Q,\pi}^{\rob}h_{\rob}^{\pi,Q},
\qquad
h_{\rob}^{\pi,Q}(s_\circ)=0.
\]
Iterating this equation gives
\[
(\cL_{Q,\pi}^{\rob})^{m_\land}h_{\rob}^{\pi,Q}
=
m_\land g_{\rob}^{\pi}(Q)\mathbf 1+h_{\rob}^{\pi,Q},
\] and hence
\(
\operatorname{span}(h_{\rob}^{\pi,Q}) \leq \frac{m_\land}{p_\rob}\operatorname{span}(r_\pi).
\)
\end{theorem}
For this section, define
\begin{gather*}
\cC_k
:=
\Bigl\{
Q\in\overline{\mathcal M}_\land\!:\!
\left\|
Q(\cdot\mid s,a)-\widehat P_{k-1}(\cdot\mid s,a)
\right\|_1
\!\!\leq\beta_k'(s,a), \
\text{for all }(s,a)
\Bigr\}.
\end{gather*}

The constraints defining $\cC_k$ are rowwise; hence $\cC_k$ is state-action rectangular. Therefore, the statewise maximizing rows can
be assembled into a kernel in $\cC_k$.
For $\pi\in\Pi_{\det}$, define
\[
\cL_{k,\pi}u(s)
:=
\max_{Q\in\cC_k}
\cL_{Q,\pi}^{\rob}u(s).
\]
\begin{corollary}
\label{extended-policy-m-span}
For every $k$ such that $\cC_k\neq\varnothing$, every
$\pi\in\Pi_{\det}$, and all $u,v\in\R^{\cS}$,
\[
\operatorname{span}\!\left(
(\cL_{k,\pi})^{m_\land}u
-
(\cL_{k,\pi})^{m_\land}v
\right)
\leq
(1-p_\rob)\operatorname{span}(u-v).
\]
Consequently, there is a unique normalized pair
$(g_k^\pi,h_k^\pi)$ satisfying
\[
g_k^\pi\mathbf1+h_k^\pi
=
\cL_{k,\pi}h_k^\pi,
\qquad
h_k^\pi(s_\circ)=0,
\]
and
\(
\operatorname{span}(h_k^\pi)
\leq
{m_\land\operatorname{span}(r_\pi)}\big/{p_\rob}.
\)
\end{corollary}
If $\cC_k=\varnothing$, the algorithm deploys any deterministic policy. Set $g_k=0$ and $h_k=\mathbf0$ in this case. Otherwise, using fixed tie-breaking, choose
\[
\pi_k
\in
\arg\max_{\pi\in\Pi_{\det}}g_k^\pi,
\qquad
g_k:=g_k^{\pi_k},
\qquad
h_k:=h_k^{\pi_k}.
\]
\begin{proposition}
\label{prop:deterministic-robust-optimality}
Under Assumption~\ref{ass:2} and state-action rectangularity of KL ambiguity set,
\(
g_{\rob}^*(P)
=
\max_{\pi\in\Pi_{\det}}g_{\rob}^{\pi}(P).
\)
\end{proposition}
Let
\(
\pi^*
\in
\arg\max_{\pi\in\Pi_{\det}}g_{\rob}^{\pi}(P).
\) On the event $P\in\cC_k$, for every
$\pi\in\Pi_{\det}$ and $u\in\R^{\cS}$,
\(
\cL_{P,\pi}^{\rob}u
\leq
\cL_{k,\pi}u.
\)
By monotonicity and additive homogeneity, this operator ordering implies
\(
g_{\rob}^{\pi}(P)\leq g_k^\pi
\)
for every $\pi\in\Pi_{\det}$.
Consequently,
\[
g_k
=
g_k^{\pi_k}
\geq
g_k^{\pi^*}
\geq
g_{\rob}^{\pi^*}(P)
=
g_{\rob}^*(P).
\]
This policywise optimism allows Lemma~\ref{lem:robust-policy-operator-comparison} to bound the suboptimality of the selected policy by the gap between its optimistic and true robust policy operators.

The strong-duality formulation established in Proposition~\ref{prop:strong-duality} naturally extends to kernels without full support. By restricting the primal domain to the simplex over the support of $q$, Slater's condition holds relative to this face, and every feasible adversarial distribution assigns probability $0$ to any state $s'$ with $q(s')=0$. The dual objective remains unchanged. For $J=\operatorname{supp}(q)$, define $\kappa_{\mathrm{loc}}(q,u,\delta)$ by the local $\ell_1$ limit in Theorem~\ref{main-no-Lipschitz}, with perturbations restricted to $\Delta(J)$. We then obtain
the following upper bound.

\begin{lemma}
\label{lem:local-robust-backup-confidence-error}
Let $p,q\in\Delta(\cS)$ have the same support. Then
\[
\sigma_\delta(q,u)-\sigma_\delta(p,u)
\leq
\kappa_{\mathrm{loc}}(q,u,\delta)
\|q-p\|_1.
\]
Consequently, suppose $P\in\cC_k$, and for each state $s$ choose
\[
Q_{k,s}
\in
\arg\max_{Q\in\cC_k}
\sigma^Q_{s,\pi_k(s)}(h_k),
\]
and define
\(
q_{k,s}
:=
Q_{k,s}(\cdot\mid s,\pi_k(s)).
\)
Then
\begin{align*}
&\cL_{k,\pi_k}h_k(s)
-
\cL_{P,\pi_k}^{\rob}h_k(s)
\leq
2\min\{1,\beta'_k(s,\pi_k(s))\}
\kappa_{\mathrm{loc}}(q_{k,s},h_k,\delta).
\end{align*}
\end{lemma}

The operator error can be bounded directly in terms of $\kappa_{\mathrm{loc}}$. To obtain a bound involving only the model parameters, we use the following uniform, though coarse, estimate.

\begin{proposition}
\label{prop:uniform-kappa-bound}
Suppose $q_i>0$ implies $q_i\geq\sqrt{\epsilon\delta}$, where
$\epsilon>2$. Then, for every $u\in\R^{\cS}$,
\[
\kappa_{\mathrm{loc}}(q,u,\delta) \leq \frac12\left(1+\frac{1}{2\sqrt{2\epsilon}}\right)\operatorname{span}(u).
\]
\end{proposition}

\begin{corollary}
\label{cor:relaxed-lipschitz}
    Let $h_k$ be the normalized bias function associated with $\cL_{k,\pi_k}$ in episode $k$. Under the assumptions of Corollary \ref{extended-policy-m-span}, the local condition number is uniformly bounded by a constant $L_{\delta, \land}$:
    \begin{align*}
        \kappa_{\mathrm{loc}}(q_{k,s}, h_k, \delta) &\leq \frac{m_\land}{2p_\rob}\left(1+\frac{1}{2\sqrt{2\epsilon}}\right)\max_{\pi\in\Pi_{\det}}\operatorname{span}(r_\pi) =:  L_{\delta,\land}
    \end{align*}
    On the event $P\in\cC_k$, Lemma~\ref{lem:local-robust-backup-confidence-error} bounds the operator gap evaluated under $\pi_k$ by
    \begin{align*}
        \cL_{k,\pi_k}h_k(s) - \cL^{\rob}_{P,\pi_k}h_k(s) \leq 2 L_{\delta, \land}\min\{1,\beta'_k(s,\pi_k(s))\}.
    \end{align*}
\end{corollary}

Under Assumption~\ref{ass:2}, every state has probability at least
$p_\land/|\cS|$ after $m_\land$ nominal transitions, regardless of the
initial state or the deterministic stationary policy. This allows us
to compare confidence radii weighted by an arbitrary episodewise
distribution with the confidence radii observed along the trajectory.

For each deterministic stationary policy $\pi$, fix a kernel attaining $g_{\rob}^\pi(P)$ and let $\nu^\pi$ be its stationary law under $\pi$. Set $\nu_k=\nu^{\pi_k}$ whenever episode $k$ starts. Applying
Lemma~\ref{lem:relaxed-stationary-to-trajectory} in each episode and
summing gives
\begin{align*}
&\E\!\left[
\sum_{k=1}^{K(T)}
\bar\tau_k(T)
\sum_{s\in\cS}\!
\nu_k(s)\min\{1,\beta'_k(s,\pi_k(s))\}
\right] \leq \frac{|\cS|}{p_\land}\left(\E[\Sigma_\beta(T)] + \Lambda K_{\max}(T)\right)
\end{align*}
where $\Lambda
:=
m_\land-1+p_\land/|\cS|$. Combining the above inequality with
Corollary~\ref{cor:relaxed-lipschitz} gives the following regret bound.

\begin{theorem}
\label{thm:relaxed-robust-regret}
Under the standing assumptions of this section, let $T\geq2$ and use
the policywise optimistic rule above with $\alpha=T^{-1}$. Then
\begin{align*}
\E[\operatorname{Reg}(T)]
&\leq
\frac{2L_{\delta,\land}|\cS|}{p_\land}
\left(
\E[\Sigma_\beta(T)]
+\Lambda K_{\max}(T)
\right)
+1.
\end{align*}
In particular,
\begin{align*}
\E[\operatorname{Reg}(T)]
&=
\widetilde{\mathcal O}\!\left(
\frac{L_{\delta,\land}|\cS|^2}{p_\land}
\bigl[\sqrt{|\cA|T}+\Lambda|\cA|\bigr]
\right).
\end{align*}
\end{theorem}

The preceding bound replaces the local condition number by the uniform estimate $L_{\delta,\land}$. The next lower bound relates regret to the local sensitivity of the decision row on a pair of hard instances.

\begin{theorem}
\label{thm:relaxed-support-regret-lower}
Fix an even integer $m_\land\geq2$,
$\mathfrak p_\land\in(0,1/8]$, and $\epsilon>2$.
For every integer
\(
T\geq\frac{1}{16\mathfrak p_\land}
\)
and every
\(
0<\delta\leq{\mathfrak p_\land^2}\big/{\epsilon},
\)
there exist two MDPs $M_+$ and $M_-$, possibly depending on $T$,
whose minimum positive transition probability is
$\mathfrak p_\land$. Under every $\pi\in\Pi_{\det}$, their nominal kernels satisfy an
$(m_\land,p_\land^{\mathrm{hard}})$-Doeblin condition with the
uniform reference distribution, where
\begin{align*}
p_\land^{\mathrm{hard}}
:={}&
(m_\land+1)
\mathfrak p_\land^{\min\{3,m_\land\}}
(1-\mathfrak p_\land)^{\max\{0,(m_\land-4)/2\}}
\in(0,1].
\end{align*}

For every history-dependent learning algorithm, possibly randomized,
whose policy within each episode is deterministic and stationary,
\[
\max_{\xi\in\{+,-\}}
\E_\xi[\operatorname{Reg}(T)]
\geq \frac{1-1/\sqrt{12}}{4}\,\omega_0\kappa_{\rho_T}(h)\sqrt{\mathfrak p_\land T},
\]
where
\(
\rho_T
:=
\frac{\sqrt{\mathfrak p_\land}}{4\sqrt T},
\) \(
\mathfrak m
:=
(m_\land-2)\big/2,
\)
and
\[
\omega_0
:=
\left[
1+
\frac{4\mathfrak p_\land+\sqrt{\delta/2}}
     {\mathfrak p_\land-\sqrt{\delta/2}}
+
\mathfrak m
\left(
4\mathfrak p_\land+\sqrt{\delta/2}
\right)
\right]^{-1}.
\]
The vector $h$ is the robust bias function of the optimal policy in the constructed hard instance, and
\begin{align*}
    \kappa_{\rho_T}(h) := \inf_{\theta \in [-\rho_T,\rho_T]} \kappa_{\mathrm{loc}}(q^\theta, h, \delta),
\end{align*}
where the transition row perturbation is defined by
\begin{align*}
    q^\theta := (1 - 4\mathfrak{p}_\land)e_0 + (2\mathfrak{p}_\land + \theta)e_+ + (2\mathfrak{p}_\land - \theta)e_-.
\end{align*}
\end{theorem}

In the active-constraint case relevant
here, $\kappa_{\mathrm{loc}}(q,h,\delta)$ can be evaluated by a
one-dimensional search. For $\lambda>0$ and $J=\operatorname{supp}(q)$, define
\[
p_\lambda(i)
=
\frac{q_i e^{-h_i/\lambda}}
     {\sum_{j\in J}q_j e^{-h_j/\lambda}},
\qquad i\in J,
\]
and find $\lambda^* > 0$ such that $D_{\KL}(p_{\lambda^*}\|q) = \delta$. Then
\begin{align*}
    \kappa_{\mathrm{loc}}(q,h,\delta) = \frac{\lambda^*}{2}\operatorname{span}_{J}\left( \frac{p_{\lambda^*}}{q} \right).
\end{align*}
Although $\lambda^*$ generally has no closed form, it can be found by
a scalar root search.

For the hard instances in
Theorem~\ref{thm:relaxed-support-regret-lower},
Lemma~\ref{lem:hard-instance-kappa-lower} shows
\begin{align*}
\kappa_{\rho_T}(h)
\geq
\frac12
\sqrt{1-\frac{1}{\sqrt{2\epsilon}}}
\left[
\frac{1}
{\mathfrak p_\land(1+1/\sqrt{2\epsilon})}
+\mathfrak m
\right].
\end{align*}
Consequently,
\begin{align*}
\max_{\xi\in\{+,-\}}
\E_\xi[\operatorname{Reg}(T)]
&\geq
\frac{1-1/\sqrt{12}}{8}\,
\omega_0
\sqrt{1-\frac{1}{\sqrt{2\epsilon}}}
\left[
\frac{\sqrt{T/\mathfrak p_\land}}
{1+1/\sqrt{2\epsilon}}
+\mathfrak m\sqrt{\mathfrak p_\land T}
\right].
\end{align*}
\section{Discussion and Limitations}

In this work, we established, to our knowledge, the first sublinear
expected robust policy regret bounds for online average-reward MDPs
with state-action rectangular KL-divergence uncertainty sets. Under
the full-support assumption, we showed that the robust Bellman
operator is a one-step span contraction, which enables an extended
optimistic value-iteration algorithm. We further extended the
contraction argument to known-support models satisfying a uniform policywise
$(m_\land,p_\land)$-Doeblin condition. Our bounds use data collected
along a single online trajectory and do not assume access to a
generative model.

Our analysis also identifies a basic difficulty near the boundary of
the probability simplex. When positive transition probabilities are
small, the KL-robust Bellman backup can be highly sensitive to errors
in the nominal transition kernel. The lower bound relates regret to this sensitivity on the constructed instances. It does not separate dependence on $\kappa_{\mathrm{loc}}$ from dependence on the bias span or mixing parameters. Theorem~\ref{main-no-Lipschitz} separately rules out a uniform Lipschitz bound over unrestricted full-support centers.

The relaxed-support result has several limitations. It assumes that
the transition supports are known, that all positive transition
probabilities are uniformly bounded below, and that the robustness
radius is small relative to this lower bound. Its fully explicit
regret bound is loose because it replaces the local quantities
$\kappa_{\mathrm{loc}}$ by a worst-case uniform bound. Even when
$\kappa_{\mathrm{loc}}$ is retained, the upper and lower bounds do not
match in their dependence on the mixing parameters and the sizes of
the state and action spaces. Closing these gaps will require sharper
bounds on the local sensitivity and on how estimation errors
accumulate along the trajectory. In the current analysis, the
relaxed-support result also requires exact policywise optimization
over deterministic stationary policies. Developing an efficient
planning method for this setting remains an open problem.

Our analysis is also limited to finite tabular MDPs,
KL-divergence uncertainty sets, and a fixed, known robustness radius
$\delta$. Future work could study function approximation,
state-action-dependent or data-calibrated robustness radii, and other
$f$-divergence uncertainty sets. A central question is which of the
contraction, sensitivity, and regret arguments continue to hold in
these broader settings.

\bibliographystyle{plainnat}
\bibliography{arxiv_version}

\appendix
\onecolumn

\setcounter{theorem}{0}
\renewcommand{\thetheorem}{\Alph{section}.\arabic{theorem}}

\setcounter{lemma}{0}
\renewcommand{\thelemma}{\Alph{section}.\arabic{lemma}}

\setcounter{proposition}{0}
\renewcommand{\theproposition}{\Alph{section}.\arabic{proposition}}

\setcounter{corollary}{0}
\renewcommand{\thecorollary}{\Alph{section}.\arabic{corollary}}

\setcounter{definition}{0}
\renewcommand{\thedefinition}{\Alph{section}.\arabic{definition}}

\setcounter{observation}{0}
\renewcommand{\theobservation}{\Alph{section}.\arabic{observation}}

{
\section*{Notation}

\begin{center}
\begin{tabular}{@{}p{0.30\textwidth}p{0.66\textwidth}@{}}
\toprule
\textbf{Symbol} & \textbf{Meaning} \\
\midrule
$\Delta(X),K^n$
& Probability simplex on $X$ and $n$-step transition kernel. \\

$\varepsilon_{\mathrm{pl}}$
& Span residual tolerance in approximate planning. \\

$\Pi,\Pi_{\det}$
& Stationary policies and deterministic stationary policies. \\

$P,Q,\widehat P_{k-1}$
& True nominal, candidate nominal, and empirical kernels. \\

$\cU^Q,\sigma_{s,a}^Q(u)$
& KL ambiguity set and worst-case continuation value. \\

$\cL_Q^{\rob},\cL_k,\cL_{k,\pi}$
& Robust optimality, optimistic optimality, and optimistic
fixed-policy operators. \\

$g_k,h_k,\pi_k$
& Episodewise optimistic gain, normalized bias, and policy. \\

$N_k,n_k,\beta'_k,\cC_k$
& Cumulative counts, within-episode counts, confidence radii,
and confidence set. \\

$t_k,\tau_k,\bar\tau_k(T)$
& Episode start, episode length, and truncated episode length. \\

$\gamma_\delta,H_\delta,L_\delta$
& Uniform contraction parameter, bias-span bound, and
robust-backup Lipschitz bound. \\

$\eta_Q,\mathfrak p_\land$
& Minimum transition probability of $Q$ and minimum positive
nominal transition probability. \\

$m_\land,p_\land,p_{\rob}$
& Nominal Doeblin step count, nominal minorization mass,
and robust minorization mass. \\

$\kappa_{\mathrm{loc}}(q,u,\delta)$
& Local sensitivity to the nominal transition row. \\

$\operatorname{Reg}(T),\Sigma_\beta(T)$
& Cumulative robust policy regret and accumulated confidence radii. \\
\bottomrule
\end{tabular}
\end{center}
}

\section{Proofs for preliminaries}
\begin{repprop}{prop:Mbar-properties}
    We have $\overline{\mathcal M}\subset\mathcal M$. More precisely,
    for every $Q\in\overline{\mathcal M}$ and $\pi\in\Pi$, the kernel
    $Q_\pi$ satisfies the $(1,|\cS|\eta_Q)$-Doeblin condition with
    reference distribution $\psi=\operatorname{Unif}(\cS)$. Consequently,
    \begin{align*}
        \minorize(Q_\pi)
        \leq
        \frac{1}{|\cS|\eta_Q}.
    \end{align*}
    Moreover, define
    \(
        \underline{\eta}_Q
        :=
        \eta_Q-\sqrt{\frac{\delta}{2}}.
    \)
    Then every $\widetilde Q\in\cU^Q$ satisfies
    \(
        \eta_{\widetilde Q}
        \geq
        \underline{\eta}_Q
        \geq
        \frac{3}{4}\eta_Q>0.
    \)
    Hence, for every $\pi\in\Pi$, the kernel $\widetilde Q_\pi$
    satisfies the $(1,|\cS|\underline{\eta}_Q)$-Doeblin condition and
    \begin{align*}
        \minorize(\widetilde Q_\pi)
        \leq
        \frac{1}{|\cS|\underline{\eta}_Q}
        \leq
        \frac{4}{3|\cS|\eta_Q}.
    \end{align*}
\end{repprop}

\begin{proof}
    Fix $Q\in\overline{\mathcal M}$ and $\pi\in\Pi$. By the definition
    of $\eta_Q$, for every $s,s'\in\cS$,
    \begin{align*}
        Q_\pi(s'|s)
        &=
        \sum_{a\in\cA}\pi(a|s)Q(s'\mid s,a)
        \geq
        \sum_{a\in\cA}\pi(a|s)\eta_Q
        =
        \eta_Q.
    \end{align*}
    Let $\psi$ be the uniform distribution on $\cS$, so that
    $\psi(s')=1/|\cS|$ for all $s'\in\cS$. It follows that
    \begin{align*}
        Q_\pi(s'|s)
        \geq
        \eta_Q
        =
        |\cS|\eta_Q\,\psi(s').
    \end{align*}
    Moreover, since every entry of each row of $Q$ is at least
    $\eta_Q$,
    \begin{align*}
        1
        =
        \sum_{s'\in\cS}Q(s'\mid s,a)
        \geq
        |\cS|\eta_Q,
    \end{align*}
    and hence $|\cS|\eta_Q\in(0,1]$. Thus $Q_\pi$ satisfies the
    $(1,|\cS|\eta_Q)$-Doeblin condition. In particular, $Q_\pi$ is
    irreducible and aperiodic for every $\pi\in\Pi$, which proves that
    $Q\in\mathcal M$. Since $Q\in\overline{\mathcal M}$ was arbitrary,
    $\overline{\mathcal M}\subset\mathcal M$. Furthermore, by the
    definition of $\minorize(\cdot)$,
    \begin{align*}
        \minorize(Q_\pi)
        \leq
        \frac{1}{|\cS|\eta_Q}.
    \end{align*}

    Now fix $\widetilde Q\in\cU^Q$. For every $(s,a)\in\cS\times\cA$,
    Pinsker's inequality gives
    \begin{align*}
        \left\|
            \widetilde Q(\cdot\mid s,a)
            -
            Q(\cdot\mid s,a)
        \right\|_{\mathrm{TV}}
        \leq
        \sqrt{
            \frac{1}{2}
            D_{\mathrm{KL}}
            \left(
                \widetilde Q(\cdot\mid s,a)
                \,\middle\|\,
                Q(\cdot\mid s,a)
            \right)
        }
        \leq
        \sqrt{\frac{\delta}{2}}.
    \end{align*}
    Therefore, for every $s'\in\cS$,
    \begin{align*}
        \widetilde Q(s'\mid s,a)
        &\geq
        Q(s'\mid s,a)
        -
        \left\|
            \widetilde Q(\cdot\mid s,a)
            -
            Q(\cdot\mid s,a)
        \right\|_{\mathrm{TV}} \\
        &\geq
        \eta_Q-\sqrt{\frac{\delta}{2}}
        =
        \underline{\eta}_Q.
    \end{align*}
    Since $Q\in\overline{\mathcal M}$ implies
    $\eta_Q\geq\sqrt{8\delta}$, we have
    \(
        \sqrt{\frac{\delta}{2}}
        \leq
        \frac{\eta_Q}{4},
    \)
    and consequently
    \(
        \eta_{\widetilde Q}
        \geq
        \underline{\eta}_Q
        \geq
        \frac{3}{4}\eta_Q>0.
    \)
    Finally, for every $s,s'\in\cS$,
    \begin{align*}
        \widetilde Q_\pi(s'\mid s)
        =
        \sum_{a\in\cA}
        \pi(a\mid s)\widetilde Q(s'\mid s,a) \geq
        \sum_{a\in\cA}
        \pi(a\mid s)\underline{\eta}_Q=
        \underline{\eta}_Q
        =
        |\cS|\underline{\eta}_Q\,\psi(s').
    \end{align*}
    Because
    $|\cS|\underline{\eta}_Q\leq|\cS|\eta_Q\leq1$,
    the kernel $\widetilde Q_\pi$ satisfies the
    $(1,|\cS|\underline{\eta}_Q)$-Doeblin condition. Therefore,
    \begin{align*}
        \minorize(\widetilde Q_\pi)
        \leq
        \frac{1}{|\cS|\underline{\eta}_Q}
        \leq
        \frac{4}{3|\cS|\eta_Q}.
    \end{align*}
\end{proof}

\begin{repprop}{Kmax}
For every horizon $T\geq 1$, the number of episodes that start before time
$T$ satisfies
\begin{align*}
    K(T)
    \leq
    K_{\max}(T)
    :=
    1+|\cS||\cA|\left\lceil\log_2(2T)\right\rceil.
\end{align*}
\end{repprop}

\begin{proof}
    Charge each completed episode $k<K(T)$ to one state-action pair that satisfies the stopping condition at the end of that episode.   Fix $(s,a)$, and let
    \(
        k_1<k_2<\cdots<k_m
    \)
    denote the episodes charged to this pair. At the first such episode,
    \(
        N_{k_1}(s,a)\geq 2.
    \)
    For every $j\geq2$, we have
    \(
        N_{k_j-1}(s,a)\geq N_{k_{j-1}}(s,a).
    \)
    Since $(s,a)$ triggers the stopping condition in episode $k_j$,
    \begin{align*}
        N_{k_j}(s,a)
        \geq
        2N_{k_j-1}(s,a)
        \geq
        2N_{k_{j-1}}(s,a).
    \end{align*}
    Therefore, by induction,
    \(
        N_{k_j}(s,a)\geq 2^j.
    \)
    Every episode $k_j<K(T)$ ends before time $T$, so
    $N_{k_j}(s,a)\leq T$. Hence
    \begin{align*}
        m
        \leq
        \left\lfloor\log_2 T\right\rfloor
        \leq
        \left\lceil\log_2(2T)\right\rceil.
    \end{align*}
    Thus each state-action pair is charged at most
    $\lceil\log_2(2T)\rceil$ times. Since the first $K(T)-1$ episodes
    are completed before time $T$ and each is charged to one pair,
    \begin{align*}
        K(T)-1
        \leq
        |\cS||\cA|
        \left\lceil\log_2(2T)\right\rceil,
    \end{align*}
    which proves the stated bound.
\end{proof}
\begin{replem}{lem:kernel-concentration}
    Suppose $|\cS|\geq 2$. For $\alpha\in(0,1)$, let
    $C_\alpha:=|\cS||\cA|(2^{|\cS|}-2)/\alpha$.
    With $n:=N_{k-1}(s,a)$, define
    \[
        \beta'_k(s,a):=
        \begin{cases}
            2, & n=0,\\[2mm]
            \displaystyle\min\left\{2,\sqrt{\frac{2}{n}
            \log\bigl(C_\alpha n(n+1)\bigr)}\right\}, & n\geq1.
        \end{cases}
    \]
    Then, with probability at least $1-\alpha$, simultaneously for all
    $(s,a)\in\cS\times\cA$ and all $k\geq1$,
    \begin{align*}
        \left\|
            \widehat P_{k-1}(\cdot\mid s,a)
            -
            P(\cdot\mid s,a)
        \right\|_1
        \leq
        \beta'_k(s,a).
    \end{align*}
    In particular, the confidence radius $\beta'_k(s,a)$ defined in the statement of the lemma upper-bounds the quantity displayed above, and hence the claimed result follows.
\end{replem}

\begin{proof}
    Fix $(s,a)\in\cS\times\cA$, and let $(X_i)_{i\geq1}$ be the
    sequence of next states observed on successive visits to $(s,a)$.
    Conditionally on the history preceding each such transition, the next
    state has distribution
    \(
        p(\cdot):=P(\cdot\mid s,a),
    \)
    and is generated using fresh transition randomness. Thus
    $(X_i)_{i\geq1}$ may be represented as an i.i.d.\ sequence with
    distribution $p$. Let $\widehat p_n$ denote its empirical
    distribution after $n$ observations.

    For $B\subseteq\cS$, let
    \begin{align*}
        \widehat p_n(B)
        :=
        \sum_{x\in B}\widehat p_n(x),
        \qquad
        p(B)
        :=
        \sum_{x\in B}p(x).
    \end{align*}
    Since
    \(
        \sum_{x\in\cS}\bigl(\widehat p_n(x)-p(x)\bigr)=0,
    \)
    we have
    \(
        \left\|\widehat p_n-p\right\|_1
        =
        2\max_{B\subseteq\cS}
        \bigl(\widehat p_n(B)-p(B)\bigr).
    \)
    For every nonempty proper subset $B\subsetneq\cS$, Hoeffding's
    inequality gives
    \begin{align*}
        \bP\left(
            \widehat p_n(B)-p(B)
            \geq
            \frac{\epsilon}{2}
        \right)
        \leq
        \exp\left(-\frac{n\epsilon^2}{2}\right).
    \end{align*}
    There are $2^{|\cS|}-2$ nonempty proper subsets of $\cS$.
    Therefore,
    \begin{align}
        \label{eq:multinomial-l1-concentration}
        \bP\left(
            \left\|\widehat p_n-p\right\|_1
            \geq
            \epsilon
        \right)
        \leq
        \left(2^{|\cS|}-2\right)
        \exp\left(-\frac{n\epsilon^2}{2}\right).
    \end{align}

    For every $n\geq1$, define
    \begin{align*}
        r_n
        :=
        \sqrt{
            \frac{2}{n}
            \log\left(
                \frac{
                    |\cS||\cA|
                    \left(2^{|\cS|}-2\right)n(n+1)
                }{\alpha}
            \right)
        }.
    \end{align*}
    Substituting $r_n$ into
    \eqref{eq:multinomial-l1-concentration} yields
    \begin{align*}
        \bP\left(
            \left\|\widehat p_n-p\right\|_1
            \geq
            r_n
        \right)
        \leq
        \frac{\alpha}
        {|\cS||\cA|n(n+1)}.
    \end{align*}
    Taking a union bound over all $(s,a)\in\cS\times\cA$ and all
    $n\geq1$, and using
    \begin{align*}
        \sum_{n=1}^{\infty}\frac{1}{n(n+1)}=1,
    \end{align*}
    gives
    \begin{align*}
        &\bP\left(
            \exists (s,a)\in\cS\times\cA,\
            \exists n\geq1:
            \left\|\widehat p_n-p\right\|_1
            \geq r_n
        \right)\leq
        \sum_{(s,a)\in\cS\times\cA}
        \sum_{n=1}^{\infty}
        \frac{\alpha}
        {|\cS||\cA|n(n+1)}
        =
        \alpha.
    \end{align*}

    On the complementary event, fix any episode $k$ and state-action
    pair $(s,a)$. If $N_{k-1}(s,a)\geq1$, then
    $\widehat P_{k-1}(\cdot\mid s,a)$ is precisely the empirical
    distribution based on the first $N_{k-1}(s,a)$ observations from
    this row. Hence,
    \begin{align*}
        \left\|
            \widehat P_{k-1}(\cdot\mid s,a)
            -
            P(\cdot\mid s,a)
        \right\|_1
        \leq
        r_{N_{k-1}(s,a)}.
    \end{align*}
    Since the $\ell_1$-distance between two probability distributions
    is at most $2$, the right-hand side may be replaced by
    $\min\{2,r_{N_{k-1}(s,a)}\}$. If $N_{k-1}(s,a)=0$, the claimed bound follows deterministically
    from
    \begin{align*}
        \left\|
            \widehat P_{k-1}(\cdot\mid s,a)
            -
            P(\cdot\mid s,a)
        \right\|_1
        \leq2.
    \end{align*}
    This proves the result simultaneously over all $(s,a)$ and $k$.
\end{proof}

\section{Proofs for Bellman operators}
\begin{repthm}{thm:robust-bellman-fixed-point}
    For every $Q\in\overline{\mathcal M}$, define
    \begin{align*}
        \gamma_Q
        :=
        |\cS|\eta_Q-\sqrt{2\delta} \geq \frac{|\cS|\eta_Q}{2}.
    \end{align*}
    Then $\gamma_Q\in(0,1]$ and, for every $u,v\in\R^{\cS}$,
    \begin{align*}
        \operatorname{span}
        \left(
            \cL_Q^\rob u-\cL_Q^\rob v
        \right)
        \leq
        (1-\gamma_Q)\operatorname{span}(u-v).
    \end{align*}
    Consequently, $\cL_Q^\rob$ admits a unique additive eigenvalue
    $g_\rob^*(Q)$ and a bias function $h_Q^*$, unique up to an additive
    constant, satisfying
    \begin{align*}
        g_\rob^*(Q)\1+h_Q^*
        =
        \cL_Q^\rob h_Q^*.
    \end{align*}
    Moreover, defining
    \(
        r_{\max}(s)
        :=
        \max_{a\in\cA}r(s,a),
    \)
    we have
    \begin{align*}
        \operatorname{span}(h_Q^*)
        \leq
        \frac{\operatorname{span}(r_{\max})}
        {|\cS|\eta_Q-\sqrt{2\delta}}
        \leq
        \frac{1}{|\cS|\sqrt{2\delta}}.
    \end{align*}
    Any deterministic stationary policy that selects an action attaining
    the maximum in $\cL_Q^\rob h_Q^*$ at every state is robust-optimal.
\end{repthm}

\begin{proof}
    Each uncertainty set $\cU_{s,a}^Q$ is compact, and hence the minimum
    defining $\sigma_{s,a}^Q(u)$ is attained. Fix $u,v\in\R^{\cS}$ and
    define
    \(
        w
        :=
        u-v,
    \) and
    \(
        d(s)
        :=
        \cL_Q^\rob u(s)-\cL_Q^\rob v(s).
    \)
    Choose
    \begin{align*}
        s_+
        \in
        \argmax_{s\in\cS}d(s),
        \qquad
        s_-
        \in
        \argmin_{s\in\cS}d(s).
    \end{align*}

    Let
    \(
        a_+
        \in
        \argmax_{a\in\cA}
        \left\{
            r(s_+,a)+\sigma_{s_+,a}^Q(u)
        \right\},
    \)
    and
    \(
        p_+
        \in
        \argmin_{p\in\cU_{s_+,a_+}^Q}
        p^\top v.
    \)
    Since $a_+$ attains the maximum for $u$,
    \begin{align*}
        d(s_+)
        &\leq
        \sigma_{s_+,a_+}^Q(u)
        -
        \sigma_{s_+,a_+}^Q(v)
        \leq
        p_+^\top(u-v)
        =
        p_+^\top w.
    \end{align*}

    Similarly, let
    \(
        a_-
        \in
        \argmax_{a\in\cA}
        \left\{
            r(s_-,a)+\sigma_{s_-,a}^Q(v)
        \right\},
    \)
    and choose
    \(
        p_-
        \in
        \argmin_{p\in\cU_{s_-,a_-}^Q}
        p^\top u.
    \)
    Since $a_-$ attains the maximum for $v$,
    \begin{align*}
        d(s_-)
        \geq
        \sigma_{s_-,a_-}^Q(u)
        -
        \sigma_{s_-,a_-}^Q(v)
        \geq
        p_-^\top(u-v)
        =
        p_-^\top w.
    \end{align*}
    Consequently,
    \begin{align}
        \operatorname{span}
        \left(
            \cL_Q^\rob u-\cL_Q^\rob v
        \right)
        =
        d(s_+)-d(s_-)
        \leq
        (p_+-p_-)^\top w
        \leq
        \left\|p_+-p_-\right\|_{\mathrm{TV}}
        \operatorname{span}(w).
        \label{eq:robust-bellman-tv-step}
    \end{align}
    The last inequality follows because $p_+-p_-$ has total mass zero.

    The corresponding nominal rows satisfy
    \[
        \left\|
            Q(\cdot\mid s_+,a_+)
            -
            Q(\cdot\mid s_-,a_-)
        \right\|_{\mathrm{TV}}
        =
        1-
        \sum_{s'\in\cS}
        \min
        \left\{
            Q(s'\mid s_+,a_+),
            Q(s'\mid s_-,a_-)
        \right\}
        \leq
        1-|\cS|\eta_Q.
    \]
    Moreover, Pinsker's inequality gives
    \begin{align*}
        \left\|
            p_+
            -
            Q(\cdot\mid s_+,a_+)
        \right\|_{\mathrm{TV}}
        &\leq
        \sqrt{
            \frac{1}{2}
            D_{\KL}
            \left(
                p_+
                \,\middle\|\,
                Q(\cdot\mid s_+,a_+)
            \right)
        }
        \leq
        \sqrt{\frac{\delta}{2}},\\
        \left\|
            p_-
            -
            Q(\cdot\mid s_-,a_-)
        \right\|_{\mathrm{TV}}
        &\leq
        \sqrt{
            \frac{1}{2}
            D_{\KL}
            \left(
                p_-
                \,\middle\|\,
                Q(\cdot\mid s_-,a_-)
            \right)
        }
        \leq
        \sqrt{\frac{\delta}{2}}.
    \end{align*}
    Therefore, by the triangle inequality,
    \begin{align*}
        \left\|p_+-p_-\right\|_{\mathrm{TV}}
        \leq
        1-|\cS|\eta_Q+\sqrt{2\delta}
        =
        1-\gamma_Q.
    \end{align*}
    Substituting this into
    \eqref{eq:robust-bellman-tv-step} proves
    \begin{align*}
        \operatorname{span}
        \left(
            \cL_Q^\rob u-\cL_Q^\rob v
        \right)
        \leq
        (1-\gamma_Q)\operatorname{span}(u-v).
    \end{align*}

    To verify that this is a strict contraction, first note that
    $|\cS|\eta_Q\leq1$. Furthermore,
    $Q\in\overline{\mathcal M}$ implies
    \(
        \eta_Q
        \geq
        \sqrt{8\delta}
        =
        2\sqrt{2\delta}.
    \)
    Hence,
    \begin{align*}
        \gamma_Q
        =
        |\cS|\eta_Q-\sqrt{2\delta}
        \geq
        (2|\cS|-1)\sqrt{2\delta}
        >0.
    \end{align*}
    Thus $\gamma_Q\in(0,1]$.

    The operator is additively homogeneous:
    \begin{align*}
        \cL_Q^\rob(u+c\1)
        =
        \cL_Q^\rob u+c\1.
    \end{align*}
    It therefore induces a well-defined contraction on the quotient
    space $\R^{\cS}/\R\1$, equipped with the norm induced by the span
    seminorm. This quotient space is finite-dimensional and hence
    complete. Banach's fixed-point theorem yields a unique equivalence
    class $[h]$ satisfying
    \begin{align*}
        [\cL_Q^\rob h]=[h].
    \end{align*}
    Thus there exists a unique scalar $g$ such that
    \begin{align*}
        g\1+h=\cL_Q^\rob h.
    \end{align*}

    We next identify $g$ with the optimal robust gain. Let
    $\pi^*$ be a deterministic stationary policy satisfying
    \begin{align*}
        \pi^*(s)
        \in
        \argmax_{a\in\cA}
        \left\{
            r(s,a)+\sigma_{s,a}^Q(h)
        \right\}.
    \end{align*}
    For every state $s$, choose a minimizing row for
    $\sigma_{s,\pi^*(s)}^Q(h)$ and complete these rows to a transition kernel
    $\widetilde Q^*\in\cU^Q$. Then
    \begin{align*}
        g\1+h
        =
        r_{\pi^*}
        +
        \widetilde Q_{\pi^*}^*h.
    \end{align*}
    Multiplying by a stationary distribution of
    $\widetilde Q_{\pi^*}^*$ gives
    \(
        g
        =
        g_{\widetilde Q^*}^{\pi^*}.
    \)
    On the other hand, for every $\widetilde Q\in\cU^Q$,
    \(
        g\1+h
        \leq
        r_{\pi^*}
        +
        \widetilde Q_{\pi^*}h.
    \)
    Multiplication by a stationary distribution of
    $\widetilde Q_{\pi^*}$ gives
    \(
        g
        \leq
        g_{\widetilde Q}^{\pi^*}.
    \)
    Therefore,
    \begin{align*}
        g
        =
        \min_{\widetilde Q\in\cU^Q}
        g_{\widetilde Q}^{\pi^*}
        =
        g_\rob^{\pi^*}(Q).
    \end{align*}

    For an arbitrary $\pi\in\Pi$, choose a kernel
    $\widetilde Q^{(\pi)}\in\cU^Q$ whose row at every $(s,a)$ attains
    $\sigma_{s,a}^Q(h)$. Since a maximum dominates every
    $\pi(\cdot\mid s)$-weighted average,
    \begin{align*}
        g\1+h
        \geq
        r_\pi
        +
        \widetilde Q_\pi^{(\pi)} h.
    \end{align*}
    Multiplying by a stationary distribution of
    $\widetilde Q_\pi^{(\pi)}$ yields
    \(
        g
        \geq
        g_{\widetilde Q^{(\pi)}}^{\pi}
        \geq
        g_\rob^\pi(Q).
    \)
    Hence
    \begin{align*}
        g
        =
        g_\rob^{\pi^*}(Q)
        =
        g_\rob^*(Q),
    \end{align*}
    and $\pi^*$ is robust-optimal.

    Finally,
    \(
        \cL_Q^\rob0(s)
        =
        \max_{a\in\cA}r(s,a)
        =
        r_{\max}(s).
    \)
    Since constants do not affect the span seminorm,
    \begin{align*}
        \operatorname{span}(h_Q^*)
        &=
        \operatorname{span}(\cL_Q^\rob h_Q^*)\\
        &\leq
        \operatorname{span}
        \left(
            \cL_Q^\rob h_Q^*
            -
            \cL_Q^\rob0
        \right)
        +
        \operatorname{span}(\cL_Q^\rob0)
        \leq
        (1-\gamma_Q)\operatorname{span}(h_Q^*)
        +
        \operatorname{span}(r_{\max}).
    \end{align*}
    Rearranging gives
    \begin{align*}
        \operatorname{span}(h_Q^*)
        \leq
        \frac{\operatorname{span}(r_{\max})}
        {|\cS|\eta_Q-\sqrt{2\delta}}.
    \end{align*}
\end{proof}

\begin{repprop}{prop:extenden_robust_bellman_op}
    Suppose $\cC_k\neq\varnothing$, and define
    \begin{align*}
        \underline\eta_k
        &:=
        \min_{Q\in\cC_k}\eta_Q, &
        \gamma_k
        &:=
        |\cS|\underline\eta_k-\sqrt{2\delta} \geq |\cS| \sqrt{2\delta}.
    \end{align*}
    Then $\gamma_k\in(0,1)$ and, for every $u,v\in\R^{\cS}$,
    \begin{align*}
        \operatorname{span}(\cL_k u-\cL_k v)
        \leq
        (1-\gamma_k)\operatorname{span}(u-v).
    \end{align*}
    Consequently, $\cL_k$ admits a unique additive eigenvalue $g_k$
    and a bias function $h_k$, unique up to an additive constant,
    satisfying
    \begin{align*}
        g_k\1+h_k=\cL_kh_k.
    \end{align*}
    Moreover,
    \begin{align*}
        \operatorname{span}(h_k)
        \leq
        \frac{1}{|\cS|\sqrt{2\delta}}.
    \end{align*}
\end{repprop}

\begin{proof}
    All minima and maxima below are attained by compactness and
    continuity. The operator $\cL_k$ is monotone and additively
    homogeneous because
    \(
        \cL_k u
        =
        \max_{Q\in\cC_k}\cL_Q^\rob u
    \)
    and each $\cL_Q^\rob$ has these properties.

    Fix $u,v\in\R^{\cS}$, and define
    \(
        w:=u-v,
    \)
    and
    \(
        d(s):=\cL_k u(s)-\cL_k v(s).
    \)
    Choose
    \begin{align*}
        s_+\in\argmax_{s\in\cS}d(s),
        \qquad
        s_-\in\argmin_{s\in\cS}d(s).
    \end{align*}

    Let $Q_+\in\cC_k$ and $a_+\in\cA$ attain the maxima defining
    $\cL_k u(s_+)$, and choose
    \begin{align*}
        p_+
        \in
        \argmin_{p\in\cU_{s_+,a_+}^{Q_+}}
        p^\top v.
    \end{align*}
    Since $\cL_kv(s_+)\geq\cL_{Q_+}^\rob v(s_+)$,
    \begin{align*}
        d(s_+)
        \leq
        \sigma_{s_+,a_+}^{Q_+}(u)
        -
        \sigma_{s_+,a_+}^{Q_+}(v)
        \leq
        p_+^\top w.
    \end{align*}

    Similarly, let $Q_-\in\cC_k$ and $a_-\in\cA$ attain the maxima
    defining $\cL_k v(s_-)$, and choose
    \begin{align*}
        p_-
        \in
        \argmin_{p\in\cU_{s_-,a_-}^{Q_-}}
        p^\top u.
    \end{align*}
    Since $\cL_ku(s_-)\geq\cL_{Q_-}^\rob u(s_-)$,
    \begin{align*}
        d(s_-)
        \geq
        \sigma_{s_-,a_-}^{Q_-}(u)
        -
        \sigma_{s_-,a_-}^{Q_-}(v)
        \geq
        p_-^\top w.
    \end{align*}
    Consequently,
    \begin{align}
        \operatorname{span}(\cL_k u-\cL_k v)
        =
        d(s_+)-d(s_-)
        \leq
        (p_+-p_-)^\top w
        \leq
        \|p_+-p_-\|_{\mathrm{TV}}
        \operatorname{span}(w).
        \label{eq:extended-robust-tv}
    \end{align}

    Define the corresponding nominal rows by
    \(
        q_+
        :=
        Q_+(\cdot\mid s_+,a_+),
    \)
    and
    \(
        q_-
        :=
        Q_-(\cdot\mid s_-,a_-).
    \)
    Every coordinate of both rows is at least $\underline\eta_k$.
    Therefore,
    \begin{align*}
        \|q_+-q_-\|_{\mathrm{TV}}
        =
        1-\sum_{x\in\cS}\min\{q_+(x),q_-(x)\}
        \leq
        1-|\cS|\underline\eta_k.
    \end{align*}
    Pinsker's inequality gives
    \begin{align*}
        \|p_+-q_+\|_{\mathrm{TV}}
        \leq
        \sqrt{\frac{\delta}{2}},
        \qquad
        \|p_--q_-\|_{\mathrm{TV}}
        \leq
        \sqrt{\frac{\delta}{2}}.
    \end{align*}
    Hence,
    \begin{align*}
        \|p_+-p_-\|_{\mathrm{TV}}
        \leq
        1-|\cS|\underline\eta_k+\sqrt{2\delta}
        =
        1-\gamma_k.
    \end{align*}
    Substituting this bound into
    \eqref{eq:extended-robust-tv} proves the span contraction.

    Since $\cC_k\subseteq\overline{\mathcal M}$,
    \(
        \underline\eta_k
        \geq
        \sqrt{8\delta}
        =
        2\sqrt{2\delta},
    \)
    and therefore
    \(
        \gamma_k
        \geq
        (2|\cS|-1)\sqrt{2\delta}
        \geq|\cS|\sqrt{2\delta}
        > 0.
    \)
    Moreover, $\underline\eta_k\leq1/|\cS|$, so
    $\gamma_k<1$.

    Additive homogeneity allows $\cL_k$ to induce a contraction on
    $\R^{\cS}/\R\1$, equipped with the norm induced by the span
    seminorm. Banach's fixed-point theorem therefore gives a unique
    equivalence class $[h_k]$ and a unique scalar $g_k$ satisfying
    \begin{align*}
        g_k\1+h_k=\cL_kh_k.
    \end{align*}

    Finally,
    \(
        \cL_k0(s)
        =
        \max_{a\in\cA}r(s,a)
        =
        r_{\max}(s).
    \)
    Thus, a similar argument as in the proof of Theorem~\ref{thm:robust-bellman-fixed-point} shows that
    \begin{align*}
        \operatorname{span}(h_k)
        &\leq
        \frac{1}{|\cS|\sqrt{2\delta}},
    \end{align*}
\end{proof}

\begin{repprop}{prop:gain-comparison}
    Let $\cL,\cL'\colon\R^{\cS}\to\R^{\cS}$, where $\cS$ is finite.
    Suppose $\cL$ is monotone and additively homogeneous and
    \begin{align*}
        \cL u\geq\cL'u
        \qquad
        \text{for every }u\in\R^{\cS},
    \end{align*}
    where the inequality is componentwise. If
    \begin{align*}
        g\1+h=\cL h,
        \qquad
        g'\1+h'=\cL'h'
    \end{align*}
    for some $g,g'\in\R$ and $h,h'\in\R^{\cS}$, then $g\geq g'$.
\end{repprop}

\begin{proof}
    Let
    \begin{align*}
        c
        :=
        \max_{s\in\cS}\bigl(h'(s)-h(s)\bigr),
    \end{align*}
    so that $h'\leq h+c\1$. By domination, monotonicity, and additive
    homogeneity,
    \begin{align*}
        h'+g'\1
        =
        \cL'h'
        \leq
        \cL h'
        \leq
        \cL(h+c\1)
        =
        h+(g+c)\1.
    \end{align*}
    Choose $s^*\in\cS$ such that
    $h'(s^*)-h(s^*)=c$. Evaluating the preceding inequality at $s^*$
    gives
    \begin{align*}
        h(s^*)+c+g'
        \leq
        h(s^*)+c+g,
    \end{align*}
    and hence $g'\leq g$.
\end{proof}

\section{Proofs for regret}\label{app:regret-proofs}
\begin{repprop}{prop:beta-sum}
    For every trajectory of length $T$,
    \begin{align*}
        \sum_{k,t}^{(T)}
        \beta'_k(S_t,A_t)
        \leq
        \min\left\{
            2T,\,
            4\sqrt{
                |\cS||\cA|T
                \log\left(
                    \frac{
                        |\cS||\cA|
                        (2^{|\cS|}-2)T(T+1)
                    }{\alpha}
                \right)
            }
        \right\}.
    \end{align*}
    Consequently,
    \begin{align*}
        \sum_{k,t}^{(T)}
        \beta'_k(S_t,A_t)
        =
        \widetilde{\mathcal O}
        \left(
            |\cS|\sqrt{|\cA|T}
        \right).
    \end{align*}
\end{repprop}

\begin{proof}
    Recall that $t_k$ is the time step at which episode $k$ begins. Define
    \begin{align*}
        C
        &:=
        \frac{|\cS||\cA|(2^{|\cS|}-2)}{\alpha},
        &
        k(t)
        &:=
        \max\{j\geq1:t_j\leq t\}.
    \end{align*}
    Also recall that
    \begin{align*}
        \beta'_k(s,a)
        &:=
        \begin{cases}
            2,
            &N_{k-1}(s,a)=0,\\[2mm]
            \displaystyle
            \min\left\{
                2,\,
                \sqrt{
                    \frac{2}{N_{k-1}(s,a)}
                    \log\left(
                        C N_{k-1}(s,a)
                        \bigl(N_{k-1}(s,a)+1\bigr)
                    \right)
                }
            \right\},
            &N_{k-1}(s,a)\geq1.
        \end{cases}
    \end{align*}

    Fix $(s,a)\in\cS\times\cA$ and define
    \begin{align*}
        n
        &:=
        N_{K(T)}(s,a),
        &
        \mathcal{T}_T(s,a)
        &:=
        \left\{
            t\in\{0,\dots,T-1\}:
            (S_t,A_t)=(s,a)
        \right\}.
    \end{align*}
    If $n=0$, the contribution of $(s,a)$ is zero. Suppose $n\geq1$ and
    enumerate its visit times as
    \begin{align*}
        \mathcal{T}_T(s,a)
        &=
        \left\{
            t_1^{s,a},\dots,t_n^{s,a}
        \right\},
        &
        0\leq t_1^{s,a}
        <
        \cdots
        <
        t_n^{s,a}
        <T.
    \end{align*}
    For every $m\in\{1,\dots,n\}$, let $k_m$ denote the index of the
    episode containing the $m$-th visit to $(s,a)$, and let $x_m$ denote
    the number of visits to $(s,a)$ before that episode begins. Formally,
    \begin{align*}
        k_m
        &:=
        k\bigl(t_m^{s,a}\bigr),
        &
        x_m
        &:=
        N_{k_m-1}(s,a)
        =
        \sum_{\tau=0}^{t_{k_m}-1}
        \mathbb{I}\{(S_\tau,A_\tau)=(s,a)\}.
    \end{align*}
    Therefore,
    \begin{align*}
        \sum_{\substack{0\leq t<T\\(S_t,A_t)=(s,a)}}
        \beta'_{k(t)}(s,a)
        =
        \sum_{m=1}^{n}\beta'_{k_m}(s,a).
    \end{align*}

    Since $\beta'_k(s,a)\leq2$, the first $\min\{2,n\}$ visits contribute
    at most $2\min\{2,n\}\leq4$. For $3\leq m\leq n$, the stopping
    condition has not been met within episode $k_m$ before the $m$-th
    visit. Hence
    \begin{align*}
        m-1
        <
        \max\{2,2x_m\}.
    \end{align*}
    Since $m-1\geq2$, this implies
    \begin{align*}
        m-1
        <
        2x_m,
        \qquad
        x_m
        \geq
        \left\lceil\frac{m}{2}\right\rceil.
    \end{align*}
    Moreover, the episode begins no later than the $m$-th visit, so
    $x_m\leq m-1\leq n$.

    Define
    \(
        L_n:=\log\left(Cn(n+1)\right).
    \)
    For $3\leq m\leq n$, the preceding bounds give
    \begin{align*}
        \beta'_{k_m}(s,a)
        &\leq
        \sqrt{
            \frac{2}{x_m}
            \log\left(Cx_m(x_m+1)\right)
        }
        \leq
        2\sqrt{\frac{L_n}{m}}.
    \end{align*}
    Consequently, for $n\geq3$,
    \begin{align*}
        \sum_{\substack{0\leq t<T\\(S_t,A_t)=(s,a)}}
        \beta'_{k(t)}(s,a)
        \leq
        4
        +
        2\sqrt{L_n}
        \sum_{m=3}^{n}\frac{1}{\sqrt m}
        \leq
        4
        +
        4\sqrt{L_n}
        \left(\sqrt n-\sqrt2\right)
        \leq
        4\sqrt{nL_n}.
    \end{align*}
    The same bound holds directly for $n\in\{1,2\}$.

    Define the set of visited state-action pairs by
    \begin{align*}
        \mathcal{V}_T
        &:=
        \left\{
            (s,a)\in\cS\times\cA:
            N_{K(T)}(s,a)>0
        \right\}.
    \end{align*}
    Summing over $\mathcal{V}_T$ and applying Cauchy--Schwarz yields
    \begin{align*}
        \sum_{k,t}^{(T)}
        \beta'_k(S_t,A_t)
        &\leq
        4\sum_{(s,a)\in\mathcal{V}_T}
        \sqrt{
            N_{K(T)}(s,a)
            \log\left(
                C N_{K(T)}(s,a)(N_{K(T)}(s,a)+1)
            \right)
        }\\
        &\leq
        4\sqrt{
            T
            \sum_{(s,a)\in\mathcal{V}_T}
            \log\left(
                C N_{K(T)}(s,a)(N_{K(T)}(s,a)+1)
            \right)
        }\\
        &\leq
        4\sqrt{
            |\cS||\cA|T
            \log\left(CT(T+1)\right)
        }.
    \end{align*}
    Here we used $\sum_{s,a}N_{K(T)}(s,a)=T$ and
    $|\mathcal{V}_T|\leq|\cS||\cA|$. The pointwise bound
    $\beta'_k(s,a)\leq2$ also gives
    \begin{align*}
        \sum_{k,t}^{(T)}
        \beta'_k(S_t,A_t)
        \leq2T.
    \end{align*}

    Finally,
    \begin{align*}
        \log\left(CT(T+1)\right)
        &\leq
        |\cS|\log2
        +
        \log\left(\frac{|\cS||\cA|}{\alpha}\right)
        +
        2\log(T+1).
    \end{align*}
    Therefore,
    \begin{align*}
        \sum_{k,t}^{(T)}
        \beta'_k(S_t,A_t)
        =
        \widetilde{\mathcal O}
        \left(
            |\cS|\sqrt{|\cA|T}
        \right).
    \end{align*}
\end{proof}

For notational convenience, let $p_{s,a}:=P(\cdot\mid s,a)$, and let $e_s\in\Delta(\cS)$ denote the point mass at $s$.

\begin{lemma}\label{lem:one-step-decomp}
    Fix an episode $k$ with $\cC_k\neq\varnothing$ and a time
    $t_k\leq t<t_{k+1}$. Define the optimistic nominal transition row
    and its robust backup error by
    \begin{align*}
        q_{k,t}
        :=
        Q_k(\cdot\mid S_t,A_t),\qquad
        \varepsilon_{k,t}
        :=
        \sigma^{Q_k}_{S_t,A_t}(h_k)
        -
        p_{S_t,A_t}^{\top}h_k.
    \end{align*}
    Then
    \begin{align*}
        g_k-R_t
        &=
        h_k(S_{t+1})-h_k(S_t)
        +
        (p_{S_t,A_t}-e_{S_{t+1}})^\top h_k
        +
        \varepsilon_{k,t}.
    \end{align*}
    The three terms on the right are, respectively, the change in bias within the episode, the centered transition noise, and the optimistic robust backup error.
    Let
    \(
        \rho_{k,t}
        :=
        \left\|
            q_{k,t}-p_{S_t,A_t}
        \right\|_\mathrm{TV},
    \)
    and
    \(
        \eta_{k,t}
        :=
        \min_{x\in\cS}q_{k,t}(x).
    \)
    Thus, $\eta_{k,t}$ is the smallest coordinate of the optimistic row. With $[x]_+:=\max\{x,0\}$,
    \begin{align*}
        \varepsilon_{k,t}
        &\leq
        \left[
            \rho_{k,t}
            -
            \sqrt{
                \frac{\eta_{k,t}(e^\delta-1)}{2}
            }
        \right]_+
        \operatorname{span}(h_k).
    \end{align*}
    Hence, the KL ambiguity set absorbs part of the discrepancy between
    the optimistic and true transition rows. Notice that
    $\varepsilon_{k,t}$ need not be nonnegative; this is a one-sided
    upper bound.

    On the event $P\in\cC_k$, define
    $\underline\eta_k:=\min_{Q\in\cC_k}\eta_Q$. Then
    \begin{align*}
        \rho_{k,t}
        &\leq
        \min\left\{
            \beta'_k(S_t,A_t),
            1-|\cS|\underline\eta_k
        \right\},
        &
        \eta_{k,t}
        &\geq
        \underline\eta_k.
    \end{align*}
    Consequently,
    \begin{align*}
        \varepsilon_{k,t}
        &\leq
        \left[
            \min\left\{
                \beta'_k(S_t,A_t),
                1-|\cS|\underline\eta_k
            \right\}
            -
            \sqrt{
                \frac{\underline\eta_k(e^\delta-1)}{2}
            }
        \right]_+
        H_\delta.
    \end{align*}
    In particular, the simpler bound used in the regret analysis holds:
    \begin{align*}
        \varepsilon_{k,t}
        &\leq
        (q_{k,t}-p_{S_t,A_t})^\top h_k
        \leq
        \beta'_k(S_t,A_t)H_\delta.
    \end{align*}
\end{lemma}

\begin{proof}
    The fixed-point equation and the definitions of $Q_k$ and $\pi_k$
    give
    \begin{align*}
        g_k+h_k(S_t)
        =
        r(S_t,A_t)
        +
        \sigma^{Q_k}_{S_t,A_t}(h_k).
    \end{align*}
    Since $R_t=r(S_t,A_t)$, adding and subtracting
    $p_{S_t,A_t}^{\top}h_k$ and $h_k(S_{t+1})$ gives the stated
    decomposition.

    Let
    $p:=p_{S_t,A_t}$, $q:=q_{k,t}$,
    $\rho:=\rho_{k,t}$, and $\eta:=\eta_{k,t}$. For every
    $u\in\cU^{Q_k}_{S_t,A_t}(\delta)$,
    \begin{align}
        \varepsilon_{k,t}
        &\leq
        (u-p)^\top h_k
        \leq
        \|u-p\|_{\mathrm{TV}}\operatorname{span}(h_k). \label{eq:tv-distance-to-robust-set}
    \end{align}
    If $\rho=0$, the desired bound follows immediately. Otherwise, set
    \begin{align*}
        \lambda
        &:=
        \min\left\{
            1,\,
            \frac{1}{\rho}
            \sqrt{\frac{\eta(e^\delta-1)}{2}}
        \right\},
        &
        u_\lambda
        &:=
        (1-\lambda)q+\lambda p.
    \end{align*}
    The positive and negative parts of $p-q$ each have total mass
    $\rho$, and therefore
    $\sum_{x\in\cS}(p(x)-q(x))^2\leq2\rho^2$. It follows that
    \begin{align*}
        D_{\mathrm{KL}}(u_\lambda\|q)
        \leq
        \log\left(
            1+
            \sum_{x\in\cS}
            \frac{(u_\lambda(x)-q(x))^2}{q(x)}
        \right)
        \leq
        \log\left(
            1+\frac{2\lambda^2\rho^2}{\eta}
        \right)
        \leq
        \delta.
    \end{align*}
    Thus $u_\lambda\in\cU^{Q_k}_{S_t,A_t}(\delta)$. Moreover,
    \begin{align*}
        \|p-u_\lambda\|_{\mathrm{TV}}
        &=
        (1-\lambda)\rho
        =
        \left[
            \rho-\sqrt{\frac{\eta(e^\delta-1)}{2}}
        \right]_+.
    \end{align*}
    Substituting $u_\lambda$ into \eqref{eq:tv-distance-to-robust-set} proves
    the first inequality. Intuitively, $u_\lambda$ moves from the
    optimistic row toward the true row while satisfying the KL
    constraint.

    Now suppose $P\in\cC_k$. Since both $P$ and $Q_k$ belong to the
    confidence set,
    \begin{align*}
        \rho_{k,t}
        \leq
        \frac{1}{2}
        \left(
            \left\|
                q_{k,t}
                -
                \widehat P_{k-1}(\cdot\mid S_t,A_t)
            \right\|_1
            +
            \left\|
                p_{S_t,A_t}
                -
                \widehat P_{k-1}(\cdot\mid S_t,A_t)
            \right\|_1
        \right)
        \leq
        \beta'_k(S_t,A_t).
    \end{align*}
    Moreover, every coordinate of both rows is at least
    $\underline\eta_k$, so
    \begin{align*}
        \rho_{k,t}
        =
        1-
        \sum_{x\in\cS}
        \min\left\{
            p_{S_t,A_t}(x),q_{k,t}(x)
        \right\}\leq
        1-|\cS|\underline\eta_k.
    \end{align*}
    We also have $\eta_{k,t}\geq\underline\eta_k$. Combining these bounds with $\operatorname{span}(h_k)\leq H_\delta$ from Proposition~\ref{prop:extenden_robust_bellman_op} proves the second inequality.

    Finally, we have
    \begin{align*}
        \varepsilon_{k,t}
        \leq
        (q_{k,t}-p_{S_t,A_t})^\top h_k
        \leq
        \frac{1}{2}
        \|q_{k,t}-p_{S_t,A_t}\|_1
        \operatorname{span}(h_k)
        \leq
        \beta'_k(S_t,A_t)H_\delta.
    \end{align*}
\end{proof}

\begin{proposition}\label{prop:telescoping}
    For every $1\leq n\leq T$ and $k\leq K(n)$,
    \begin{align*}
        \sum_{t=t_k}^{t_k+\bar\tau_k(n)-1}
        \bigl(h_k(S_{t+1})-h_k(S_t)\bigr)
        \leq
        \operatorname{span}(h_k)
        \leq
        H_\delta.
    \end{align*}
\end{proposition}

\begin{proof}
    Fix $n\leq T$ and $k\leq K(n)$. Since $h_k$ remains fixed throughout
    episode $k$, all intermediate terms cancel, leaving
    \begin{align*}
        \sum_{t=t_k}^{t_k+\bar\tau_k(n)-1}
        \bigl(h_k(S_{t+1})-h_k(S_t)\bigr)
        =
        h_k(S_{t_k+\bar\tau_k(n)})-h_k(S_{t_k})
        \leq
        \operatorname{span}(h_k)
        \leq
        H_\delta,
    \end{align*}
    where the final inequality follows from Proposition~\ref{prop:extenden_robust_bellman_op}.
\end{proof}

\begin{lemma}\label{lem:navigation-error}
    With probability at least $1-\alpha$, simultaneously for
    $0\leq n\leq T$,
    \begin{align*}
        \sum_{k,t}^{(n)}
        (p_{S_t,A_t}-e_{S_{t+1}})^\top h_k
        \leq
        H_\delta
        \min\left\{
            n,\,
            \sqrt{\frac{T}{2}\log(1/\alpha)}
        \right\}.
    \end{align*}
\end{lemma}

\begin{proof}
    Let $k(t)$ denote the episode active at time $t$, and let $\mathcal F_t$
    contain all information available after $A_t$ is chosen and before
    $S_{t+1}$ is observed. Define
    \(
        Z_t:=(p_{S_t,A_t}-e_{S_{t+1}})^\top h_{k(t)}.
    \)
    Since $h_{k(t)}$ is selected before $S_{t+1}$ is sampled and
    $S_{t+1}$ is conditionally distributed according to
    $p_{S_t,A_t}$,
    \(
        \E[Z_t\mid\mathcal F_t]=0.
    \)

    Conditionally on $\mathcal F_t$, the possible values of $Z_t$ lie in an
    interval of width
    $\operatorname{span}(h_{k(t)})\leq H_\delta$. The conditional
    Hoeffding lemma therefore gives
    \(
        \E[e^{\lambda Z_t}\mid\mathcal F_t]
        \leq e^{\lambda^2H_\delta^2/8}
    \)
    for every $\lambda>0$. Consequently,
    \begin{align*}
        \exp\left(
            \lambda\sum_{t=0}^{n-1}Z_t
            -
            \frac{\lambda^2H_\delta^2n}{8}
        \right),
        \qquad 0\leq n\leq T,
    \end{align*}
    is a nonnegative supermartingale. Ville's inequality then yields, for
    every $x>0$,
    \begin{align*}
        \Pr\left(
            \max_{1\leq n\leq T}
            \sum_{t=0}^{n-1}Z_t>x
        \right)
        \leq
        \exp\left(
            -\lambda x+\frac{\lambda^2H_\delta^2T}{8}
        \right).
    \end{align*}
    Optimizing over $\lambda$ gives the maximal Hoeffding inequality
    \begin{align*}
        \Pr\left(
            \max_{1\leq n\leq T}
            \sum_{t=0}^{n-1}Z_t>x
        \right)
        \leq
        \exp\left(
            -\frac{2x^2}{TH_\delta^2}
        \right).
    \end{align*}
    The result follows by taking \(x=H_\delta\sqrt{T\log(1/\alpha)/2}\). Moreover,
    $Z_t\leq H_\delta$ deterministically, so
    $\sum_{t=0}^{n-1}Z_t\leq nH_\delta$. Combining the two bounds and
    rewriting the prefix sum in truncated-episode notation proves the claim.
\end{proof}

\begin{repthm}{thm:B-upper-bound}
    There is an event of probability at least $1-2\alpha$, contained in the event of Lemma~\ref{lem:kernel-concentration}, on which
    \begin{align*}
        B(T)
        &\leq
        H_\delta
        \left(
            K(T)
            +
            \sqrt{\frac{T}{2}\log(1/\alpha)}
            +
            \Sigma_\beta(T)
        \right)
    \end{align*}
\end{repthm}

\begin{proof}
    Take the intersection of the events in Lemmas~\ref{lem:kernel-concentration}
    and~\ref{lem:navigation-error}. The union bound gives probability at
    least $1-2\alpha$. On this intersection, let $n^*$ attain the maximum in the definition of $B(T)$. If $n^*=0$, then $B(T)=0$ and the claim is immediate. Suppose therefore that $n^*\geq1$. Summing the exact decomposition in Lemma~\ref{lem:one-step-decomp} up to time $n^*$ gives
    \begin{align*}
        B(T)
        &=
        \sum_{k,t}^{(n^*)}
        \bigl(h_k(S_{t+1})-h_k(S_t)\bigr)
        +
        \sum_{k,t}^{(n^*)}
        (p_{S_t,A_t}-e_{S_{t+1}})^\top h_k
        +
        \sum_{k,t}^{(n^*)}\varepsilon_{k,t}.
    \end{align*}

    By Proposition~\ref{prop:telescoping}, the first sum is at most $\sum_{k=1}^{K(n^*)}\operatorname{span}(h_k)$. Since the event in Lemma~\ref{lem:navigation-error} holds simultaneously over all prefixes, it can be applied at the data-dependent prefix $n^*$, giving
    \(
        H_\delta
        \min\{n^*,\sqrt{T\log(1/\alpha)/2}\}.
    \)
    Consequently,
    \begin{align*}
        B(T)
        &\leq
        \sum_{k=1}^{K(n^*)}\operatorname{span}(h_k)
        +
        H_\delta
        \min\left\{
            n^*,\,
            \sqrt{\frac{T}{2}\log(1/\alpha)}
        \right\}\\
        &\quad+
        \sum_{k,t}^{(n^*)}
        \left[
            \min\left\{
                \beta'_k(S_t,A_t),
                1-|\cS|\underline\eta_k
            \right\}
            -
            \sqrt{
                \frac{\underline\eta_k(e^\delta-1)}{2}
            }
        \right]_+
        \operatorname{span}(h_k).
    \end{align*}
    Finally, the expression inside the positive part is at most $\beta'_k(S_t,A_t)$. Therefore, using $\operatorname{span}(h_k)\leq H_\delta$, $K(n^*)\leq K(T)$, $n^*\leq T$, and the nonnegativity of the confidence radii,
    \begin{align*}
        B(T)
        &\leq
        H_\delta
        \left(
            K(n^*)
            +
            \min\left\{
                n^*,\,
                \sqrt{\frac{T}{2}\log(1/\alpha)}
            \right\}
            +
            \sum_{k,t}^{(n^*)}\beta'_k(S_t,A_t)
        \right)\\
        &\leq
        H_\delta
        \left(
            K(T)
            +
            \sqrt{\frac{T}{2}\log(1/\alpha)}
            +
            \Sigma_\beta(T)
        \right).
    \end{align*}
\end{proof}

\begin{repprop}{prop:strong-duality}
    By strong duality, we have
    \begin{align*}
        \sigma_\delta(q,u)
        =
        \sup_{\lambda>0}
        \left\{
            -\lambda\delta
            -
            \lambda\log\left(\sum_j q_j e^{-u_j/\lambda}\right)
        \right\}.
    \end{align*}
\end{repprop}

\begin{proof}
    Consider the equivalent primal formulation
    \begin{align*}
        \underset{q'\geq0,\,\sum_iq_i'=1}{\min}
        \left\{
            \sum_iq_i'u_i:
            \sum_iq_i'\log\frac{q_i'}{q_i}\leq\delta
        \right\}.
    \end{align*}
    Since $q'=q$ lies in the relative interior of the simplex, Slater's condition holds, and hence strong duality applies. For
    $\lambda\geq0$ and $\nu\in\R$, the Lagrangian is
    \begin{align*}
        L(q',\lambda,\nu)
        =
        \sum_iq_i'u_i
        +
        \lambda\left(
            \sum_iq_i'\log\frac{q_i'}{q_i}-\delta
        \right)
        +
        \nu\left(\sum_iq_i'-1\right).
    \end{align*}
    For $\lambda>0$, the minimizer of the Lagrangian over $q'\geq0$ is
    strictly positive, and the stationarity condition yields
    \begin{align*}
        u_i
        +
        \lambda\left(\log\frac{q_i'}{q_i}+1\right)
        +
        \nu
        =
        0.
    \end{align*}
    Therefore,
    \begin{align*}
        q_i'
        =
        q_i\exp\left(-\frac{u_i+\nu}{\lambda}-1\right).
    \end{align*}
    Maximizing the dual function over $\nu$ enforces
    $\sum_iq_i'=1$, and hence
    \begin{align*}
        q_i'
        =
        \frac{q_i e^{-u_i/\lambda}}
        {\sum_j q_j e^{-u_j/\lambda}}.
    \end{align*}
    Thus, the minimizing distribution exponentially shifts probability toward
    coordinates with smaller values of $u_i$, with $\lambda$ controlling the
    strength of this shift. Substituting the minimizing distribution into the
    Lagrangian gives
    \begin{align*}
        \sigma_\delta(q,u)
        =
        \sup_{\lambda>0}
        \left\{
            -\lambda\delta
            -
            \lambda\log\left(\sum_j q_j e^{-u_j/\lambda}\right)
        \right\}.
    \end{align*}
    Finally, although the dual problem formally allows $\lambda=0$, its value
    at $\lambda=0$ is $\min_i u_i$, and
    \begin{align*}
        \lim_{\lambda\downarrow0}
        \left\{
            -\lambda\delta
            -
            \lambda\log\left(\sum_jq_j e^{-u_j/\lambda}\right)
        \right\}
        =
        \min_i u_i.
    \end{align*}
    Therefore, restricting the supremum to $\lambda>0$ does not change its
    value.
\end{proof}

\begin{definition}\label{def:Phi}
    For $\lambda>0$, define
    \begin{align*}
        \Phi(q,\lambda;u)
        :=
        -\lambda\delta
        -
        \lambda\log\left(\sum_jq_je^{-u_j/\lambda}\right).
    \end{align*}
\end{definition}

\begin{proposition}\label{prop:Phi-lipschitz}
    Let $q,\widehat q\in\Delta(\cS)$ satisfy
    $\min_iq_i\geq\eta$ and $\min_i\widehat q_i\geq\eta$ for some
    $\eta>0$. Then
    \begin{align*}
        |\Phi(q,\lambda;u)-\Phi(\widehat q,\lambda;u)|
        \leq
        \frac{\lambda}{2\eta}\|q-\widehat q\|_1
    \end{align*}
\end{proposition}

\begin{proof}
    Define $q_t:=\widehat q+t(q-\widehat q)$ for $t\in[0,1]$. Then
    $q_t\in\Delta(\cS)$ and $(q_t)_i\geq\eta$. Let
    $d:=q-\widehat q$, and denote the largest and smallest values of
    $e^{-u_i/\lambda}$ by $w_{\max}$ and $w_{\min}$, respectively.
    By the mean value theorem, for some $t^*\in(0,1)$,
    \begin{align*}
        |\Phi(q,\lambda;u)-\Phi(\widehat q,\lambda;u)|
        =
        \left|
            \left.\frac{d}{dt}\Phi(q_t,\lambda;u)\right|_{t=t^*}
        \right|
        =
        \lambda
        \frac{
            \left|\sum_i d_i e^{-u_i/\lambda}\right|
        }{
            \sum_j(q_{t^*})_je^{-u_j/\lambda}
        }.
    \end{align*}
    Since $\sum_i d_i=0$, the positive and negative parts of $d$ have the same total mass:
    \begin{align*}
        \sum_i(d_i)_+
        =
        \sum_i(-d_i)_+
        =
        \frac{\|d\|_1}{2}.
    \end{align*}
    Thus, writing $w_i=e^{-u_i/\lambda}$,
    \begin{align*}
        \left|\sum_i d_iw_i\right|
        \leq
        \frac{w_{\max}-w_{\min}}{2}\|d\|_1.
    \end{align*}
    Moreover, $q_{t^*}$ assigns at least mass $\eta$ to a coordinate attaining
    $w_{\max}$, while all remaining weights are at least $w_{\min}$. Therefore,
    \begin{align*}
        \sum_j(q_{t^*})_je^{-u_j/\lambda}
        \geq
        \eta w_{\max}+(1-\eta)w_{\min}.
    \end{align*}
    Since
    $w_{\min}/w_{\max}=e^{-\operatorname{span}(u)/\lambda}$, combining these bounds gives
    \begin{align*}
        |\Phi(q,\lambda;u)-\Phi(\widehat q,\lambda;u)|
        &\leq
        \lambda
        \frac{w_{\max}-w_{\min}}
        {2\left(\eta w_{\max}+(1-\eta)w_{\min}\right)}
        \|q-\widehat q\|_1\\
        &=
        \frac{
            \lambda\left(1-e^{-\operatorname{span}(u)/\lambda}\right)
        }{
            2\left(
                \eta+(1-\eta)e^{-\operatorname{span}(u)/\lambda}
            \right)
        }
        \|q-\widehat q\|_1
        \leq
        \frac{\lambda}{2\eta}\|q-\widehat q\|_1.
    \end{align*}
\end{proof}

\begin{lemma}\label{lem:dual-multiplier-bound}
    For $\delta>0$, extend the dual objective continuously to
    $\lambda=0$, and let $\lambda^*(q,u,\delta)$ be a maximizer of $\Phi(q,\lambda;u)$ over
    $\lambda\geq0$. Then
    \begin{align*}
        \lambda^*(q,u,\delta)
        \leq
        \sqrt{\frac{\V_q(u)}{2\delta}}
        +\frac{q^\top u-\min_i u_i}{3}
        \leq
        \sqrt{\frac{\V_q(u)}{2\delta}}
        +\frac{1}{3}\operatorname{span}(u).
    \end{align*}
    Here, $\V_q(u):=\sum_{i\in\cS}q_i\bigl(u_i-q^\top u\bigr)^2$ denotes the variance of $u$ under $q$.
\end{lemma}

\begin{proof}
    The dual objective is continuous at $\lambda=0$ and tends to
    $-\infty$ as $\lambda\to\infty$, so a maximizer exists. If
    $\lambda^*=0$, the claim is immediate. Hence, suppose that
    $\lambda^*>0$.

    Let $m_q:=q^\top u$, $Y:=m_q-u$, and
    $b:=m_q-\min_i u_i\leq\operatorname{span}(u)$. Then
    $q^\top Y=0$, $\V_q(Y)=\V_q(u)$, and $Y\leq b$. With
    $t=1/\lambda$, define
    $\psi_q(t):=\log\E_q[e^{tY}]$. Then
    \begin{align*}
        \sigma_\delta(q,u)
        =
        m_q-\inf_{t>0}\frac{\delta+\psi_q(t)}{t}.
    \end{align*}
    Since $t^*:=1/\lambda^*$ is an interior minimizer,
    \begin{align*}
        \delta
        =
        t^*\psi_q'(t^*)-\psi_q(t^*)
        =
        \int_0^{t^*}s\psi_q''(s)\,ds.
    \end{align*}
    Moreover, Jensen's inequality gives
    $\E_q[e^{sY}]\geq1$, and therefore
    \begin{align*}
        \psi_q''(s)
        &=
        \frac{\E_q[Y^2e^{sY}]}{\E_q[e^{sY}]}
        -
        \left(
            \frac{\E_q[Ye^{sY}]}{\E_q[e^{sY}]}
        \right)^2
        \leq
        \frac{\E_q[Y^2e^{sY}]}{\E_q[e^{sY}]}
        \leq
        e^{bs}\V_q(u).
\end{align*}
    Thus, the variance controls the local curvature, while $b$ controls
    how quickly this curvature can grow under exponential tilting.

    If $bt^*\geq3$, then
    $\lambda^*\leq b/3$, which is sufficient. Otherwise, a
    Bernstein-type power-series bound gives
    \begin{align*}
        \delta
        \leq
        \V_q(u)\int_0^{t^*}se^{bs}\,ds
        \leq
        \V_q(u)\frac{(bt^* - 1)e^{bt^*}+1}{b^2}
        \leq
        \frac{\V_q(u)(t^*)^2}
        {2\left(1-bt^*/3\right)^2}.
    \end{align*}
    Indeed, for $0\leq x<3$,
    \begin{align*}
        (x-1)e^x+1
        =
        \sum_{n=2}^\infty\frac{n-1}{n!}x^n
        \leq
        \sum_{n=2}^\infty
        \frac{n-1}{2\cdot3^{n-2}}x^n
        =
        \frac{x^2}{2(1-x/3)^2},
    \end{align*}
    where the inequality follows from
    $n!\geq2\cdot3^{n-2}$ for every $n\geq2$.
    Taking square roots and rearranging yields
    \begin{align*}
        \lambda^*
        \leq
        \sqrt{\frac{\V_q(u)}{2\delta}}+\frac{b}{3}.
    \end{align*}
    The result follows from $b\leq\operatorname{span}(u)$.
\end{proof}

\begin{lemma}\label{lem:local-adversarial-sensitivity}
    Fix a distribution $q\in\Delta(\cS)$ with full support, a nonconstant
    vector $u\in\R^{|\cS|}$, and $\delta>0$. Suppose that the dual supremum
    is attained at some $\lambda^*>0$. Define
    \begin{align*}
        p_i^*
        :=
        \frac{q_i e^{-u_i/\lambda^*}}
        {\sum_{j\in\cS}q_j e^{-u_j/\lambda^*}},
        \qquad
        \ell_i^*:=\frac{p_i^*}{q_i}.
    \end{align*}
    Then $\sigma_\delta(\cdot,u)$ is differentiable at $q$, relative to the
    simplex, and for every $d\in\R^{|\cS|}$ satisfying $\sum_i d_i=0$,
    \begin{align*}
        D_q\sigma_\delta(q,u)[d]
        =
        -\lambda^*\sum_{i\in\cS}\ell_i^*d_i.
    \end{align*}
    Moreover,
    \begin{align*}
        \lim_{\varepsilon\downarrow0}
        \frac{1}{\varepsilon}
        \sup_{\substack{\bar q\in\Delta(\cS)\\
        \|\bar q-q\|_1\leq\varepsilon}}
        \left|
            \sigma_\delta(\bar q,u)-\sigma_\delta(q,u)
        \right|
        =
        \frac{\lambda^*}{2}\operatorname{span}(\ell^*).
    \end{align*}
\end{lemma}

\begin{proof}
    For $\lambda>0$, let
    $p_i(\lambda)\propto q_i e^{-u_i/\lambda}$. Direct differentiation gives
    \begin{align*}
        \frac{\partial^2\Phi}{\partial\lambda^2}(q,\lambda;u)
        =
        -\frac{\V_{p(\lambda)}(u)}{\lambda^3}
        <0.
    \end{align*}
    The inequality follows because $q$, and hence $p(\lambda)$, has full
    support and $u$ is nonconstant. Thus $\Phi(q,\cdot;u)$ is strictly
    concave, so the maximizer $\lambda^*$ is unique.

    Since $\lambda^*$ is an interior maximizer and the second derivative is
    nonzero, the implicit function theorem shows that the maximizing
    multiplier varies smoothly with the nominal distribution near $q$.
    Differentiating the dual representation and using the first-order
    condition for $\lambda^*$ therefore gives, for every zero-sum direction
    $d$,
    \begin{align*}
        D_q\sigma_\delta(q,u)[d]
        =
        \sum_{i\in\cS}
        \partial_{q_i}\Phi(q,\lambda^*;u)d_i
        =
        -\lambda^*
        \sum_{i\in\cS}
        \frac{e^{-u_i/\lambda^*}}
        {\sum_jq_je^{-u_j/\lambda^*}}d_i
        =
        -\lambda^*\sum_{i\in\cS}\ell_i^*d_i.
    \end{align*}

    Since $\sigma_\delta(\cdot,u)$ is differentiable at $q$ relative to the
    simplex, every feasible perturbation $d$ satisfies
    \begin{align*}
        \sigma_\delta(q+d,u)-\sigma_\delta(q,u)
        =
        -\lambda^*\sum_i\ell_i^*d_i+o(\|d\|_1)
    \end{align*}
    as $d\to0$, where the remainder is uniform over all such perturbations. Since $\sum_i d_i=0$, subtracting the midpoint between the largest and smallest coordinates of $\ell^*$ does not change the inner product. Hence,
    \begin{align*}
        \left|\sum_i\ell_i^*d_i\right|
        \leq
        \frac{1}{2}\operatorname{span}(\ell^*)\|d\|_1.
    \end{align*}
    For $i\in\argmin_x\ell_x^*$ and $j\in\argmax_x\ell_x^*$, equality holds for $d=(\varepsilon/2)(e_i-e_j)$. Because $q$ has full support, this direction remains feasible for all sufficiently small $\varepsilon$. Taking the supremum in the differentiability expansion and letting $\varepsilon\downarrow0$ proves the result.
\end{proof}

\begin{definition}\label{def:local-condition-number}
    Under the assumptions and notation of
    Lemma~\ref{lem:local-adversarial-sensitivity}, define the local robust
    condition number of the KL-robust backup, with respect to $\ell_1$
    perturbations of $q$, by
    \begin{align*}
        \kappa_{\mathrm{loc}}(q,u,\delta)
        &:=
        \frac{\lambda^*}{2}\operatorname{span}(\ell^*)
        =
        \frac{\lambda^*}{2}
        \left(
            \max_{i\in\cS}\frac{p_i^*}{q_i}
            -
            \min_{i\in\cS}\frac{p_i^*}{q_i}
        \right).
    \end{align*}
\end{definition}

\begin{corollary}\label{cor:finite-local-perturbation}
    Under the assumptions of
    Lemma~\ref{lem:local-adversarial-sensitivity}, there exists
    $\varepsilon_0>0$ such that, for every
    $0<\varepsilon\leq\varepsilon_0$, there exists
    $\bar q_\varepsilon\in\Delta(\cS)$ satisfying
    \begin{align*}
        \|\bar q_\varepsilon-q\|_1
        &=
        \varepsilon, \qquad
        \sigma_\delta(\bar q_\varepsilon,u)-\sigma_\delta(q,u)
        \geq
        \varepsilon\kappa_{\mathrm{loc}}(q,u,\delta).
    \end{align*}
\end{corollary}

\begin{proof}
    Choose
    $i_+\in\arg\max_i\ell_i^*$ and
    $i_-\in\arg\min_i\ell_i^*$, and set
    $\varepsilon_0:=q_{i_+}$. For
    $0<\varepsilon\leq\varepsilon_0$, define
    \begin{align*}
        \bar q_\varepsilon
        :=
        q+\frac{\varepsilon}{2}
        \left(e_{i_-}-e_{i_+}\right).
    \end{align*}
    Thus $\bar q_\varepsilon$ transfers $\varepsilon/2$ probability mass
    from the coordinate most amplified by the adversarial optimizer to the
    one least amplified. Since $q$ has full support,
    $\bar q_\varepsilon\in\Delta(\cS)$ and
    $\|\bar q_\varepsilon-q\|_1=\varepsilon$.

    Evaluating the dual objective at the multiplier $\lambda^*$ gives
    \begin{align*}
        \sigma_\delta(\bar q_\varepsilon,u)-\sigma_\delta(q,u)
        &\geq
        \Phi(\bar q_\varepsilon,\lambda^*;u)
        -\Phi(q,\lambda^*;u) \\
        &=
        -\lambda^*
        \log\left(
            1-\frac{\varepsilon}{2}\operatorname{span}(\ell^*)
        \right)
        \geq
        \frac{\varepsilon\lambda^*}{2}
        \operatorname{span}(\ell^*),
    \end{align*}
    where the last inequality follows from
    $-\log(1-x)\geq x$. The final expression equals
    $\varepsilon\kappa_{\mathrm{loc}}(q,u,\delta)$.
\end{proof}

\begin{proposition}\label{prop:boundary-ill-conditioning}
    Fix $\delta>0$. For all sufficiently small $\eta>0$, let
    \begin{align*}
        q^{(\eta)}:=(\eta,1-\eta),
        \qquad
        u:=(0,1).
    \end{align*}
    Then $\min_i q_i^{(\eta)}=\eta$, $\operatorname{span}(u)=1$, and
    \begin{align*}
        \kappa_{\mathrm{loc}}(q^{(\eta)},u,\delta)
        \sim
        \frac{\delta}{2\eta\log^2(1/\eta)}
        \qquad\text{as }\eta\downarrow0.
    \end{align*}
    In particular,
    $\kappa_{\mathrm{loc}}(q^{(\eta)},u,\delta)\to\infty$.
\end{proposition}

\begin{proof}
    \leavevmode Write the KL-adversarial minimizer as $p^*=(x_\eta,1-x_\eta)$, i.e.,
    \begin{align*}
        p^*
        \in
        \arg\min_{\substack{p\in\Delta(\{0,1\})\\
        D_{\KL}(p\|q^{(\eta)})\leq\delta}}
        p^\top u.
    \end{align*}
    Since $u=(0,1)$, the adversary maximizes $x_\eta$. For $\eta<e^{-\delta}$, placing all mass on state $0$ is infeasible because
    $D_{\KL}((1,0)\|q^{(\eta)})=\log(1/\eta)>\delta$. Moreover, the binary KL divergence is strictly increasing in $x$ on $[\eta,1]$. Hence $\eta<x_\eta<1$, and the constraint is active:
    \begin{align*}
        x_\eta\log\frac{x_\eta}{\eta}
        +(1-x_\eta)\log\frac{1-x_\eta}{1-\eta}
        =\delta.
    \end{align*}
    Equivalently,
    \begin{align*}
        \delta
        =
        x_\eta\log\frac1\eta
        +x_\eta\log x_\eta
        +(1-x_\eta)\log(1-x_\eta)
        -(1-x_\eta)\log(1-\eta).
    \end{align*}
    Since
    $x\log x+(1-x)\log(1-x)\geq-\log 2$ and the last term is nonnegative, this identity gives $x_\eta\log(1/\eta)\leq\delta+\log 2$, and therefore $x_\eta\to0$ as $\eta\downarrow0$. Returning to the same identity, all terms other than $x_\eta\log(1/\eta)$ now converge to zero. Thus
    \begin{align*}
        x_\eta\log\frac1\eta\to\delta,
        \qquad
        x_\eta\sim\frac{\delta}{\log(1/\eta)}.
    \end{align*}

    By the primal-dual relation, we have
    \begin{align*}
        \frac{p_0^*/q_0^{(\eta)}}{p_1^*/q_1^{(\eta)}}
        =
        \frac{e^{-u_0/\lambda_\eta^*}}{e^{-u_1/\lambda_\eta^*}}
        =
        e^{1/\lambda_\eta^*},
    \end{align*}
    and hence,
    \begin{align*}
        \frac{1}{\lambda_\eta^*}
        =
        \log\left(
            \frac{x_\eta(1-\eta)}
            {\eta(1-x_\eta)}
        \right)
        \sim\log\frac1\eta,
        \qquad
        \operatorname{span}\left(\frac{p^*}{q^{(\eta)}}\right)
        =
        \frac{x_\eta-\eta}{\eta(1-\eta)}
        \sim
        \frac{\delta}{\eta\log(1/\eta)}.
    \end{align*}
    Substituting these two estimates into the definition of $\kappa_{\mathrm{loc}}$ proves the stated asymptotic.
\end{proof}

\begin{lemma}\label{lem:two-point-estimation}
    Consider two candidate models indexed by $\xi\in\{+,-\}$. Under model
    $\xi$, the observation $X$ has distribution $P_\xi$, and the target
    parameter equals $\theta_\xi\in\R$. The two pairs
    $(P_+,\theta_+)$ and $(P_-,\theta_-)$ are fixed, but the estimator
    $\widehat\theta=\widehat\theta(X)$ does not know which model generated
    the observation. If
    \begin{align*}
        D_{\KL}(P_+\|P_-)\leq\frac14,
    \end{align*}
    then every estimator satisfies
    \begin{align*}
        \max_{\xi\in\{+,-\}}
        \E_{X\sim P_\xi}
        \left[
            |\widehat\theta(X)-\theta_\xi|
        \right]
        \geq
        \frac14|\theta_+-\theta_-|.
    \end{align*}
\end{lemma}

\begin{proof}
    If $\theta_+=\theta_-$, the claim is trivial. Let
    $\mu:=P_++P_-$, and denote the Radon--Nikodym derivatives of $P_+$ and
    $P_-$ with respect to $\mu$ by
    \begin{align*}
        f_+:=\frac{dP_+}{d\mu},
        \qquad
        f_-:=\frac{dP_-}{d\mu}.
    \end{align*}
    Since $\int f_+\,d\mu=\int f_-\,d\mu=1$, we have
    \begin{align*}
        \int\min\{f_+,f_-\}\,d\mu
        &=
        1-\frac12\int|f_+-f_-|\,d\mu =
        1-\TV(P_+,P_-).
    \end{align*}
    Moreover, pointwise on the sample space,
    \begin{align*}
        f_+|\widehat\theta-\theta_+|
        +f_-|\widehat\theta-\theta_-|
        \geq
        \min\{f_+,f_-\}|\theta_+-\theta_-|.
    \end{align*}
    Integrating both sides with respect to $\mu$ therefore gives
    \begin{align*}
        &\E_+\left[|\widehat\theta-\theta_+|\right]
        +\E_-\left[|\widehat\theta-\theta_-|\right]
        \geq
        |\theta_+-\theta_-|
        \int\min\{f_+,f_-\}\,d\mu
        =
        |\theta_+-\theta_-|
        \left(1-\TV(P_+,P_-)\right).
    \end{align*}
    By Pinsker's inequality,
    $\TV(P_+,P_-)\leq 1/(2\sqrt{2})$. Hence
    \begin{align*}
        \max_{\xi\in\{+,-\}}
        \E_\xi\left[|\widehat\theta-\theta_\xi|\right]
        &\geq
        \frac12\left(1-\frac{1}{2\sqrt{2}}\right)
        |\theta_+-\theta_-|
        >
        \frac14|\theta_+-\theta_-|.
    \end{align*}
\end{proof}

\begin{lemma}\label{lem:backup-estimation-lower-bound}
    Fix $q\in\Delta(\cS)$ with full support, $u\in\R^{|\cS|}$, and
    $\delta>0$. Suppose the assumptions of
    Lemma~\ref{lem:local-adversarial-sensitivity} hold, and let
    \begin{align*}
        \kappa_{\mathrm{loc}}(q,u,\delta)
        =
        \frac{\lambda^*}{2}\operatorname{span}(\ell^*).
    \end{align*}
    Choose
    \begin{align*}
        i_{\max}\in\arg\max_{i\in\cS}\ell_i^*,
        \qquad
        i_{\min}\in\arg\min_{i\in\cS}\ell_i^*,
        \qquad
        \eta_*:=\min\{q_{i_{\max}},q_{i_{\min}}\}.
    \end{align*}
    Then there exists $N_0<\infty$ such that, for every $N\geq N_0$,
    there are distributions $q^+,q^-\in\Delta(\cS)$ satisfying
    \begin{align*}
        \|q^+-q\|_1\leq\sqrt{\frac{\eta_*}{N}},
        \qquad
        \|q^--q\|_1\leq\sqrt{\frac{\eta_*}{N}},
    \end{align*}
    for which every estimator $\widehat\sigma_N$ based on $N$ i.i.d. samples
    satisfies
    \begin{align*}
        \max_{\bar q\in\{q^+,q^-\}}
        \E_{(\bar q)^{\otimes N}}
        \left[
            \left|\widehat\sigma_N-\sigma_\delta(\bar q,u)\right|
        \right]
        \geq
        \frac18\,
        \kappa_{\mathrm{loc}}(q,u,\delta)
        \sqrt{\frac{\eta_*}{N}}.
    \end{align*}
\end{lemma}

\begin{proof}
    If $\kappa_{\mathrm{loc}}(q,u,\delta)=0$, the claim is immediate.
    Otherwise, $i_{\max}\neq i_{\min}$. Let
    \begin{align*}
        d:=\frac12(e_{i_{\max}}-e_{i_{\min}}),
        \qquad
        \rho:=\frac23\sqrt{\frac{\eta_*}{N}},
        \qquad
        q^+:=q+\rho d,
        \qquad
        q^-:=q.
    \end{align*}
    Then $\sum_i d_i=0$ and $\|d\|_1=1$. For all sufficiently large $N$,
    $\rho\leq\eta_*$, so $q^+$ has full support. Moreover,
    $\|q^+-q\|_1=\rho\leq\sqrt{\eta_*/N}$ and
    $\|q^--q\|_1=0$.

    By Lemma~\ref{lem:local-adversarial-sensitivity},
    $\left|D_q\sigma_\delta(q,u)[d]\right|
    =\kappa_{\mathrm{loc}}(q,u,\delta)$. Differentiability at $q$ therefore
    gives, after increasing $N_0$ if necessary,
    \begin{align*}
        \left|\sigma_\delta(q^+,u)-\sigma_\delta(q^-,u)\right|
        =
        \rho\kappa_{\mathrm{loc}}(q,u,\delta)+o(\rho)
        \geq
        \frac34\rho\kappa_{\mathrm{loc}}(q,u,\delta).
    \end{align*}

    Using
    $D_{\KL}(p\|r)\leq\sum_i(p_i-r_i)^2/r_i$, we obtain
    \begin{align*}
        D_{\KL}\left((q^+)^{\otimes N}\middle\|(q^-)^{\otimes N}\right)
        =
        N D_{\KL}(q^+\|q)
        \leq
        \frac{N\rho^2}{4}
        \left(
            \frac{1}{q_{i_{\max}}}
            +
            \frac{1}{q_{i_{\min}}}
        \right)
        \leq
        \frac{N\rho^2}{2\eta_*}
        =
        \frac29
        <
        \frac14.
    \end{align*}
    Applying Lemma~\ref{lem:two-point-estimation} with data distributions
    $(q^+)^{\otimes N}$ and $(q^-)^{\otimes N}$ gives
    \begin{align*}
        \max_{\bar q\in\{q^+,q^-\}}
        \E_{(\bar q)^{\otimes N}}
        \left[
            \left|\widehat\sigma_N-\sigma_\delta(\bar q,u)\right|
        \right]
        &\geq
        \frac14
        \left|\sigma_\delta(q^+,u)-\sigma_\delta(q^-,u)\right| \\
        &\geq
        \frac{3}{16}\rho\kappa_{\mathrm{loc}}(q,u,\delta) \\
        &=
        \frac18\,
        \kappa_{\mathrm{loc}}(q,u,\delta)
        \sqrt{\frac{\eta_*}{N}}.
    \end{align*}

    Thus, a perturbation at the sampling-noise scale changes the robust
    backup in proportion to its local condition number, while the two
    nominal distributions remain statistically difficult to distinguish.
\end{proof}

\begin{corollary}\label{cor:no-uniform-backup-rate}
    Fix $\delta>0$. For $\eta\in(0,1/2)$, let
    \begin{align*}
        q^{(\eta)}:=(\eta,1-\eta),
        \qquad
        u:=(0,1).
    \end{align*}
    Thus $\min_i q_i^{(\eta)}=\eta$ and $\operatorname{span}(u)=1$.
    There exists $\eta_0>0$ such that, for every
    $\eta\in(0,\eta_0)$, there is $N_0(\eta)<\infty$ with the following
    property. For every $N\geq N_0(\eta)$, there exist
    $q^+,q^-\in\Delta(\{0,1\})$ satisfying
    \begin{align*}
        \max_{\bar q\in\{q^+,q^-\}}
        \|\bar q-q^{(\eta)}\|_1
        \leq
        \sqrt{\frac{\eta}{N}},
    \end{align*}
    such that every estimator $\widehat\sigma_N$ based on $N$ i.i.d. samples
    satisfies
    \begin{align*}
        \max_{\bar q\in\{q^+,q^-\}}
        \E_{(\bar q)^{\otimes N}}
        \left[
            \left|\widehat\sigma_N-\sigma_\delta(\bar q,u)\right|
        \right]
        \geq
        \frac{\delta}
        {32\sqrt{\eta N}\,\log^2(1/\eta)}.
    \end{align*}
    Consequently, no estimation bound of order $N^{-1/2}$ can hold with a
    constant uniform over all full-support nominal distributions.
\end{corollary}

\begin{proof}
    Proposition~\ref{prop:boundary-ill-conditioning} gives
    $\kappa_{\mathrm{loc}}(q^{(\eta)},u,\delta)
    \sim\delta/(2\eta\log^2(1/\eta))$. Hence, after decreasing $\eta_0$ if
    necessary,
    $\kappa_{\mathrm{loc}}(q^{(\eta)},u,\delta)
    \geq\delta/(4\eta\log^2(1/\eta))$ whenever $\eta<\eta_0$.

    With the notation
    $p^*=(x_\eta,1-x_\eta)$ from that proposition, $x_\eta>\eta$, and
    therefore
    $\ell_0^*=x_\eta/\eta>(1-x_\eta)/(1-\eta)=\ell_1^*$.
    Thus $i_{\max}=0$, $i_{\min}=1$, and $\eta_*=\eta$. Applying
    Lemma~\ref{lem:backup-estimation-lower-bound} yields, for every
    $N\geq N_0(\eta)$,
    \begin{align*}
        \max_{\bar q\in\{q^+,q^-\}}
        \E_{(\bar q)^{\otimes N}}
        \left[
            \left|\widehat\sigma_N-\sigma_\delta(\bar q,u)\right|
        \right]
        &\geq
        \frac18
        \kappa_{\mathrm{loc}}(q^{(\eta)},u,\delta)
        \sqrt{\frac{\eta}{N}} \\
        &\geq
        \frac{\delta}
        {32\sqrt{\eta N}\,\log^2(1/\eta)}.
    \end{align*}

    The two nominal distributions differ only at the natural sampling scale
    $\sqrt{\eta/N}$ of the rare state. Near the boundary, however, the robust
    backup amplifies this perturbation by a condition number of order
    $1/(\eta\log^2(1/\eta))$, producing the stated deterioration as
    $\eta\downarrow0$.
\end{proof}

\begin{repthm}{main-no-Lipschitz}
    Fix $\delta>0$. Even on $\cS=\{0,1\}$, there is no finite constant
    $L_\delta$ such that
    \begin{align*}
        \left|
        \sigma_\delta(q,u)-\sigma_\delta(\widehat q,u)
        \right|
        \leq
        L_\delta\|q-\widehat q\|_1
    \end{align*}
    holds for all full-support distributions
    $q,\widehat q\in\Delta(\{0,1\})$ and all
    $u\in\R^2$ with $\operatorname{span}(u)\leq1$.
    Specifically, for $q^{(\eta)}=(\eta,1-\eta)$ and $u=(0,1)$,
    the local $\ell_1$-sensitivity satisfies
    \begin{align*}
        \kappa_{\mathrm{loc}}(q^{(\eta)},u,\delta)
        &:=
        \lim_{\varepsilon\downarrow0}
        \frac{1}{\varepsilon}
        \sup_{\substack{\bar q\in\Delta(\{0,1\})\\
        \|\bar q-q^{(\eta)}\|_1\leq\varepsilon}}
        \left|
        \sigma_\delta(\bar q,u)
        -
        \sigma_\delta(q^{(\eta)},u)
        \right| \\
        &\sim
        \frac{\delta}{2\eta\log^2(1/\eta)}
        \longrightarrow\infty
        \qquad\text{as }\eta\downarrow0.
    \end{align*}
\end{repthm}

\begin{proof}
    Proposition~\ref{prop:boundary-ill-conditioning} gives the stated
    asymptotic. Suppose that such a constant $L_\delta$ existed. For each
    fixed $\eta>0$, every distribution in a sufficiently small
    $\ell_1$-neighborhood of $q^{(\eta)}$ has full support. Applying the
    assumed Lipschitz bound throughout this neighborhood and then letting
    its radius tend to zero would give
    $\kappa_{\mathrm{loc}}(q^{(\eta)},u,\delta)\leq L_\delta$.
    This contradicts the divergence above.
\end{proof}

\begin{definition}\label{def:robust-policy-regret}
    For $\pi\in\Pi$, define its robust average reward under nominal kernel
    $P$ and the optimal robust gain by
    \begin{align*}
        g^\pi_{\rob}(P)
        :=
        \min_{Q\in\cU^P}g_Q^\pi,
        \qquad
        g^*_{\rob}(P)
        :=
        \max_{\pi\in\Pi}g^\pi_{\rob}(P).
    \end{align*}
    If the learner follows policy $\pi_k$ throughout episode $k$, define
    its robust policy regret after $T$ time steps by
    \begin{align*}
        \operatorname{Reg}(T)
        :=
        \sum_{k=1}^{K(T)}
        \bar\tau_k(T)
        \left(
            g^*_{\rob}(P)-g^{\pi_k}_{\rob}(P)
        \right).
    \end{align*}
\end{definition}

\begin{lemma}\label{lem:backup-gap-embedding}
    Let $\cS$ be a finite state space containing a distinguished state
    $0$. Fix $q^+,q^-,\zeta\in\Delta(\cS)$, $u\in\R^{|\cS|}$, and
    $\delta>0$. Suppose
    \begin{align*}
        \Delta_\sigma
        :=
        \sigma_\delta(q^+,u)-\sigma_\delta(q^-,u)
        >0.
    \end{align*}
    Assume that, for some $\omega>0$,
    \begin{align*}
        q^+(0),q^-(0),\zeta(0)
        \geq
        \omega+\sqrt{\delta/2},
        \qquad
        \operatorname{span}(u)\leq\frac12.
    \end{align*}
    Then there exist two finite average-reward robust MDPs $M_+$ and $M_-$
    with rewards in $[0,1]$ and state-action rectangular KL uncertainty sets
    of radius $\delta$ satisfying the following properties:
    \begin{enumerate}
        \item At state $0$, the available actions are $a_+$ and $a_-$, with
        \begin{align*}
            P_+(\cdot\mid0,a_+)
            &=
            P_-(\cdot\mid0,a_-)
            =
            q^+, \\
            P_+(\cdot\mid0,a_-)
            &=
            P_-(\cdot\mid0,a_+)
            =
            q^-.
        \end{align*}

        \item At every state $x\neq0$, there is a single action whose nominal
        transition distribution is $\zeta$ in both instances.

        \item The unique robust optimal action at state $0$ is $a_+$ in $M_+$
        and $a_-$ in $M_-$.

        \item In either instance, the policy choosing the suboptimal action at
        state $0$ has robust policy gap at least $\omega\Delta_\sigma.$
    \end{enumerate}
\end{lemma}

\begin{proof}
    The two instances use the same reward function and differ only in the
    labels of the transition rows at state $0$. Let $g_0:=1/2$ and set
    \begin{align*}
        r(0,a_+)=r(0,a_-)
        &:=
        g_0+u(0)-\sigma_\delta(q^+,u), \\
        r(x)
        &:=
        g_0+u(x)-\sigma_\delta(\zeta,u),
        \qquad x\neq0.
    \end{align*}
    Since $\sigma_\delta(c,u)$ lies between $\min_xu(x)$ and
    $\max_xu(x)$ for every distribution $c$, all rewards lie in
    $$[g_0-\operatorname{span}(u),g_0+\operatorname{span}(u)]
    \subseteq[0,1].$$

    Pinsker's inequality and the assumed mass bounds imply that, for every
    $c\in\{q^+,q^-,\zeta\}$ and every
    $p$ satisfying $D_{\KL}(p\|c)\leq\delta$,
    \begin{align*}
        p(0)
        \geq
        c(0)-\operatorname{TV}(p,c)
        \geq
        c(0)-\sqrt{\delta/2}
        \geq
        \omega.
    \end{align*}
    Thus, under every stationary policy $\pi$ and every admissible adversarial
    kernel, the induced transition kernel $Q_\pi$ satisfies
    \begin{align*}
        Q_\pi(0\mid x)\geq\omega
        \qquad\text{for every }x\in\cS.
    \end{align*}
    Hence every recurrent class must contain state $0$. Since distinct recurrent
    classes are disjoint, each induced chain has a unique recurrent class.
    The chain is therefore unichain, so its average reward is independent of
    the initial state and the standard average-reward Bellman verification
    argument applies.

    In $M_+$, the robust Bellman terms satisfy
    \begin{align*}
        r(x)+\sigma_\delta(\zeta,u)
        &=
        g_0+u(x),
        &&x\neq0, \\
        r(0,a_+)+\sigma_\delta(q^+,u)
        &=
        g_0+u(0), \\
        r(0,a_-)+\sigma_\delta(q^-,u)
        &=
        g_0+u(0)-\Delta_\sigma.
    \end{align*}
    Hence $a_+$ is uniquely optimal at state $0$. In $M_-$, the same two
    Bellman terms are attached to $a_-$ and $a_+$, respectively. Therefore
    \begin{align*}
        g_0\1+u
        =
        \cL_{P_+}^{\rob}u
        =
        \cL_{P_-}^{\rob}u,
    \end{align*}
    and both instances have optimal robust gain $g_0$, with the stated
    optimal actions.

    Consider $M_+$ and let $\pi_-$ choose $a_-$ at state $0$. Choose
    minimizers $m^-$ and $m^\zeta$ defining
    $\sigma_\delta(q^-,u)$ and $\sigma_\delta(\zeta,u)$, respectively,
    and let $M$ have row $m^-$ at state $0$ and row $m^\zeta$ at every
    other state. By rectangularity, $M$ is a feasible adversarial kernel
    for $\pi_-$. Let $\mu$ be the stationary distribution of $M$. Since the transition row at
    state $0$ is $m^-$ and every state $x\neq0$ has transition row $m^\zeta$,
    stationarity at state $0$ gives
    \begin{align*}
        \mu(0)
        &=
        \mu(0)m^-(0)
        +
        \sum_{x\neq0}\mu(x)m^\zeta(0) \\
        &=
        \mu(0)m^-(0)
        +
        \bigl(1-\mu(0)\bigr)m^\zeta(0).
    \end{align*}
    Since $m^\zeta(0)\geq\omega>0$, rearranging yields
    \begin{align*}
        \mu(0)
        =
        \frac{m^\zeta(0)}
        {1-m^-(0)+m^\zeta(0)}.
    \end{align*}
    The ratio $b/(1-a+b)$ is nondecreasing in both $a$ and $b$ on
    $[0,1]\times(0,1]$. Moreover, Pinsker's inequality gives
    \begin{align*}
        m^-(0)
        \geq
        q^-(0)-\sqrt{\delta/2},
        \qquad
        m^\zeta(0)
        \geq
        \zeta(0)-\sqrt{\delta/2}.
    \end{align*}
    Consequently,
    \begin{align*}
        \mu(0)
        &\geq
        \frac{\zeta(0)-\sqrt{\delta/2}}
        {1-\bigl(q^-(0)-\sqrt{\delta/2}\bigr)
           +\zeta(0)-\sqrt{\delta/2}}
        \geq
        \omega.
    \end{align*}
    For the last inequality, the assumed mass bounds imply
    $q^-(0)-\sqrt{\delta/2}\geq\omega$ and
    $\zeta(0)-\sqrt{\delta/2}\geq\omega$. Applying the same monotonicity once
    more shows that the ratio is at least
    $\omega/(1-\omega+\omega)=\omega$.

    Under $\pi_-$ and $M$, the rewards satisfy
    \begin{align*}
        r_{\pi_-}(x)
        =
        g_0+u(x)-M(\cdot\mid x)^\top u
        -\Delta_\sigma\1\{x=0\}.
    \end{align*}
    Averaging with respect to $\mu$ and using stationarity gives
    \begin{align*}
        g_M^{\pi_-}
        =
        g_0-\mu(0)\Delta_\sigma
        \leq
        g_0-\omega\Delta_\sigma.
    \end{align*}
    Since $M$ is feasible for the adversary,
    \begin{align*}
        g_{\rob}^{\pi_-}(P_+)
        \leq
        g_M^{\pi_-}
        \leq
        g_0-\omega\Delta_\sigma.
    \end{align*}
    As $g_{\rob}^*(P_+)=g_0$, the robust policy gap is at least
    $\omega\Delta_\sigma$. The same argument applies to $M_-$, where the
    wrong action is $a_+$.

    Thus the wrong action at state $0$ has a robust Bellman gap of
    $\Delta_\sigma$, while the reset structure guarantees that state $0$
    has stationary probability at least $\omega$.
\end{proof}

\begin{observation}\label{obs:embedding-uniform-minorization}
    Under the assumptions of Lemma~\ref{lem:backup-gap-embedding}, suppose
    additionally that, for some $\eta_P>0$,
    \begin{align*}
        q_i^+,q_i^-,\zeta_i\geq\eta_P
        \qquad\text{for every }i\in\cS.
    \end{align*}
    Then every nominal transition probability in the constructed MDPs
    $M_+$ and $M_-$ is at least $\eta_P$. Consequently, if
    $\eta_P\geq\sqrt{8\delta}$, both MDPs satisfy the quantitative
    full-support condition used in the upper-bound analysis.
\end{observation}

\begin{lemma}\label{lem:two-state-sensitivity-instantiation}
    Fix $\eta\in(0,1/4]$ and $\delta>0$ satisfying
    $\eta\geq\sqrt{8\delta}$. Let
    \begin{align*}
        q=(2\eta,1-2\eta),
        \qquad
        u=(0,1/4).
    \end{align*}
    Then the local robust condition number satisfies
    \begin{align*}
        \kappa_{\mathrm{loc}}(q,u,\delta)\geq\frac19.
    \end{align*}
\end{lemma}

\begin{proof}
    Let
    \begin{align*}
        p^*
        \in
        \arg\min_{p\in\Delta(\{0,1\})}
        \left\{
            p^\top u:
            D_{\KL}(p\|q)\leq\delta
        \right\},
    \end{align*}
    and let $\lambda^*\geq0$ be the multiplier associated with the KL
    constraint. Since $u_0=0<u_1=1/4$, the unique unconstrained minimizer is
    $e_0=(1,0)$. However,
    \(
        D_{\KL}(e_0\|q)
        =
        \log\left({1}\big/{(2\eta)}\right)
        \geq
        \log 2
        >
        \delta,
    \)
    where $\delta\leq\eta^2/8\leq1/128$. Thus $p^*\neq e_0$.

    The KL constraint is active. Indeed, if
    $D_{\KL}(p^*\|q)<\delta$, then, for all sufficiently small
    $\varepsilon>0$,
    \begin{align*}
        p_\varepsilon
        &:=
        (1-\varepsilon)p^*+\varepsilon e_0, \\
        D_{\KL}(p_\varepsilon\|q)
        &<
        \delta,
        \qquad
        p_\varepsilon^\top u
        =
        (1-\varepsilon)p^{*\top}u
        <
        p^{*\top}u,
    \end{align*}
    contradicting the optimality of $p^*$. Hence
    \(
        D_{\KL}(p^*\|q)=\delta,
    \)
    and
    \(
      0<\lambda^*<\infty.
    \)

    Define
    \begin{align*}
        s:=\frac{1}{4\lambda^*},
        \qquad
        Z:=2\eta+(1-2\eta)e^{-s}.
    \end{align*}
    The exponential form of the optimizer gives
    \begin{align*}
        p_i^*
        =
        \frac{q_i e^{-u_i/\lambda^*}}
        {\sum_{j=0}^1q_j e^{-u_j/\lambda^*}},
    \end{align*}
    and therefore
    \begin{align*}
        p_0^*
        &=
        \frac{2\eta}{Z},
        &
        p_1^*
        &=
        \frac{(1-2\eta)e^{-s}}{Z}, \\
        \ell_0^*
        :=
        \frac{p_0^*}{q_0}
        &=
        \frac{1}{Z},
        &
        \ell_1^*
        :=
        \frac{p_1^*}{q_1}
        &=
        \frac{e^{-s}}{Z}.
    \end{align*}
    Consequently, Lemma~\ref{lem:local-adversarial-sensitivity} yields
    \begin{align}\label{eq:two-state-kappa-form}
        \kappa_{\mathrm{loc}}(q,u,\delta)
        =
        \frac{\lambda^*}{2}
        \left(\ell_0^*-\ell_1^*\right)
        =
        \frac{1-e^{-s}}
        {8s\left(2\eta+(1-2\eta)e^{-s}\right)}.
    \end{align}

    Since $D_{\KL}(p^*\|q)=\delta$, Pinsker's inequality and
    $\delta\leq\eta^2/8$ give
    \begin{align*}
        |p_0^*-2\eta|
        \leq
        \operatorname{TV}(p^*,q)
        \leq
        \sqrt{\frac{\delta}{2}}
        \leq
        \frac{\eta}{4}.
    \end{align*}
    In particular, $p_0^*\leq9\eta/4$. Using the odds ratio associated with
    the exponential tilt,
    \begin{align*}
        e^s
        =
        \frac{p_0^*(1-2\eta)}
        {2\eta(1-p_0^*)}
        \leq
        \frac{9(1-2\eta)}{8-18\eta}
        \leq
        \frac97,
    \end{align*}
    where the last inequality is equivalent to $4\eta\leq1$. Hence
    \begin{align}\label{eq:two-state-s-bound}
        s\leq\log\left(\frac97\right).
    \end{align}

    Moreover, since $2\eta\leq1/2$,
    \begin{align*}
        2\eta+(1-2\eta)e^{-s}
        =
        e^{-s}+2\eta(1-e^{-s})
        \leq
        \frac{1+e^{-s}}{2}.
    \end{align*}
    Substituting this into \eqref{eq:two-state-kappa-form} gives
    \begin{align*}
        \kappa_{\mathrm{loc}}(q,u,\delta)
        \geq
        \frac{1-e^{-s}}
        {4s(1+e^{-s})}.
    \end{align*}
    The function in the last expression is decreasing.
    Combining this monotonicity with \eqref{eq:two-state-s-bound} yields
    \begin{align*}
        \kappa_{\mathrm{loc}}(q,u,\delta)
        &\geq
        \frac{1}{4}
        \frac{1-7/9}
        {\log(9/7)(1+7/9)} \\
        &=
        \frac{1}{32\log(9/7)}
        >
        \frac19.
    \end{align*}

    Finally, the same Pinsker bound shows that
    \begin{align*}
        0<p_0^*-q_0
        \leq
        \frac{\eta}{4}
        =
        \frac{q_0}{8}.
    \end{align*}
    Thus the worst-case exponential tilt changes the rare-state probability
    by at most one eighth of its nominal value, explaining why
    $\kappa_{\mathrm{loc}}$ remains close to its limiting value
    $\operatorname{span}(u)/2=1/8$.
\end{proof}

\begin{lemma}\label{lem:local-robust-policy-regret-lower-bound}
    Fix a full-support distribution $q\in\Delta(\cS)$, a vector
    $u\in\R^{|\cS|}$, and $\delta>0$. Suppose the assumptions of
    Lemma~\ref{lem:local-adversarial-sensitivity} hold, and let
    \begin{align*}
        \kappa_{\mathrm{loc}}(q,u,\delta)
        :=
        \frac{\lambda^*}{2}\operatorname{span}(\ell^*).
    \end{align*}
    Choose
    \begin{align*}
        i_{\max}\in\arg\max_{i\in\cS}\ell_i^*,
        \qquad
        i_{\min}\in\arg\min_{i\in\cS}\ell_i^*,
        \qquad
        \eta_*:=\min\{q_{i_{\max}},q_{i_{\min}}\},
    \end{align*}
    and define
    \begin{align*}
        d:=\frac12\left(e_{i_{\min}}-e_{i_{\max}}\right).
    \end{align*}
    Suppose that, for all sufficiently small $\rho>0$, the rows
    $q^\pm:=q\pm\rho d$ satisfy the remaining assumptions of
    Lemma~\ref{lem:backup-gap-embedding}, with a common reset distribution
    and a constant $\omega>0$ independent of $\rho$.

    Then there exists $T_0<\infty$ such that, for every $T\geq T_0$, there
    exist two robust average-reward MDPs $M_+$ and $M_-$ for which every
    episode-wise learning algorithm whose episode policies are deterministic
    and stationary satisfies
    \begin{align*}
        \max\left\{
            \E_+\left[\operatorname{Reg}(T)\right],
            \E_-\left[\operatorname{Reg}(T)\right]
        \right\}
        \geq
        \frac18\,
        \omega\kappa_{\mathrm{loc}}(q,u,\delta)
        \sqrt{\eta_*T}.
    \end{align*}
\end{lemma}

\begin{proof}
    By construction,
    \(
        \sum_{i\in\cS}d_i=0,
    \)
    and
    \(
        \|d\|_1=1.
    \)
    Hence the perturbations $q\pm\rho d$ preserve total probability mass and,
    since $q$ has full support, belong to $\Delta(\cS)$ for all sufficiently
    small $\rho>0$.    Moreover,
    \begin{align*}
        D_q\sigma_\delta(q,u)[d]
        =
        -\lambda^*\sum_{i\in\cS}\ell_i^*d_i
        =
        \frac{\lambda^*}{2}
        \left(\ell_{i_{\max}}^*-\ell_{i_{\min}}^*\right)
        =
        \kappa_{\mathrm{loc}}(q,u,\delta).
    \end{align*}
    Differentiability at $q$ therefore gives
    \begin{align}\label{eq:policy-lb-backup-gap}
        \Delta_\sigma
        &:=
        \sigma_\delta(q^+,u)-\sigma_\delta(q^-,u)
        =
        2\rho\kappa_{\mathrm{loc}}(q,u,\delta)+o(\rho).
    \end{align}

    Because $q^+$ and $q^-$ differ only at $i_{\min}$ and $i_{\max}$, we have
    \begin{align*}
        D_{\KL}(q^+\|q^-)
        =
        \left(q_{i_{\min}}+\frac{\rho}{2}\right)
        \log\left(
            \frac{q_{i_{\min}}+\rho/2}
                 {q_{i_{\min}}-\rho/2}
        \right)
        +
        \left(q_{i_{\max}}-\frac{\rho}{2}\right)
        \log\left(
            \frac{q_{i_{\max}}-\rho/2}
                 {q_{i_{\max}}+\rho/2}
        \right).
    \end{align*}
    For every fixed $x>0$, Taylor expansion at $\rho=0$ gives
    \begin{align*}
        \left(x+\frac{\rho}{2}\right)
        \log\left(\frac{x+\rho/2}{x-\rho/2}\right)
        &=
        \rho+\frac{\rho^2}{2x}+O(\rho^3), \\
        \left(x-\frac{\rho}{2}\right)
        \log\left(\frac{x-\rho/2}{x+\rho/2}\right)
        &=
        -\rho+\frac{\rho^2}{2x}+O(\rho^3).
    \end{align*}
    The linear terms therefore cancel, yielding
    \begin{align*}
        D_{\KL}(q^+\|q^-)
        =
        \frac{\rho^2}{2}
        \left(
            \frac{1}{q_{i_{\min}}}
            +
            \frac{1}{q_{i_{\max}}}
        \right)
        +O(\rho^3).
    \end{align*}
    Interchanging $q^+$ and $q^-$ gives the same second-order term. Thus
    \begin{align*}
        D_{\KL}(q^+\|q^-)\vee D_{\KL}(q^-\|q^+)
        &=
        \frac{\rho^2}{2}
        \left(
            \frac{1}{q_{i_{\min}}}
            +
            \frac{1}{q_{i_{\max}}}
        \right)
        +o(\rho^2) \\
        &\leq
        \frac{\rho^2}{\eta_*}+o(\rho^2),
    \end{align*}
    where the last inequality follows from
    $q_{i_{\min}},q_{i_{\max}}\geq\eta_*$.

    Choose
    \begin{align*}
        \rho:=\frac{1}{\sqrt{2}}\sqrt{\frac{\eta_*}{T}}.
    \end{align*}
    For all sufficiently large $T$, the rows $q^\pm$ belong to the simplex, and
    Lemma~\ref{lem:backup-gap-embedding} yields the required instances $M_+$ and
    $M_-$. Let $\bP_\pm^{(T)}$ denote the laws of the complete interaction history through time $T$,
    including the learner's randomization, selected policies, and episode boundaries, under the same initial distribution and learning algorithm. The two
    instances have identical rewards, and their transition kernels $P_+$ and
    $P_-$ agree everywhere except at state $0$, where $q^+$ and $q^-$ are swapped
    between the two actions. The learner uses the same conditional decision rules in both instances,
    so the learner-generated components contribute zero to the KL divergence. The chain rule therefore
    gives
    \begin{align*}
        D_{\KL}\left(\bP_+^{(T)}\middle\|\bP_-^{(T)}\right)
        =
        \sum_{t=0}^{T-1}
        \E_+\left[
            D_{\KL}\left(
                P_+(\cdot\mid S_t,A_t)
                \middle\|
                P_-(\cdot\mid S_t,A_t)
            \right)
        \right].
    \end{align*}
    Each summand is zero when $S_t\neq0$ and, when $S_t=0$, is either
    $D_{\KL}(q^+\|q^-)$ or $D_{\KL}(q^-\|q^+)$. Therefore,
    \begin{align}\label{eq:policy-lb-path-kl}
        D_{\KL}\left(\bP_+^{(T)}\middle\|\bP_-^{(T)}\right)
        &\leq
        T\left(
            D_{\KL}(q^+\|q^-)
            \vee
            D_{\KL}(q^-\|q^+)
        \right) \notag\\
        &\leq
        T\left(\frac{\rho^2}{\eta_*}+o(\rho^2)\right)
        =
        \frac12+o(1),
    \end{align}
    where the last equality uses
    $\rho=(1/\sqrt{2})\sqrt{\eta_*/T}$.

    Let $W_+(T)$ and $W_-(T)$ be the total durations of episodes whose
    policies choose $a_+$ and $a_-$, respectively, at state $0$. Since these
    durations partition the horizon, $W_+(T)+W_-(T)=T$. Define
    $A:=\{W_+(T)\geq T/2\}$. On $A^c$, the learner uses the wrong policy for
    more than $T/2$ time steps in $M_+$; on $A$, it uses the wrong policy for
    at least $T/2$ time steps in $M_-$. Under $M_+$, Lemma~\ref{lem:backup-gap-embedding} implies that every
    episode whose policy selects $a_-$ at state $0$ incurs a robust policy gap of
    at least $\omega\Delta_\sigma$. Hence, pathwise,
    \begin{align*}
        \operatorname{Reg}(T)
        \geq
        \omega\Delta_\sigma
        \sum_{k=1}^{K(T)}
        \bar\tau_k(T)\1\{\pi_k(0)=a_-\}
        =
        \omega\Delta_\sigma W_-(T).
    \end{align*}
    On the event $A^c$, we have $W_-(T)>T/2$. Since the regret is
    nonnegative,
    \begin{align*}
        \E_+\left[\operatorname{Reg}(T)\right]
        \geq
        \E_+\left[
            \operatorname{Reg}(T)\1\{A^c\}
        \right]
        \geq
        \frac{T}{2}\omega\Delta_\sigma
        \E_+\left[\1\{A^c\}\right]
        =
        \frac{T}{2}\omega\Delta_\sigma
        \bP_+^{(T)}(A^c).
    \end{align*}
    Similarly, under $M_-$, every episode whose policy selects $a_+$ at
    state $0$ incurs a robust policy gap of at least
    $\omega\Delta_\sigma$. Therefore,
    \begin{align*}
        \operatorname{Reg}(T)
        &\geq
        \omega\Delta_\sigma W_+(T).
    \end{align*}
    On $A$, we have $W_+(T)\geq T/2$, and consequently,
    \begin{align*}
        \E_-\left[\operatorname{Reg}(T)\right]
        \geq
        \E_-\left[
            \operatorname{Reg}(T)\1\{A\}
        \right] \geq
        \frac{T}{2}\omega\Delta_\sigma
        \bP_-^{(T)}(A).
    \end{align*}
    Adding the preceding two inequalities gives
    \begin{align*}
        \E_+\left[\operatorname{Reg}(T)\right]
        +
        \E_-\left[\operatorname{Reg}(T)\right]
        \geq
        \frac{T}{2}\omega\Delta_\sigma
        \left(
            \bP_+^{(T)}(A^c)
            +
            \bP_-^{(T)}(A)
        \right).
    \end{align*}
    By the testing characterization of total variation and Pinsker's
    inequality,
    \begin{align*}
        \bP_+^{(T)}(A^c)+\bP_-^{(T)}(A)
        &\geq
        1-\operatorname{TV}(\bP_+^{(T)},\bP_-^{(T)}) \\
        &\geq
        1-\sqrt{
            \frac12D_{\KL}(\bP_+^{(T)}\|\bP_-^{(T)})
        }
        \geq
        \frac12-o(1).
    \end{align*}
    Combining this bound with \eqref{eq:policy-lb-backup-gap} yields
    \begin{align*}
        \max\left\{
            \E_+\left[\operatorname{Reg}(T)\right],
            \E_-\left[\operatorname{Reg}(T)\right]
        \right\}
        \geq
        \left(
            \frac{1}{4\sqrt{2}}-o(1)
        \right)
        \omega\kappa_{\mathrm{loc}}(q,u,\delta)
        \sqrt{\eta_*T}.
    \end{align*}
    Since $1/8<1/(4\sqrt{2})$, increasing $T_0$ if necessary proves the
    stated bound.

    The intuition is that the robust-backup gap is linear in $\rho$, whereas
    the information available for distinguishing the two instances is of
    order $T\rho^2/\eta_*$. Balancing these quantities gives
    $\rho\asymp\sqrt{\eta_*/T}$ and hence the claimed
    $\sqrt{\eta_*T}$ regret.
\end{proof}

\begin{definition}\label{def:extended-policy-operator}
    For each $\pi\in\Pi_{\det}$, define
    \begin{align*}
        [\cL_{P,\pi}^{\rob}u](s)
        &:=
        r(s,\pi(s))+\sigma^P_{s,\pi(s)}(u), \\
        [\cL_{k,\pi}u](s)
        &:=
        r(s,\pi(s))
        +
        \max_{Q\in\cC_k}\sigma^Q_{s,\pi(s)}(u).
    \end{align*}
\end{definition}

\begin{lemma}\label{lem:robust-policy-operator-comparison}
    Fix an episode $k$. Let $\pi_k\in\Pi_{\det}$ and suppose that
    $(g_k,h_k)$ satisfies
    $g_k\1+h_k=\cL_{k,\pi_k}h_k$. Suppose also that, on the event
    $P\in\cC_k$, the selected gain is optimistic:
    $g_{\rob}^*(P)\leq g_k$. Then, on this event,
    \begin{align*}
        g_{\rob}^*(P)-g_{\rob}^{\pi_k}(P)
        \leq
        g_k-g_{\rob}^{\pi_k}(P)
        \leq
        \sum_{s\in\cS}\nu_k(s)
        \left(
            [\cL_{k,\pi_k}h_k](s)
            -
            [\cL_{P,\pi_k}^{\rob}h_k](s)
        \right),
    \end{align*}
    where $M_k\in\cU^P$ is a worst-case kernel attaining
    $g_{\rob}^{\pi_k}(P)$ and $\nu_k$ is the stationary distribution of the
    Markov chain induced by $M_k$ and $\pi_k$.
\end{lemma}

\begin{proof}
    Since $M_k\in\cU^P$, each row
    $M_k(\cdot\mid s,\pi_k(s))$ is feasible in the robust backup centered at
    $P$. Therefore, for every $s\in\cS$,
    \begin{align*}
        [\cL_{P,\pi_k}^{\rob}h_k](s)
        =
        r(s,\pi_k(s))
        +
        \min_{q\in\cU^P_{s,\pi_k(s)}}q^\top h_k
        \leq
        r(s,\pi_k(s))
        +
        M_k(\cdot\mid s,\pi_k(s))^\top h_k.
    \end{align*}

    Stationarity of $\nu_k$ under $M_k$ and $\pi_k$ implies
    \begin{align*}
        \sum_{s\in\cS}\nu_k(s)
        M_k(\cdot\mid s,\pi_k(s))^\top h_k
        =
        \sum_{s\in\cS}\nu_k(s)h_k(s).
    \end{align*}
    Under the standing ergodicity assumptions, the gain of $\pi_k$ under
    $M_k$ equals its stationary expected reward. Since $M_k$ attains the
    worst-case gain,
    \begin{align*}
        \sum_{s\in\cS}\nu_k(s)r(s,\pi_k(s))
        =
        g_{M_k}^{\pi_k}
        =
        g_{\rob}^{\pi_k}(P).
    \end{align*}
    Consequently,
    \begin{align*}
        g_k-g_{\rob}^{\pi_k}(P)
        &=
        \sum_{s\in\cS}\nu_k(s)
        \left(
            [\cL_{k,\pi_k}h_k](s)
            -
            r(s,\pi_k(s))
            -
            M_k(\cdot\mid s,\pi_k(s))^\top h_k
        \right) \\
        &\leq
        \sum_{s\in\cS}\nu_k(s)
        \left(
            [\cL_{k,\pi_k}h_k](s)
            -
            [\cL_{P,\pi_k}^{\rob}h_k](s)
        \right).
    \end{align*}
    Finally, optimism gives
    $g_{\rob}^*(P)\leq g_k$.
\end{proof}

\begin{lemma}\label{lem:uniform-robust-backup-lipschitz}
    Suppose $\delta>0$ and $q,\widehat q\in\Delta(\cS)$ satisfy
    \begin{align*}
        \min_i q_i\geq\sqrt{8\delta},
        \qquad
        \min_i\widehat q_i\geq\sqrt{8\delta}.
    \end{align*}
    Let
    \(
        H_\delta:=\frac{1}{|\cS|\sqrt{2\delta}},
    \)
    and
    \(
        L_\delta:=\frac58H_\delta.
    \)
    If $\operatorname{span}(u)\leq H_\delta$, then
    \begin{align*}
        \left|
        \sigma_\delta(q,u)-\sigma_\delta(\widehat q,u)
        \right|
        \leq
        L_\delta\|q-\widehat q\|_1.
    \end{align*}
\end{lemma}

\begin{proof}
    The claim is immediate if $u$ is constant. Otherwise, let
    $\lambda_q^*>0$ be the dual optimizer for $\sigma_\delta(q,u)$, let
    $p_q^*$ be the corresponding adversarial optimizer, and let
    $\ell_{q,i}^*:=p_{q,i}^*/q_i$. The support condition ensures that the
    unconstrained minimizer is not KL feasible, so the KL constraint is active
    and $\lambda_q^*$ is finite.

    By strong duality, $\log x\leq x-1$, and
    $q^\top\ell_q^*=1$,
    \begin{align*}
        \sigma_\delta(q,u)-\sigma_\delta(\widehat q,u)
        &\leq
        \Phi(q,\lambda_q^*;u)
        -
        \Phi(\widehat q,\lambda_q^*;u) \\
        &=
        \lambda_q^*\log\!\left(\widehat q^\top\ell_q^*\right)
        \leq
        \lambda_q^*(\widehat q-q)^\top\ell_q^*
        \leq
        \lambda_q^*
        \operatorname{span}(\ell_q^*)
        \|q-\widehat q\|_\mathrm{TV}.
    \end{align*}

    Since $D_{\KL}(p_q^*\|q)=\delta$, Pinsker's inequality gives
    \begin{align*}
        \max_i\ell_{q,i}^*
        =
        1 + \max_i \frac{p^*_{q,i}-q_i}{q_i}
        \leq
        1+
        \frac{\TV(p_q^*,q)}{\min_iq_i}
        \leq
        1+\frac{\sqrt{\delta/2}}{\sqrt{8\delta}}
        =
        \frac54.
    \end{align*}
    Moreover, the exponential form of $p_q^*$ implies
    \begin{align*}
        \log\left(
        \frac{\max_i\ell_{q,i}^*}
             {\min_i\ell_{q,i}^*}
        \right)
        =
        \frac{\operatorname{span}(u)}{\lambda_q^*}.
    \end{align*}
    Therefore, using
    $(a-b)/\log(a/b)\leq a$ for $a>b>0$,
    \begin{align*}
        \frac{\lambda_q^*}{2}\operatorname{span}(\ell_q^*)
        &\leq
        \frac{\operatorname{span}(u)}{2}
        \max_i\ell_{q,i}^*
        \leq
        \frac58\operatorname{span}(u).
    \end{align*}
    Hence
    \begin{align*}
        \sigma_\delta(q,u)-\sigma_\delta(\widehat q,u)
        \leq
        \frac58\operatorname{span}(u)
        \|q-\widehat q\|_1.
    \end{align*}
    Reversing the roles of $q$ and $\widehat q$ and using
    $\operatorname{span}(u)\leq H_\delta$ proves the claim.
\end{proof}

\begin{lemma}\label{lem:robust-backup-confidence-error}
    Assume $P\in\cC_k$, $\cC_k\subseteq\overline{\mathcal M}$, and
    $\operatorname{span}(h_k)\leq H_\delta$. Then, for every $s\in\cS$,
    \begin{align*}
        [\cL_{k,\pi_k}h_k](s)
        -
        [\cL^{\rob}_{P,\pi_k}h_k](s)
        \leq
        2L_\delta\beta'_k(s,\pi_k(s))
        =
        \frac54H_\delta\beta'_k(s,\pi_k(s)).
    \end{align*}
\end{lemma}

\begin{proof}
    Fix $s\in\cS$ and choose
    \begin{align*}
        Q_{k,s}\in
        \arg\max_{Q\in\cC_k}
        \sigma^Q_{s,\pi_k(s)}(h_k).
    \end{align*}
    Because both $P$ and $Q_{k,s}$ belong to the confidence set centered at
    $\widehat P_{k-1}$,
    \begin{align*}
        \left\|
        Q_{k,s}(\cdot\mid s,\pi_k(s))
        -
        P(\cdot\mid s,\pi_k(s))
        \right\|_1
        \leq
        2\beta'_k(s,\pi_k(s)).
    \end{align*}
    Since $\cC_k\subseteq\overline{\mathcal M}$, both rows satisfy the support
    condition of Lemma~\ref{lem:uniform-robust-backup-lipschitz}. Therefore,
    \begin{align*}
        [\cL_{k,\pi_k}h_k](s)
        -
        [\cL^{\rob}_{P,\pi_k}h_k](s)
        =
        \sigma^{Q_{k,s}}_{s,\pi_k(s)}(h_k)
        -
        \sigma^P_{s,\pi_k(s)}(h_k)
        \leq
        2L_\delta\beta'_k(s,\pi_k(s)).
    \end{align*}
\end{proof}

\begin{lemma}\label{lem:stationary-to-trajectory-comparison}
    Fix a deterministic index $k$ with $\bP(K(T)\geq k)>0$ and condition all expectations in this lemma on $K(T)\geq k$. Let
    $f_k(s):=\beta'_k(s,\pi_k(s))$. Suppose
    \begin{align*}
        P(s'\mid s,a)\geq\eta_P
        \qquad
        \text{for all }s,s'\in\cS,\ a\in\cA.
    \end{align*}
    Let $\nu_k\in\Delta(\cS)$ be measurable with respect to the history at
    time $t_k$. Then
    \begin{align*}
        \E\left[
            \bar\tau_k(T)\sum_{s\in\cS}\nu_k(s)f_k(s)
        \right]
        \leq
        \E\left[
            \sum_{s\in\cS}\nu_k(s)f_k(s)
        \right]
        +
        \frac{1}{\eta_P}
        \E\left[
            \sum_{t=t_k}^{t_k+\bar\tau_k(T)-1}f_k(S_t)
        \right].
    \end{align*}
\end{lemma}

\begin{proof}
    Condition on the history at time $t_k$. Then $\nu_k$, $\pi_k$, and
    $f_k$ are fixed throughout the episode. Since $f_k\geq0$ and $\nu_k$
    is a probability distribution, for every time $t$ in episode $k$,
    \begin{align*}
        \E\left[f_k(S_{t+1})\mid\mathcal F_t\right]
        =
        \sum_{s'\in\cS}P(s'\mid S_t,A_t)f_k(s') \geq
        \eta_P\sum_{s'\in\cS}f_k(s')
        \geq
        \eta_P\sum_{s'\in\cS}\nu_k(s')f_k(s').
    \end{align*}
    Hence
    \begin{align*}
        \sum_{s'\in\cS}\nu_k(s')f_k(s') \leq \frac{1}{\eta_P} \E\left[f_k(S_{t+1})\mid\mathcal F_t\right].
    \end{align*}
    For each deterministic time $t\in\{0,\ldots,T-2\}$, consider the
    event that both $t$ and $t+1$ belong to the portion of episode $k$
    before horizon $T$. This event is $\mathcal F_t$-measurable. Indeed,
    on the event that $t$ belongs to episode $k$, the pair $(S_t,A_t)$
    and all counts before its current visit are known at time $t$. The
    visit at time $t$ increments only the within-episode count associated
    with $(S_t,A_t)$. If the updated count reaches the doubling threshold,
    the episode ends with $t_{k+1}=t+1$; otherwise, episode $k$ continues
    through time $t+1$. The additional requirement $t+1<T$ is
    deterministic.

    We may therefore multiply the preceding conditional inequality by
    the indicator of this event and apply the tower property. On every
    sample path, the indicator equals one exactly for
    $t=t_k,\ldots,t_k+\bar\tau_k(T)-2$, with the range understood to be
    empty when $\bar\tau_k(T)=1$. There are $\bar\tau_k(T)-1$ such
    indices, and their corresponding next states are
    $S_{t_k+1},\ldots,S_{t_k+\bar\tau_k(T)-1}$. Summing over
    $t=0,\ldots,T-2$ and taking expectations therefore gives
    \begin{align*}
        \E\left[
            \bigl(\bar\tau_k(T)-1\bigr)
            \sum_{s\in\cS}\nu_k(s)f_k(s)
        \right]
        \leq
        \frac{1}{\eta_P}
        \E\left[
            \sum_{t=t_k+1}^{t_k+\bar\tau_k(T)-1}f_k(S_t)
        \right].
    \end{align*}
\end{proof}

\begin{repthm}{thm:robust-regret-upper}
    Suppose Assumption~\ref{strong_assumption} holds. Let $T\geq2$ and
    run Algorithm~\ref{alg:online-robust-evi} with $\alpha=T^{-1}$.
    Then
    \begin{align*}
        \E\left[\operatorname{Reg}(T)\right]
        \leq
        \widetilde{\mathcal O}\!\left(
            \min\{T,\sqrt{|\cA|T/\delta}\}\right).
    \end{align*}
\end{repthm}

{
\begin{proof}
    Let $\cE_T:=\{P\in\cC_k\text{ for every }k\leq K(T)\}$.
    By Lemma~\ref{lem:kernel-concentration},
    $\bP(\cE_T^c)\leq T^{-1}$.
    For each deterministic stationary policy $\pi$, fix a worst-case kernel $M^\pi\in\cU^P$ attaining $g_{\rob}^{\pi}(P)$ and let $\nu^\pi$ denote the unique stationary distribution of the Markov kernel $(M^\pi)_\pi$ induced by $M^\pi$ and $\pi$. For every episode $k$ that starts, set $M_k=M^{\pi_k}$, $\nu_k=\nu^{\pi_k}$, and $f_k(s)=\beta'_k(s,\pi_k(s))$.
    Let $\tau_{s'}:=\inf\{n\geq0:X_n=s'\}$ and
    $u_{s'}(s):=\E_s^{P_{\pi_k}}[\tau_{s'}]$.
    Each transition reaches $s'$ with probability at least $\eta_P$,
    so $0\leq u_{s'}(s)\leq1/\eta_P$. Conditioning on the first transition gives
    $[(I-P_{\pi_k})u_{s'}](s)=1$ for every $s\neq s'$.
    Since $\mu_{P_{\pi_k}}^\top(I-P_{\pi_k})=0$, it follows that
    \begin{align*}
        (I-P_{\pi_k})u_{s'}
        =\1-\frac{e_{s'}}{\mu_{P_{\pi_k}}(s')}.
    \end{align*}
    Stationarity and Pinsker's inequality yield
    \begin{align*}
        \left|1-\frac{\nu_k(s')}{\mu_{P_{\pi_k}}(s')}\right|
        &=\left|\nu_k^\top
          \bigl((M_k)_{\pi_k}-P_{\pi_k}\bigr)u_{s'}\right|
        \leq\sqrt{\delta/2}\operatorname{span}(u_{s'})
        \leq\frac{\sqrt{\delta/2}}{\eta_P}\leq\frac14.
    \end{align*}
    Thus $\nu_k(s)\leq\frac54\mu_{P_{\pi_k}}(s)$ for every $s$.
    On $\cE_T$, Lemmas~\ref{lem:robust-policy-operator-comparison}
    and~\ref{lem:robust-backup-confidence-error} therefore give
    \begin{align*}
        g^*_\rob(P)-g^{\pi_k}_\rob(P)
        \leq\min\left\{1,\frac52L_\delta
          \mu_{P_{\pi_k}}^\top f_k\right\}
        \leq\frac54
          \frac{2L_\delta\mu_{P_{\pi_k}}^\top f_k}
          {\max\{1,2L_\delta\mu_{P_{\pi_k}}^\top f_k\}}.
    \end{align*}

    To relate the stationary average in the preceding bound
    to the observed trajectory, we use a Poisson equation
    under the nominal kernel. The normalization ensures that
    the auxiliary reward is nonnegative and has stationary
    mean at most one, which will allow us to bound the bias
    span independently of $L_\delta$.
    Let $\widetilde h_k$ solve the centered nominal Poisson equation
    \begin{align*}
        \widetilde h_k-P_{\pi_k}\widetilde h_k
        =\frac{2L_\delta
          \bigl(f_k-(\mu_{P_{\pi_k}}^\top f_k)\1\bigr)}
          {\max\{1,2L_\delta\mu_{P_{\pi_k}}^\top f_k\}},
        \qquad \widetilde h_k(s_\circ)=0.
    \end{align*}
    The normalized solution exists and is unique because
    $P_{\pi_k}$ is irreducible and the right-hand side has
    zero stationary mean. Before centering, the normalized
    reward is nonnegative and has stationary mean at most one.
    Thus, the centered reward is bounded below by $-1$.
    Summing the Poisson equation along the chain up to
    $\tau_{s'}\wedge n$, taking expectations, and letting
    $n\to\infty$ gives
    \begin{align*}
        \widetilde h_k(s)-\widetilde h_k(s')
        \geq-\E_s^{P_{\pi_k}}[\tau_{s'}]\geq-1/\eta_P.
    \end{align*}
    The limit follows by dominated convergence since
    $\widetilde h_k$ is bounded and
    $\E_s^{P_{\pi_k}}[\tau_{s'}]<\infty$.
    Since the inequality holds for every ordered pair,
    $\operatorname{span}(\widetilde h_k)\leq1/\eta_P$.

    Using the centering argument in the proof of
    Lemma~\ref{lem:navigation-error} and telescoping as in
    Proposition~\ref{prop:telescoping}, the Poisson equation gives
    \begin{align*}
        \E\!\left[\sum_{k,t}^{(T)}
          \frac{2L_\delta\mu_{P_{\pi_k}}^\top f_k}
          {\max\{1,2L_\delta\mu_{P_{\pi_k}}^\top f_k\}}\right]
        \leq2L_\delta\E[\Sigma_\beta(T)]
          +\frac{K_{\max}(T)}{\eta_P}.
    \end{align*}
    Bounding regret by $T$ on
    $\cE_T^c$ gives
    \begin{align*}
        \E[\operatorname{Reg}(T)]
        \leq\frac54\left(
          2L_\delta\E[\Sigma_\beta(T)]
          +\frac{K_{\max}(T)}{\eta_P}\right)+1.
    \end{align*}
    Proposition~\ref{prop:beta-sum} and
    Lemma~\ref{lem:uniform-robust-backup-lipschitz} yield
    \begin{align*}
        \E[\operatorname{Reg}(T)]
        \leq\frac{25}{4}H_\delta
          \sqrt{|\cS||\cA|T\log\!\left(C_{1/T}T(T+1)\right)}
          +\frac{5K_{\max}(T)}{4\eta_P}+1.
    \end{align*}
    Substituting the defined constants and using
    Proposition~\ref{Kmax} and Assumption~\ref{strong_assumption}
    gives
    \begin{align*}
        \E[\operatorname{Reg}(T)]
        \leq O\!\left(
          \sqrt{\frac{|\cA|T\log(2|\cS||\cA|T)}{\delta}}
          +\frac{|\cS||\cA|\log(2|\cS||\cA|T)}{\sqrt{\delta}}
          +1\right).
    \end{align*}
    If $T<|\cA|/(8\delta)$, the bound
    $\operatorname{Reg}(T)\leq T$ gives the claimed minimum.
    Otherwise, Assumption~\ref{strong_assumption} and normalization
    of the transition rows imply
    $|\cS|^2|\cA|\leq|\cA|/(8\delta)\leq T$, so
    \begin{align*}
        \frac{|\cS||\cA|}{\sqrt{\delta}}
        \leq\sqrt{\frac{|\cA|T}{\delta}}.
    \end{align*}
    Combining with $\operatorname{Reg}(T)\leq T$ and absorbing
    logarithmic factors yields
    \begin{align*}
        \E[\operatorname{Reg}(T)]
        \leq\widetilde{\mathcal O}\!\left(
          \min\{T,\sqrt{|\cA|T/\delta}\}\right).
    \end{align*}
\end{proof}
}

{
\paragraph{Planning accuracy.}\label{app:planning-accuracy}
Consider an episode with $\cC_k\neq\varnothing$. Let $(g_k,h_k)$
denote the exact optimistic solution, used only for comparison.
Since $r(s,a)\in[0,1]$, the initial residual has span at most one.
Normalized relative value iteration from zero satisfies
\[
\operatorname{span}(v^{(n)})
\leq\sum_{j=0}^{n-1}(1-\gamma_\delta)^j
\leq H_\delta.
\]
Let $v$ be a returned iterate with
$\operatorname{span}(\cL_kv-v)\leq\varepsilon_{\mathrm{pl}}$,
and let $\pi_k$ be exactly greedy with respect to $v$.
On $P\in\cC_k$, monotonicity and additive homogeneity give
\[
g_{\rob}^*(P)\leq g_k
\leq\max_s\bigl((\cL_kv)(s)-v(s)\bigr).
\]
For the second inequality, take a state maximizing $h_k-v$ and
use $h_k\leq v+\max_s(h_k-v)(s)\1$ in the optimality equation.
The robust policy operator minimizes over a set containing $M_k$.
Stationarity under this fixed worst-case kernel therefore gives
\[
\nu_k^\top(\cL_{P,\pi_k}^{\rob}v-v)
\leq g_{\rob}^{\pi_k}(P).
\]
Moreover, $\max_s(\cL_kv-v)(s)-\nu_k^\top(\cL_kv-v)$ is at most the residual span. Consequently,
\begin{align*}
g_{\rob}^*(P)-g_{\rob}^{\pi_k}(P)
&\leq\varepsilon_{\mathrm{pl}}
+\nu_k^\top(\cL_{k,\pi_k}v-\cL_{P,\pi_k}^{\rob}v)\\
&\leq\varepsilon_{\mathrm{pl}}
+2L_\delta\nu_k^\top f_k,
\end{align*}
where $f_k(s)=\beta'_k(s,\pi_k(s))$. The first inequality uses
$\cL_kv=\cL_{k,\pi_k}v$. For the second, the proof of
Lemma~\ref{lem:robust-backup-confidence-error} applies with $v$ in
place of $h_k$ because $\operatorname{span}(v)\leq H_\delta$.
The positive part of the gain gap minus
$\varepsilon_{\mathrm{pl}}$ is therefore bounded by
$\min\{1,2L_\delta\nu_k^\top f_k\}$.
Applying the stationary comparison and Poisson argument above
to this quantity yields
\[
\E[\operatorname{Reg}(T)]
\leq T\varepsilon_{\mathrm{pl}}
+\frac54\left(
2L_\delta\E[\Sigma_\beta(T)]
+\frac{K_{\max}(T)}{\eta_P}
\right)+1.
\]
Thus the same upper bound acquires at most
$T\varepsilon_{\mathrm{pl}}$.
Successive residual spans contract by $1-\gamma_\delta$,
and the initial residual span is at most one, giving the
stated iteration count.
}

\begin{repcor}{cor:online-to-batch-sample-complexity}
    Suppose the assumptions of Theorem~\ref{thm:robust-regret-upper} hold.
    After running the algorithm for $T$ time steps, draw
    $U_T\sim\operatorname{Unif}\{0,\ldots,T-1\}$
    independently of the trajectory and the learner's
    randomization, and let $K_T$ be the episode containing time $U_T$.
    Output the stationary policy $\pi_{K_T}$. Then
    \begin{align*}
        \E\left[
            g^*_\rob(P)-g^{\pi_{K_T}}_\rob(P)
        \right]
        \leq
        \widetilde{\mathcal O}\!\left(
            \min\{1,\sqrt{|\cA|/(\delta T)}\}\right).
    \end{align*}
    Consequently, for any $\varepsilon\in(0,1)$, it suffices to take
    \begin{align*}
        T
        =
        \widetilde{\mathcal O}\!\left(
            \frac{|\cA|}{\delta\varepsilon^2}\right)
    \end{align*}
    to make the expected robust optimality gap at most $\varepsilon$.
\end{repcor}

\begin{proof}
    Condition on the trajectory and the learner's randomization through time $T$. Since episode $k$
    contains exactly $\bar\tau_k(T)$ of the first $T$ time steps,
    \begin{align*}
        \E\left[
            g^*_{\rob}(P)-g^{\pi_{K_T}}_{\rob}(P)
            \,\middle|\,\mathcal F_T
        \right]
        =
        \frac{1}{T}
        \sum_{k=1}^{K(T)}
        \bar\tau_k(T)
        \left(
            g^*_{\rob}(P)-g^{\pi_k}_{\rob}(P)
        \right)
        =
        \frac{1}{T}\operatorname{Reg}(T).
    \end{align*}
    {
    Taking expectations and applying
    Theorem~\ref{thm:robust-regret-upper} gives
    \begin{align*}
        \E\left[
            g^*_\rob(P)-g^{\pi_{K_T}}_\rob(P)
        \right]
        \leq\widetilde{\mathcal O}\!\left(
            \min\{1,\sqrt{|\cA|/(\delta T)}\}\right).
    \end{align*}
    More explicitly, its proof yields, for a universal constant $C$,
    \begin{align*}
        \E\left[g^*_\rob(P)-g^{\pi_{K_T}}_\rob(P)\right]
        \leq C\log(2|\cS||\cA|T)
            \sqrt{\frac{|\cA|}{\delta T}}.
    \end{align*}
    Let $Z:=|\cA|/(\delta\varepsilon^2)$. A sufficiently large
    universal constant $C'$ makes
    \begin{align*}
        T\geq C'Z\log^2(2|\cS||\cA|Z)
    \end{align*}
    sufficient to ensure expected error at most $\varepsilon$.
    Absorbing these logarithms gives the claimed sample complexity.
    }
\end{proof}

\section{Proofs for relaxing the full-support assumption}

Throughout this section, the supports
$J_{s,a}=\operatorname{supp}(P(\cdot\mid s,a))$ are known.
Assumption~\ref{ass:2} holds with parameters $(m_\land,p_\land)$ and
reference measure $\psi=\operatorname{Unif}(\cS)$. We also assume
$\epsilon>2$ and
$0<\delta\leq\mathfrak p_\land^2/\epsilon$. For
$\pi\in\Pi_{\det}$, let $r_\pi(s):=r(s,\pi(s))$, and let
$c_{\delta,\epsilon}
=\sqrt{\epsilon\delta}-\sqrt{\delta/2}$ and
$p_\rob=|\cS|c_{\delta,\epsilon}^{\,m_\land}$.
The known-support assumption ensures that all feasible nominal centers and their adversarial rows remain on the same face of the probability simplex,
while the lower bound on their positive coordinates will yield the
uniform minorization established below.

Although Appendices~A--C are written under
Assumption~\ref{strong_assumption}, the results used in this section
extend by applying them on the appropriate face of the simplex. Fix a
row $q$, let $J=\operatorname{supp}(q)$, and
$\Delta(J)=\{\bar q:\operatorname{supp}(\bar q)\subseteq J\}$.
If $\bar q$ is feasible for $\sigma_\delta(q,u)$, then
$D_\KL(\bar q\|q)<\infty$, which forces $\bar q_j=0$ whenever
$q_j=0$. Thus the primal optimization is entirely contained in
$\Delta(J)$. The same is true of the dual representation: coordinates
outside $J$ vanish from its exponential sum because $q_j=0$ there.
Consequently, deleting these coordinates leaves both the value of the
robust backup and its set of optimizers unchanged.

The row $q$ lies in the relative interior of $\Delta(J)$ because it is
strictly positive on $J$. We may therefore apply
Proposition~\ref{prop:strong-duality},
Lemma~\ref{lem:local-adversarial-sensitivity}, and
Definition~\ref{def:local-condition-number} on this lower-dimensional
simplex, with $\cS$ replaced by $J$ and all perturbations restricted to
$\Delta(J)$. We use $\kappa_{\mathrm{loc}}$ for the resulting relative
condition number. {
If $u$ is constant on $J$, the robust backup is constant on the entire face, so its local condition number is zero. More generally, suppose $\sigma_\delta(q,u)=\min_Ju$ and $u$ is nonconstant on $J$. Extend the dual objective by $\Phi(p,0;u):=\min_Ju$. Put $I:=\argmin_{j\in J}u_j$. Attaining $\min_Ju$ requires $-\log q(I)\leq\delta$. For every $\lambda>0$, after subtracting $\min_Ju$ from $u$, the exponential sum strictly exceeds $q(I)\geq e^{-\delta}$, so $\Phi(q,\lambda;u)<\min_Ju$. Thus the unique maximizing multiplier at $q$ is zero. Nearby maximizing multipliers $\lambda_p$ lie in the common compact interval $[0,\operatorname{span}_J(u)/\delta]$, since $\Phi(p,\lambda;u)\leq\max_Ju-\lambda\delta$. Joint continuity and uniqueness imply $\lambda_p\to0$ as $p\to q$ within the same face. Put $\eta:=\min_{j\in J}q_j/2>0$. For nearby $p$, every row on the segment from $p$ to $q$ has coordinates at least $\eta$. Evaluating both dual objectives at $\lambda_p$ and applying Proposition~\ref{prop:Phi-lipschitz} gives
\[
0\leq\sigma_\delta(p,u)-\sigma_\delta(q,u)
\leq\frac{\lambda_p}{2\eta}\|p-q\|_1
=o(\|p-q\|_1).
\]
Thus the defining local limit is zero even when the KL constraint binds with zero multiplier.
} By construction, $P$ and every
$Q\in\cC_k$ have support exactly $J_{s,a}$ at each $(s,a)$. Hence every
row comparison below occurs within a common face and never introduces
or removes a support point.

Lemma~\ref{lem:robust-policy-operator-comparison} is stated for the
greedy policy used in Section~5, but its proof does not use how that
policy is obtained. It requires only the robust Poisson equation
$g_k\1+h_k=\cL_{k,\pi_k}h_k$, the optimism inequality
$g_k\geq g^*_\rob(P)$, and a stationary distribution $\nu_k$ for a
worst-case kernel attaining the robust value of $\pi_k$. On the event
$P\in\cC_k$, the policywise construction used here satisfies the first
relation by its defining robust policy evaluation. The second follows
because the true kernel $P$ is feasible in the optimistic problem, and
Proposition~\ref{prop:relaxed-minorization} provides attainment of the
inner minimum together with a unique stationary distribution for the
corresponding worst-case kernel. The proof of
Lemma~\ref{lem:robust-policy-operator-comparison} therefore applies
without modification. Finally, Propositions~\ref{Kmax}
and~\ref{prop:beta-sum}, together with
Lemma~\ref{lem:kernel-concentration}, depend only on visitation counts,
the episode stopping rule, and rowwise concentration. They do not
require full support and hence remain valid in the present setting.

\begin{proposition}
\label{prop:relaxed-minorization}
    Let $Q\in\overline{\mathcal M}_\land$ and
    $\widetilde Q\in\cU^Q$. Then:
    \begin{enumerate}
        \item For every $(s,a)$,
        $\operatorname{supp}(\widetilde Q(\cdot\mid s,a))=J_{s,a}$ and
        $\widetilde Q(s'\mid s,a)\geq c_{\delta,\epsilon}$ for every
        $s'\in J_{s,a}$.
        \item For every $(s,a)$,
        $\widetilde Q(\cdot\mid s,a)
        \geq c_{\delta,\epsilon}P(\cdot\mid s,a)$ componentwise.
        \item For every $\pi\in\Pi_{\det}$,
        $\widetilde Q_\pi^{\,m_\land}(s,\cdot)
        \geq p_\rob\psi(\cdot)$ for every $s\in\cS$, where
        $p_\rob\in(0,1)$.
        \item For every possibly randomized $\pi\in\Pi$,
        \begin{align*}
            P_\pi^{\,m_\land}(s,\cdot)
            &\geq
            p_\land|\cA|^{-m_\land}\psi(\cdot),\\
            \widetilde Q_\pi^{\,m_\land}(s,\cdot)
            &\geq
            p_\rob|\cA|^{-m_\land}\psi(\cdot).
        \end{align*}
    \end{enumerate}
    Consequently, every $\widetilde Q_\pi$ is uniformly ergodic and
    has a unique stationary distribution. Hence
    $g^\pi_{\widetilde Q}$ exists and is independent of the initial
    state. Moreover, $\cU^Q$ is compact, and the minimum defining
    $g^\pi_\rob(Q)$ is attained.
\end{proposition}

\begin{proof}
    Fix $(s,a)$. Since
    $D_\KL(\widetilde Q(\cdot\mid s,a)\|
    Q(\cdot\mid s,a))\leq\delta$, we have
    $\widetilde Q(\cdot\mid s,a)\ll Q(\cdot\mid s,a)$, so
    $\widetilde Q$ vanishes outside $J_{s,a}$. For
    $s'\in J_{s,a}$, Pinsker's inequality and the definition of
    $\overline{\mathcal M}_\land$ give
    \begin{align*}
        \widetilde Q(s'\mid s,a)
        &\geq
        Q(s'\mid s,a)
        -
        \left\|
            \widetilde Q(\cdot\mid s,a)-Q(\cdot\mid s,a)
        \right\|_{\mathrm{TV}}\\
        &\geq
        \sqrt{\epsilon\delta}-\sqrt{\frac{\delta}{2}}
        =
        c_{\delta,\epsilon}>0.
    \end{align*}
    This proves Part~1. Since both kernels vanish outside $J_{s,a}$
    and $P(s'\mid s,a)\leq1$, Part~1 also gives
    $\widetilde Q(s'\mid s,a)
    \geq c_{\delta,\epsilon}P(s'\mid s,a)$, proving Part~2.

    Fix $\pi\in\Pi_{\det}$ and $s,s'\in\cS$. By
    Assumption~\ref{ass:2}, $P_\pi^{m_\land}(s,s')>0$, so there is a
    length-$m_\land$ path from $s$ to $s'$ using only transitions in
    the support of $P_\pi$. Part~1 assigns probability at least
    $c_{\delta,\epsilon}$ to every transition on this path. Therefore,
    \begin{align*}
        \widetilde Q_\pi^{\,m_\land}(s,s')
        \geq
        c_{\delta,\epsilon}^{\,m_\land}
        =
        \frac{p_\rob}{|\cS|},
    \end{align*}
    proving Part~3. Moreover, from any fixed initial state,
    Assumption~\ref{ass:2} provides one such path to each terminal
    state. For any fixed initial state $s$, Assumption~\ref{ass:2} guarantees
    a positive-probability path of length $m_\land$ from $s$ to each
    $s'\in\cS$. Since every positive transition probability is at least
    $\mathfrak p_\land$, each such path has probability at least
    $\mathfrak p_\land^{m_\land}$. Therefore,
    $P_\pi^{m_\land}(s,s')\geq\mathfrak p_\land^{m_\land}$ for every
    $s'$, and summing over $s'$ yields
    $|\cS|\mathfrak p_\land^{m_\land}\leq1$. Since
    $0<c_{\delta,\epsilon}<\mathfrak p_\land$, it follows that
    $p_\rob\in(0,1)$.

    Now let $\pi\in\Pi$ be randomized and choose
    $\pi_0(s)\in\arg\max_a\pi(a\mid s)$. Then
    $\pi(\pi_0(s)\mid s)\geq1/|\cA|$, and hence
    $P_\pi\geq|\cA|^{-1}P_{\pi_0}$. Taking powers and applying
    Assumption~\ref{ass:2} proves the first inequality in Part~4.
    Along every length-$m_\land$ support path of $P_{\pi_0}$,
    the corresponding transition under $\widetilde Q_\pi$ is at least
    $c_{\delta,\epsilon}/|\cA|$. The support-path argument used in
    Part~3 therefore proves the second inequality.

    The minorization bounds imply uniform ergodicity, so each induced
    kernel has a unique stationary distribution and an
    initial-state-independent average reward. Each rowwise KL ball is
    closed in $\Delta(J_{s,a})$ and hence compact; therefore their
    finite product $\cU^Q$ is compact. The common minorization also
    makes $\widetilde Q\mapsto g^\pi_{\widetilde Q}$ continuous for
    each fixed $\pi$, so the minimum defining $g^\pi_\rob(Q)$ is
    attained.
\end{proof}

\begin{repthm}{robust-m-span}
    Suppose Assumption~\ref{ass:2} holds. For every
    $\pi\in\Pi_{\det}$ and $Q\in\overline{\mathcal M}_\land$, define
    \(
        \cL^\rob_{Q,\pi}u(s)
        :=
        r(s,\pi(s))+\sigma^Q_{s,\pi(s)}(u).
    \)
    Then, for all $u,v\in\R^\cS$,
    \begin{align*}
        \operatorname{span}\!\left(
            (\cL^\rob_{Q,\pi})^{m_\land}u
            -
            (\cL^\rob_{Q,\pi})^{m_\land}v
        \right)
        \leq
        (1-p_\rob)\operatorname{span}(u-v),
    \end{align*}
    where
    $p_\rob=|\cS|c_{\delta,\epsilon}^{\,m_\land}$.
    Consequently, there is a unique pair
    $\bigl(g^\pi_\rob(Q),h^{\pi,Q}_\rob\bigr)$ satisfying
    \[
        g^\pi_\rob(Q)\1+h^{\pi,Q}_\rob
        =
        \cL^\rob_{Q,\pi}h^{\pi,Q}_\rob,
        \qquad
        h^{\pi,Q}_\rob(s_\circ)=0.
    \]
    Moreover,
    \begin{align*}
        g^\pi_\rob(Q)
        =
        \min_{\widetilde Q\in\cU^Q}g^\pi_{\widetilde Q},
        \qquad
        \operatorname{span}(h^{\pi,Q}_\rob)
        \leq
        \frac{m_\land}{p_\rob}\operatorname{span}(r_\pi).
    \end{align*}
\end{repthm}

\begin{proof}
    Let $\cL:=\cL^\rob_{Q,\pi}$. As shown in the proof of
    Theorem~\ref{thm:robust-bellman-fixed-point}, $\cL$ is monotone and
    additively homogeneous. Fix $u,v\in\R^\cS$, and let
    $u_k=\cL^ku$ and $v_k=\cL^kv$. For each $k$ and $s$, choose
    \[
        q_k^v(s,\cdot)
        \in
        \arg\min_{q\in\cU^Q_{s,\pi(s)}(\delta)}q^\top v_k,
    \]
    and let $Q_k^v$ be the stochastic matrix formed by these rows.
    Evaluating the backup of $u_k$ at a minimizer for $v_k$ gives
    \begin{align*}
        &u_{k+1}(s)-v_{k+1}(s) =
        \min_{q\in\cU^Q_{s,\pi(s)}(\delta)}q^\top u_k
        -q_k^v(s,\cdot)^\top v_k
        \leq q_k^v(s,\cdot)^\top(u_k-v_k),\\
        &u_{m_\land}-v_{m_\land}
        \leq
        Q_{m_\land-1}^v\cdots Q_0^v(u-v).
    \end{align*}

    Every $Q_k^v$ has the same support as $P_\pi$ and assigns probability
    at least $c_{\delta,\epsilon}$ to every supported transition. For any
    $s,s'\in\cS$, Assumption~\ref{ass:2} implies
    $P_\pi^{m_\land}(s,s')>0$, so there is a supported path of length
    $m_\land$ from $s$ to $s'$. The contribution of this path to the
    time-varying product is at least
    \begin{align*}
        \bigl[Q_{m_\land-1}^v\cdots Q_0^v\bigr](s,s')
        \geq
        c_{\delta,\epsilon}^{\,m_\land}
        =
        \frac{p_\rob}{|\cS|}.
    \end{align*}
    Thus the product is minorized by $p_\rob\psi$. Decomposing each row
    into its common part $p_\rob\psi$ and a residual distribution gives
    \begin{align*}
        \max_s(u_{m_\land}-v_{m_\land})(s)
        &\leq
        p_\rob\psi^\top(u-v)
        +(1-p_\rob)\max_s(u-v)(s).
    \end{align*}
    Repeating the argument with minimizers for $u_k$ gives
    \begin{align*}
        \min_s(u_{m_\land}-v_{m_\land})(s)
        &\geq
        p_\rob\psi^\top(u-v)
        +(1-p_\rob)\min_s(u-v)(s).
    \end{align*}
    Subtracting these two inequalities proves the claimed span
    contraction. The argument also explains why $p_\land$ does not enter
    $p_\rob$: here Assumption~\ref{ass:2} is used to guarantee a supported
    path between every pair of states, while the probability of that path
    is controlled directly by $c_{\delta,\epsilon}$.

    Additive homogeneity makes the map induced by $\cL^{m_\land}$ on
    $\R^\cS/\R\1$ well defined. The span seminorm is a norm on this
    quotient, and the preceding contraction makes the induced map a
    contraction. Banach's theorem therefore gives a unique equivalence
    class $[h]$ such that
    \[
        \cL^{m_\land}h=h+\bar g\1
    \]
    for some $\bar g\in\R$. Applying $\cL$ to this relation shows that
    $[\cL h]$ is another fixed point of the induced map. Hence
    $[\cL h]=[h]$, so $\cL h=h+g\1$ for some $g\in\R$ and
    $\bar g=m_\land g$. Any other additive eigenvector determines another
    fixed point of the quotient map and therefore differs from $h$ only
    by a constant. The normalization at $s_\circ$ fixes this constant and
    proves uniqueness of the normalized pair.

    For each state, choose a minimizing row for
    $\sigma^Q_{s,\pi(s)}(h)$ and assemble these rows into
    $\widetilde Q^*\in\cU^Q$, which is possible by state-action
    rectangularity. Then, for every $\widetilde Q\in\cU^Q$,
    \begin{align*}
        g\1+h
        =
        r_\pi+\widetilde Q^*_\pi h,
        \qquad
        g\1+h
        \leq
        r_\pi+\widetilde Q_\pi h.
    \end{align*}
    Multiplying the first relation by the stationary distribution of
    $\widetilde Q^*_\pi$ gives $g=g^\pi_{\widetilde Q^*}$. Multiplying the
    second by the stationary distribution of $\widetilde Q_\pi$ gives
    $g\leq g^\pi_{\widetilde Q}$ for every $\widetilde Q\in\cU^Q$.
    Therefore
    $g=\min_{\widetilde Q\in\cU^Q}g^\pi_{\widetilde Q}
    =g^\pi_\rob(Q)$, with the minimum attained by $\widetilde Q^*$.

    Finally, monotonicity and additive homogeneity imply
    $\operatorname{span}(\cL x-\cL y)
    \leq\operatorname{span}(x-y)$. Since $\cL0=r_\pi$, induction gives
    $\operatorname{span}(\cL^{m_\land}0)
    \leq m_\land\operatorname{span}(r_\pi)$. Hence
    \begin{align*}
        \operatorname{span}(h)
        =
        \operatorname{span}(\cL^{m_\land}h)
        &\leq
        \operatorname{span}(
            \cL^{m_\land}h-\cL^{m_\land}0
        )
        +
        \operatorname{span}(\cL^{m_\land}0)\\
        &\leq
        (1-p_\rob)\operatorname{span}(h)
        +
        m_\land\operatorname{span}(r_\pi).
    \end{align*}
    Rearranging proves
    $\operatorname{span}(h)
    \leq m_\land\operatorname{span}(r_\pi)/p_\rob$.
\end{proof}

\begin{repcor}{extended-policy-m-span}
    For every $k$ with $\cC_k\neq\varnothing$, every
    $\pi\in\Pi_{\det}$, and all $u,v\in\R^\cS$,
    \begin{align*}
        \operatorname{span}\!\left(
            (\cL_{k,\pi})^{m_\land}u
            -
            (\cL_{k,\pi})^{m_\land}v
        \right)
        \leq
        (1-p_\rob)\operatorname{span}(u-v).
    \end{align*}
    Moreover, there is a unique pair $(g^\pi_k,h^\pi_k)$ satisfying
    $g^\pi_k\1+h^\pi_k=\cL_{k,\pi}h^\pi_k$,
    $h^\pi_k(s_\circ)=0$, and
    $\operatorname{span}(h^\pi_k)
    \leq m_\land\operatorname{span}(r_\pi)/p_\rob$.
\end{repcor}
\begin{proof}
    Let $\cL:=\cL_{k,\pi}$. This operator is monotone and additively
    homogeneous. Fix $u,v\in\R^\cS$ and let
    $u_t=\cL^tu$ and $v_t=\cL^tv$. By compactness and state-action
    rectangularity of $\cC_k$, for each $t$ we may choose
    $Q_t^u\in\cC_k$ whose relevant rows attain the outer maxima defining
    $\cL u_t$ simultaneously in every state. For each $s$, let
    $q_t^v(s,\cdot)$ minimize $q^\top v_t$ in the ambiguity set centered at
    $Q_t^u(\cdot\mid s,\pi(s))$, and let $M_t^v$ be the stochastic matrix
    formed by these rows. Evaluating both backups using this center and
    distribution gives
    \begin{align*}
        u_{t+1}-v_{t+1}
        &\leq M_t^v(u_t-v_t),\\
        u_{m_\land}-v_{m_\land}
        &\leq
        M_{m_\land-1}^v\cdots M_0^v(u-v).
    \end{align*}

    By Proposition~\ref{prop:relaxed-minorization}, Part~1, every $M_t^v$
    has the same support as $P_\pi$ and assigns probability at least
    $c_{\delta,\epsilon}$ to every supported transition. For any
    $s,s'\in\cS$, Assumption~\ref{ass:2} guarantees a supported path of
    length $m_\land$ from $s$ to $s'$. The contribution of this path to the
    time-varying product is at least
    $c_{\delta,\epsilon}^{m_\land}=p_\rob/|\cS|$. Hence
    $M_{m_\land-1}^v\cdots M_0^v\geq p_\rob\psi$.

    Repeating the argument with $u$ and $v$ interchanged gives a possibly
    different product satisfying the same minorization and providing a
    lower bound on $u_{m_\land}-v_{m_\land}$. Decomposing the rows of the
    two products into their common part $p_\rob\psi$ and residual
    distributions yields
    \begin{align*}
        \max_s(u_{m_\land}-v_{m_\land})(s)
        &\leq
        p_\rob\psi^\top(u-v)
        +(1-p_\rob)\max_s(u-v)(s),\\
        \min_s(u_{m_\land}-v_{m_\land})(s)
        &\geq
        p_\rob\psi^\top(u-v)
        +(1-p_\rob)\min_s(u-v)(s).
    \end{align*}
    Subtracting proves the span contraction. Intuitively, every sequence
    of optimistic centers and adversarial rows preserves at least
    $p_\rob$ common mass after $m_\land$ steps; only the remaining mass can
    carry the span of $u-v$.

    The contraction makes the map induced by $\cL^{m_\land}$ on
    $\R^\cS/\R\1$ a contraction in the span norm. Banach's theorem gives a
    unique fixed equivalence class $[h]$. Since $\cL$ commutes with its
    $m_\land$-th iterate, $[\cL h]$ is the same fixed point, and therefore
    $\cL h=h+g\1$ for some $g\in\R$. Normalizing at $s_\circ$ gives the
    unique pair $(g_k^\pi,h_k^\pi)$.

    Finally, monotonicity and additive homogeneity make $\cL$
    span-nonexpansive. Since $\cL0=r_\pi$, induction gives
    $\operatorname{span}(\cL^{m_\land}0)
    \leq m_\land\operatorname{span}(r_\pi)$. Applying the contraction
    between $h$ and $0$ gives
    \begin{align*}
        \operatorname{span}(h)
        \leq
        (1-p_\rob)\operatorname{span}(h)
        +m_\land\operatorname{span}(r_\pi).
    \end{align*}
    Rearranging proves the stated bound.
\end{proof}

\begin{lemma}
\label{lem:subsolution-gain}
    Let $\cL:\R^\cS\to\R^\cS$ be monotone and additively homogeneous with
    an additive eigenpair $g\1+h=\cL h$. If
    $\cL u\geq\gamma\1+u$ componentwise, then $g\geq\gamma$.
\end{lemma}
\begin{proof}
    Monotonicity and additive homogeneity give
    $\cL^nu\geq n\gamma\1+u$ for every $n\geq1$. Moreover,
    $u\leq h+\|u-h\|_\infty\1$, and hence
    $\cL^nu\leq ng\1+h+\|u-h\|_\infty\1$. Comparing these bounds at any
    state, dividing by $n$, and letting $n\to\infty$ gives
    $\gamma\leq g$.
\end{proof}

\begin{repprop}{prop:deterministic-robust-optimality}
    Under Assumption~\ref{ass:2} and state-action rectangularity of the KL
    ambiguity set,
    $g^*_\rob(P)=\max_{\pi\in\Pi_{\det}}g^\pi_\rob(P)$.
\end{repprop}
\begin{proof}
    Since $\Pi_{\det}\subseteq\Pi$,
    $\max_{\pi\in\Pi_{\det}}g^\pi_\rob(P)\leq g^*_\rob(P)$. We prove the
    reverse inequality. Extend the policy operator $\cL^\rob_{P,\pi}$ to stationary randomized policies by
    $\cL^\rob_{P,\pi}u(s)
    :=\sum_a\pi(a\mid s)\{r(s,a)+\sigma^P_{s,a}(u)\}$.

    We first show that this operator admits an additive eigenpair.
    In the comparison of two iterates, choose, for every $(s,a)$,
    \begin{align*}
        q_t^v(s,a,\cdot)
        \in
        \arg\min_{q\in\cU^P_{s,a}(\delta)}q^\top v_t.
    \end{align*}
    Since the same distribution is feasible for the minimization involving $u_t$,
    \begin{align*}
        u_{t+1}(s)-v_{t+1}(s)
        &=
        \sum_a\pi(a\mid s)
        \left\{
            \sigma^P_{s,a}(u_t)-\sigma^P_{s,a}(v_t)
        \right\}\\
        &\leq
        \sum_a\pi(a\mid s)
        q_t^v(s,a,\cdot)^\top(u_t-v_t)
        =
        M_t^v(s,\cdot)(u_t-v_t),
    \end{align*}
    where
    \begin{align*}
        M_t^v(s,\cdot)
        =
        \sum_a\pi(a\mid s)q_t^v(s,a,\cdot).
    \end{align*}
    Thus $u_{t+1}-v_{t+1}\leq M_t^v(u_t-v_t)$. Since each $M_t^v$ is
    componentwise nonnegative, iterating this inequality gives
    \begin{align*}
        u_{m_\land}-v_{m_\land}
        \leq
        M_{m_\land-1}^v\cdots M_0^v(u-v).
    \end{align*}
     Choose
    $\pi_0(s)\in\arg\max_a\pi(a\mid s)$, so that
    $\pi(\pi_0(s)\mid s)\geq1/|\cA|$. Every supported transition of
    $P_{\pi_0}$ therefore receives probability at least
    $c_{\delta,\epsilon}/|\cA|$ under every $M_t^v$. Assumption~\ref{ass:2}
    provides a supported path of length $m_\land$ between every pair of
    states, and hence
    \begin{align*}
        M_{m_\land-1}^v\cdots M_0^v
        \geq
        \frac{p_\rob}{|\cA|^{m_\land}}\psi.
    \end{align*}
    The same bound holds for the product obtained after interchanging the
    two iterates. The preceding two-sided argument therefore shows that
    $(\cL^\rob_{P,\pi})^{m_\land}$ is span-contractive with modulus
    $1-p_\rob/|\cA|^{m_\land}$, and the quotient-space argument gives an
    additive eigenpair
    $g^\pi\1+h^\pi=\cL^\rob_{P,\pi}h^\pi$.

    Let $r_\pi(s):=\sum_a\pi(a\mid s)r(s,a)$. State-action rectangularity
    allows the minimizing rows for $h^\pi$ to be assembled into a kernel
    $\widetilde Q^*\in\cU^P$. Thus, for every
    $\widetilde Q\in\cU^P$,
    \begin{align*}
        g^\pi\1+h^\pi
        =
        r_\pi+\widetilde Q^*_\pi h^\pi
        \leq
        r_\pi+\widetilde Q_\pi h^\pi.
    \end{align*}
    Proposition~\ref{prop:relaxed-minorization} gives a unique stationary
    distribution for each induced kernel. Multiplying the equality by the
    stationary distribution of $\widetilde Q^*_\pi$ and the inequality by
    that of $\widetilde Q_\pi$ gives
    $g^\pi=g^\pi_{\widetilde Q^*}\leq g^\pi_{\widetilde Q}$ for every
    $\widetilde Q\in\cU^P$. Hence
    $g^\pi=g^\pi_\rob(P)$, with the minimum attained by
    $\widetilde Q^*$.

    Finally, choose
    $\pi^\dagger(s)\in
    \arg\max_a\{r(s,a)+\sigma^P_{s,a}(h^\pi)\}$. Since a maximum dominates
    a weighted average,
    \begin{align*}
        \cL^\rob_{P,\pi^\dagger}h^\pi
        \geq
        g^\pi\1+h^\pi.
    \end{align*}
    The radius condition gives $P\in\overline{\mathcal M}_\land$, so
    Theorem~\ref{robust-m-span} provides an additive eigenpair for
    $\cL^\rob_{P,\pi^\dagger}$ with eigenvalue
    $g^{\pi^\dagger}_\rob(P)$. Lemma~\ref{lem:subsolution-gain} then gives
    $g^{\pi^\dagger}_\rob(P)\geq g^\pi=g^\pi_\rob(P)$. Since $\pi$ was
    arbitrary, taking the supremum over $\Pi$ proves the reverse
    inequality.
\end{proof}

\begin{replem}{lem:local-robust-backup-confidence-error}
    Let $\delta>0$ and let $p,q\in\Delta(\cS)$ have the same support.
    Then, for every $u\in\R^\cS$,
    \begin{align*}
        \sigma_\delta(q,u)-\sigma_\delta(p,u)
        \leq
        \kappa_{\mathrm{loc}}(q,u,\delta)\,\|q-p\|_1.
    \end{align*}
    Consequently, suppose $P\in\cC_k$, and for each $s\in\cS$ choose
    $Q_{k,s}\in\arg\max_{Q\in\cC_k}
    \sigma^Q_{s,\pi_k(s)}(h_k)$ and set
    $q_{k,s}:=Q_{k,s}(\cdot\mid s,\pi_k(s))$. Then
    \begin{align*}
        [\cL_{k,\pi_k}h_k](s)-[\cL^{\rob}_{P,\pi_k}h_k](s)
        \leq
        2\min\{1,\beta'_k(s,\pi_k(s))\}
        \,\kappa_{\mathrm{loc}}(q_{k,s},h_k,\delta).
    \end{align*}
\end{replem}
\begin{proof}
    Let $J:=\operatorname{supp}(p)=\operatorname{supp}(q)$ and work on
    $\Delta(J)$. If
    $\sigma_\delta(q,u)=\min_{i\in J}u_i$, then
    $\sigma_\delta(p,u)\geq\min_{i\in J}u_i$, so the left-hand side is
    nonpositive and the same-face argument above gives $\kappa_{\mathrm{loc}}(q,u,\delta)=0$, proving the claim.

    Otherwise, the dual maximum is attained at some finite
    $\lambda_q^*>0$. Let $q^*$ be the associated adversarial optimizer
    and let $\ell_i^*:=q_i^*/q_i$ on $J$. The primal-dual relation gives
    $\ell_i^*=e^{-u_i/\lambda_q^*}/
    \sum_{j\in J}q_j e^{-u_j/\lambda_q^*}$ and
    $\sum_{i\in J}q_i\ell_i^*=1$. Strong duality on $\Delta(J)$ and
    $\log x\leq x-1$ therefore give
    \begin{align*}
        \sigma_\delta(q,u)-\sigma_\delta(p,u)
        &\leq \Phi(q,\lambda_q^*;u)-\Phi(p,\lambda_q^*;u)\\
        &=\lambda_q^*\log
        \frac{\sum_{i\in J}p_i e^{-u_i/\lambda_q^*}}
             {\sum_{i\in J}q_i e^{-u_i/\lambda_q^*}}\\
        &\leq\lambda_q^*\sum_{i\in J}\ell_i^*(p_i-q_i)\\
        &=(-\lambda_q^*\ell^*)^\top(q-p)\\
        &\leq
        \frac{\lambda_q^*}{2}\operatorname{span}(\ell^*)\|q-p\|_1
        =
        \kappa_{\mathrm{loc}}(q,u,\delta)\|q-p\|_1,
    \end{align*}
    where the last inequality follows from  $\1^\top(q-p)=0$
    and H\"older's inequality applied after centering $-\lambda_q^*\ell^*$.

    For the second claim, fix $s$ and put $a:=\pi_k(s)$. The maximizer
    $Q_{k,s}$ exists by compactness of $\cC_k$ and continuity of the
    robust backup. By its choice, the operator gap equals
    $\sigma_\delta(q_{k,s},h_k)
    -\sigma_\delta(P(\cdot\mid s,a),h_k)$. Both rows have support
    $J_{s,a}$, so the first claim applies. Moreover, both belong to the
    $\ell_1$-ball of radius $\beta'_k(s,a)$ around
    $\widehat P_{k-1}(\cdot\mid s,a)$, while the $\ell_1$ distance between
    probability vectors is at most $2$. Hence
    $\|q_{k,s}-P(\cdot\mid s,a)\|_1
    \leq2\min\{1,\beta'_k(s,a)\}$, which proves the result.
\end{proof}

\begin{repprop}{prop:uniform-kappa-bound}
    Suppose $q\in\Delta(\cS)$ satisfies
    $q_i>0\implies q_i\geq\sqrt{\epsilon\delta}$, where $\epsilon>2$.
    Then, for every $u\in\R^\cS$,
    \begin{align*}
        \kappa_{\mathrm{loc}}(q,u,\delta)
        \leq
        \frac12\left(1+\frac{1}{2\sqrt{2\epsilon}}\right)
        \operatorname{span}(u).
    \end{align*}
    Under the standing assumptions, this bound applies to every row of every
    $Q\in\overline{\mathcal M}_\land$ and to every row of $P$.
\end{repprop}
\begin{proof}
    \leavevmode When $\sigma_\delta(q,u)=\min_Ju$, the preceding same-face argument gives $\kappa_{\mathrm{loc}}=0$, so
    suppose the dual maximum is attained at some finite $\lambda^*>0$.
    Let $J:=\operatorname{supp}(q)$,
    $Z:=\sum_{j\in J}q_je^{-u_j/\lambda^*}$,
    $p_i^*:=q_ie^{-u_i/\lambda^*}/Z$,
    $\ell_i^*:=p_i^*/q_i$, and
    $\Sigma_J:=\max_Ju-\min_Ju$.
    Choose $i_0\in\arg\min_{i\in J}u_i$.

    The exponential tilt makes $\ell_{i_0}^*=\max_J\ell^*$, while
    $\sum_{i\in J}q_i\ell_i^*=1$ implies
    $\min_J\ell^*\leq1\leq\ell_{i_0}^*$. Moreover,
    $\log\ell_{i_0}^*-\log(\min_J\ell^*)=\Sigma_J/\lambda^*$.
    Applying the inequality
    \[
    \frac{a-b}{\log a-\log b}\leq\frac{a+b}{2},
    \qquad a>b>0,
    \]
    with $a=\ell_{i_0}^*$ and $b=\min_J\ell^*$ gives
    \begin{align*}
        \kappa_{\mathrm{loc}}(q,u,\delta)
        &=
        \frac{\Sigma_J}{2}
        \frac{\ell_{i_0}^*-\min_J\ell^*}
        {\log\ell_{i_0}^*-\log(\min_J\ell^*)}\\
        &\leq
        \frac{\Sigma_J}{4}
        \left(\ell_{i_0}^*+\min_J\ell^*\right)
        \leq
        \frac{\Sigma_J}{4}\left(\ell_{i_0}^*+1\right).
    \end{align*}
    Since $p^*$ is feasible, Pinsker's inequality gives
    $\|p^*-q\|_{\mathrm{TV}}\leq\sqrt{\delta/2}$, and hence
    \begin{align*}
        \ell_{i_0}^*
        =
        \frac{p_{i_0}^*}{q_{i_0}}
        \leq
        1+\frac{\sqrt{\delta/2}}{q_{i_0}}
        \leq
        1+\frac{1}{\sqrt{2\epsilon}}.
    \end{align*}
    Substituting this bound and using
    $\Sigma_J\leq\operatorname{span}(u)$ proves the claim. Intuitively, the
    robust optimizer shifts mass toward low-value states, but the support
    lower bound limits the largest likelihood ratio, while its
    $q$-weighted average being one also controls the opposite extreme.
\end{proof}

\begin{repcor}{cor:relaxed-lipschitz}
    Let $h_k$ be the normalized bias function of $\cL_{k,\pi_k}$ in episode
    $k$, and let $q_{k,s}$ be the maximizing row defined in
    Lemma~\ref{lem:local-robust-backup-confidence-error}. Under the assumptions
    of Corollary~\ref{extended-policy-m-span}, for every $s\in\cS$,
    \begin{align*}
        \kappa_{\mathrm{loc}}(q_{k,s},h_k,\delta)
        \leq
        L_{\delta,\land}
        :=
        \frac{m_\land}{2p_\rob}
        \left(1+\frac{1}{2\sqrt{2\epsilon}}\right)
        \max_{\pi\in\Pi_{\det}}\operatorname{span}(r_\pi),
    \end{align*}
    and, on the event $P\in\cC_k$,
    \begin{align*}
        [\cL_{k,\pi_k}h_k](s)-[\cL^{\rob}_{P,\pi_k}h_k](s)
        \leq
        2L_{\delta,\land}
        \min\{1,\beta'_k(s,\pi_k(s))\}.
    \end{align*}
\end{repcor}
\begin{proof}
    Since $q_{k,s}$ is a row of some
    $Q_{k,s}\in\cC_k\subseteq\overline{\mathcal M}_\land$,
    Proposition~\ref{prop:uniform-kappa-bound} applies. Combining it with
    $\operatorname{span}(h_k)
    \leq m_\land\operatorname{span}(r_{\pi_k})/p_\rob$
    proves the first claim. On $P\in\cC_k$, the second follows from
    Lemma~\ref{lem:local-robust-backup-confidence-error}.
\end{proof}

\begin{lemma}
\label{lem:relaxed-stationary-to-trajectory}
    Fix a deterministic index $k$ with $\bP(K(T)\geq k)>0$. Throughout this lemma, expectations are conditional on $K(T)\geq k$. Define
    \begin{align*}
        f_k(s):=\min\{1,\beta'_k(s,\pi_k(s))\}.
    \end{align*}
    Suppose that, for every deterministic stationary policy $\pi$,
    \begin{align*}
        P_\pi^{m_\land}(s,s')
        \geq \frac{p_\land}{|\cS|}
        \qquad\text{for all }s,s'\in\cS.
    \end{align*}
    Let $\nu_k\in\Delta(\cS)$ be measurable with respect to the history at the
    beginning of episode $k$. Then
    \begin{align*}
        \E\left[
            \bar\tau_k(T)\sum_{s\in\cS}\nu_k(s)f_k(s)
        \right]
        &\leq
        \E\left[\sum_{s\in\cS}\nu_k(s)f_k(s)\right]\\
        &\quad+
        \frac{|\cS|}{p_\land}
        \E\left[
            \sum_{t=t_k+1}^{t_k+\bar\tau_k(T)-1}f_k(S_t)
            +
            \min\{m_\land-1,\bar\tau_k(T)-1\}
            \operatorname{span}(f_k)
        \right],
    \end{align*}
    where the trajectory sum is interpreted as zero when
    $\bar\tau_k(T)=1$.
\end{lemma}

\begin{proof}
    Define
    \begin{align*}
        a_k
        &:=
        \sum_{s\in\cS}\nu_k(s)f_k(s),
        \qquad
        Y_j:=S_{t_k+j},
        \qquad
        \tau:=\bar\tau_k(T).
    \end{align*}
    Since $k\leq K(T)$, we have $\tau\geq1$. Moreover,
    $\nu_k$, $\pi_k$, $f_k$, and $a_k$ are
    $\mathcal F_{t_k}$-measurable.

    On an extension of the probability space, construct a process
    $(\widetilde Y_j)_{j\geq0}$ that agrees with the realized trajectory
    through the end of the truncated episode:
    \begin{align*}
        \widetilde Y_j=Y_j
        \qquad\text{for }0\leq j\leq\tau.
    \end{align*}
    After time $\tau$, continue the process using fresh transitions governed
    by $P_{\pi_k}$. Let
    \begin{align*}
        \mathcal H_j
        :=
        \mathcal F_{t_k}
        \vee
        \sigma(\widetilde Y_0,\ldots,\widetilde Y_j).
    \end{align*}
    Thus $\mathcal F_{t_k}\subseteq\mathcal H_j$, and, conditionally on
    $\mathcal F_{t_k}$, $(\widetilde Y_j)_{j\geq0}$ is a time-homogeneous
    Markov chain with transition kernel $P_{\pi_k}$.

    The doubling rule is one-step predictable: for every $i\geq1$,
    \(
        \{\tau>i\}\in\mathcal H_{i-1}.
    \)
    Indeed, the episode contains local time $i$ precisely when $t_k+i<T$ and none of the visits
    through local time $i-1$ has reached its doubling threshold. Both conditions are determined by the
    state-action history through time $t_k+i-1$.

    Consequently, the tower property, the preceding measurability, and the
    conditional Markov property give
    \begin{align*}
        \E\left[
            \1\{\tau>i\}
            f_k(\widetilde Y_{i+m_\land-1})
            \,\middle|\,
            \mathcal F_{t_k}
        \right]
        &=
        \E\left[
            \E\left[
                \1\{\tau>i\}
                f_k(\widetilde Y_{i+m_\land-1})
                \,\middle|\,
                \mathcal H_{i-1}
            \right]
            \,\middle|\,
            \mathcal F_{t_k}
        \right]\\
        &=
        \E\left[
            \1\{\tau>i\}
            \E\left[
                f_k(\widetilde Y_{i+m_\land-1})
                \,\middle|\,
                \mathcal H_{i-1}
            \right]
            \,\middle|\,
            \mathcal F_{t_k}
        \right]\\
        &=
        \E\left[
            \1\{\tau>i\}
            (P_{\pi_k}^{m_\land}f_k)(\widetilde Y_{i-1})
            \,\middle|\,
            \mathcal F_{t_k}
        \right]\\
        &\geq
        \frac{p_\land}{|\cS|}
        \bP\left(\tau>i\mid\mathcal F_{t_k}\right)
        \sum_{s\in\cS}f_k(s)
        \geq
        \frac{p_\land}{|\cS|}
        \bP\left(\tau>i\mid\mathcal F_{t_k}\right)a_k.
    \end{align*}
    The last inequality follows from $f_k\geq0$ and
    $\nu_k\in\Delta(\cS)$.

    Summing the preceding inequality over $i\geq1$ gives
    \begin{align*}
        \E\left[
            (\tau-1)a_k
            \,\middle|\,
            \mathcal F_{t_k}
        \right]
        =
        a_k\sum_{i\geq1}
        \bP\left(\tau>i\mid\mathcal F_{t_k}\right)\leq
        \frac{|\cS|}{p_\land}
        \E\left[
            \sum_{i=1}^{\tau-1}
            f_k(\widetilde Y_{i+m_\land-1})
            \,\middle|\,
            \mathcal F_{t_k}
        \right].
    \end{align*}

    For each realization of $\tau$, let
    \begin{align*}
        b_\tau:=\min\{m_\land-1,\tau-1\}.
    \end{align*}
    The shifted sum is indexed by
    $\{m_\land,\ldots,\tau+m_\land-2\}$, whereas the realized sum is
    indexed by $\{1,\ldots,\tau-1\}$. On their common indices,
    $\widetilde Y_j=Y_j$. After canceling the common terms, we obtain
    \begin{align*}
        \sum_{i=1}^{\tau-1}
        f_k(\widetilde Y_{i+m_\land-1})
        -
        \sum_{j=1}^{\tau-1}f_k(Y_j)
        =
        \sum_{\ell=0}^{b_\tau-1}
        \left[
            f_k\left(
                \widetilde Y_{\max\{m_\land,\tau\}+\ell}
            \right)
            -
            f_k(Y_{\ell+1})
        \right]\leq
        b_\tau\operatorname{span}(f_k).
    \end{align*}
    Hence
    \begin{align*}
        \E\left[
            (\tau-1)a_k
            \,\middle|\,
            \mathcal F_{t_k}
        \right]
        &\leq
        \frac{|\cS|}{p_\land}
        \E\left[
            \sum_{j=1}^{\tau-1}f_k(Y_j)
            +
            \min\{m_\land-1,\tau-1\}
            \operatorname{span}(f_k)
            \,\middle|\,
            \mathcal F_{t_k}
        \right].
    \end{align*}

    Since $a_k$ is $\mathcal F_{t_k}$-measurable and
    $\tau a_k=(\tau-1)a_k+a_k$, it follows that
    \begin{align*}
        \E\left[
            \tau a_k
            \,\middle|\,
            \mathcal F_{t_k}
        \right]
        &\leq
        a_k
        +
        \frac{|\cS|}{p_\land}
        \E\left[
            \sum_{j=1}^{\tau-1}f_k(Y_j)
            +
            \min\{m_\land-1,\tau-1\}
            \operatorname{span}(f_k)
            \,\middle|\,
            \mathcal F_{t_k}
        \right].
    \end{align*}
    Taking expectations and applying the tower property yields
    \begin{align*}
        \E[\tau a_k]
        &\leq
        \E[a_k]
        +
        \frac{|\cS|}{p_\land}
        \E\left[
            \sum_{j=1}^{\tau-1}f_k(Y_j)
            +
            \min\{m_\land-1,\tau-1\}
            \operatorname{span}(f_k)
        \right].
    \end{align*}
\end{proof}

\begin{repthm}{thm:relaxed-robust-regret}
    Suppose the standing assumptions of this section hold, let $T\geq2$, take
    $\alpha=T^{-1}$, and use the policywise optimistic rule
    $\pi_k\in\arg\max_{\pi\in\Pi_{\det}}g^\pi_k$ with
    $h_k:=h^{\pi_k}_k$ when $\cC_k\neq\varnothing$. Otherwise, use the fallback from Section~6. Then
    \begin{align*}
        \E[\operatorname{Reg}(T)]
        \leq
        \frac{2L_{\delta,\land}|\cS|}{p_\land}
        \left(
            \E[\Sigma_\beta(T)]
            +
            \left(
                m_\land-1+\frac{p_\land}{|\cS|}
            \right)K_{\max}(T)
        \right)
        +1.
    \end{align*}
    In particular,
    \begin{align*}
        \E[\operatorname{Reg}(T)]
        =
        \widetilde{\mathcal O}\!\left(
            \frac{L_{\delta,\land}|\cS|^2}{p_\land}
            \left[
                \sqrt{|\cA|T}
                +
                \left(
                    m_\land-1+\frac{p_\land}{|\cS|}
                \right)|\cA|
            \right]
        \right).
    \end{align*}
\end{repthm}
\begin{proof}
    Let
    $\cE_T:=\{P\in\cC_k\text{ for all }k\leq K(T)\}$.
    Lemma~\ref{lem:kernel-concentration} gives
    $\bP(\cE_T^c)\leq\alpha$.

    On $\cE_T$, policywise optimism gives
    $g_k\geq g^*_\rob(P)$. For each $\pi\in\Pi_{\det}$, fix a worst-case kernel $M^\pi\in\cU^P$ attaining $g_{\rob}^{\pi}(P)$ and its unique stationary law $\nu^\pi$ (Proposition~\ref{prop:relaxed-minorization}), and set $M_k=M^{\pi_k}$ and $\nu_k=\nu^{\pi_k}$ whenever episode $k$ starts. Proposition~\ref{prop:relaxed-minorization} guarantees
    that the selected kernel has a unique stationary distribution.
    Lemma~\ref{lem:robust-policy-operator-comparison} and
    Corollary~\ref{cor:relaxed-lipschitz} therefore give
    \begin{align*}
        \operatorname{Reg}(T)
        \leq
        2L_{\delta,\land}
        \sum_{k=1}^{K(T)}
        \bar\tau_k(T)
        \sum_{s\in\cS}
        \nu_k(s)
        \min\{1,\beta'_k(s,\pi_k(s))\}.
    \end{align*}
    Since all robust gains lie in $[0,1]$,
    $\operatorname{Reg}(T)\leq T$. The displayed right-hand side is
    nonnegative, so removing the good-event indicator contributes at most
    $T\bP(\cE_T^c)\leq T\alpha=1$.

    The realized trajectory is governed by the nominal kernel $P$, and
    during episode $k$ the executed action is $A_t=\pi_k(S_t)$. Apply
    Lemma~\ref{lem:relaxed-stationary-to-trajectory} conditionally in each
    realized episode with
    $f_k(s):=\min\{1,\beta'_k(s,\pi_k(s))\}$.
    Then $f_k(S_t)\leq\beta'_k(S_t,A_t)$,
    $\sum_s\nu_k(s)f_k(s)\leq1$, and
    $\operatorname{span}(f_k)\leq1$. Multiply the conditional bound for each $k$ by
$\bP(K(T)\geq k)$ and sum over $k\leq K_{\max}(T)$,
omitting zero-probability indices. This yields
    \begin{align*}
        \E\left[
            \sum_{k=1}^{K(T)}
            \bar\tau_k(T)
            \sum_{s\in\cS}\nu_k(s)f_k(s)
        \right]
        \leq
        \frac{|\cS|}{p_\land}
        \left(
            \E[\Sigma_\beta(T)]
            +
            \left(
                m_\land-1+\frac{p_\land}{|\cS|}
            \right)K_{\max}(T)
        \right).
    \end{align*}
    The term $p_\land/|\cS|$ accounts for the first visit in each episode.
    Applying the $m_\land$-step comparison to the remaining visits leaves
    at most $m_\land-1$ terms beyond the episode boundary.

    Combining the preceding bounds proves the first claim.
{
To absorb the failure contribution uniformly, including when $L_{\delta,\land}=0$, let $\Delta_r:=\max_{s,a}r(s,a)-\min_{s,a}r(s,a)$. For $|\cS|\geq2$,
\[
\Delta_r\leq2\max_{\pi\in\Pi_{\det}}\operatorname{span}(r_\pi)
\leq4L_{\delta,\land}.
\]
If the reward extrema occur at different states, select both actions in a deterministic policy. If they occur at the same state, compare each to any reward at a second state and add the two differences. The last inequality uses $m_\land/p_\rob\geq1$ in the definition of $L_{\delta,\land}$. Every robust gain lies between the smallest and largest rewards, so the failure contribution is at most $T\Delta_r\alpha=\Delta_r\leq4L_{\delta,\land}$ rather than merely one. The asymptotic claim now follows uniformly from Propositions~\ref{prop:beta-sum} and~\ref{Kmax}.
}
\end{proof}

We now construct a pair of hard MDPs for the regret lower bound. Fix an even integer $m_\land\geq2$, $\mathfrak p_\land\in(0,1/8]$,
and $\epsilon>2$, and let
$0<\delta\leq\mathfrak p_\land^2/\epsilon$. Recall from
Theorem~\ref{robust-m-span} that
$c_{\delta,\epsilon}
=\sqrt{\epsilon\delta}-\sqrt{\delta/2}$.
Set $\mathfrak m:=(m_\land-2)/2$ and define
\begin{align*}
    \cS
    &:=
    \{0,+,-\}\cup\mathcal C^+\cup\mathcal C^-,
    \qquad
    \mathcal C^\pm
    :=
    \{c^\pm_1,\ldots,c^\pm_{\mathfrak m}\}.
\end{align*}
Thus $|\cS|=3+2\mathfrak m=m_\land+1$, with
$\mathcal C^+=\mathcal C^-=\varnothing$ when $\mathfrak m=0$.
Both actions $a_1$ and $a_2$ are available at every state. At each
$s\neq0$, the two actions have identical rewards and transition rows,
so we suppress the action from the notation.

The reward function, common to both instances, is
\begin{align*}
    r(0,a_1)=r(0,a_2)&=\frac12,\\
    r(+)=1,\qquad r(-)&=0,\\
    r(c^+_k)=1,\qquad r(c^-_k)&=0,\quad k\in\{1,\ldots,\mathfrak m\}.
\end{align*}
For $s\in\cS$, let $e_s\in\Delta(\cS)$ denote the Dirac measure at $s$,
and fix $\rho\in(0,\mathfrak p_\land]$. Define
\begin{align*}
    q^+
    &:=
    (1-4\mathfrak p_\land)e_0
    +(2\mathfrak p_\land+\rho)e_+
    +(2\mathfrak p_\land-\rho)e_-,\\
    q^-
    &:=
    (1-4\mathfrak p_\land)e_0
    +(2\mathfrak p_\land-\rho)e_+
    +(2\mathfrak p_\land+\rho)e_-,\\
    z^+
    &:=
    \begin{cases}
        \mathfrak p_\land e_{c^+_1}
        +(1-\mathfrak p_\land)e_+,
        & \mathfrak m\geq1,\\
        \mathfrak p_\land e_0
        +(1-\mathfrak p_\land)e_+,
        & \mathfrak m=0,
    \end{cases}\\
    z^-
    &:=
    \begin{cases}
        \mathfrak p_\land e_{c^-_1}
        +(1-\mathfrak p_\land)e_-,
        & \mathfrak m\geq1,\\
        \mathfrak p_\land e_0
        +(1-\mathfrak p_\land)e_-,
        & \mathfrak m=0.
    \end{cases}
\end{align*}
Every positive coordinate in these rows is at least
$\mathfrak p_\land$: indeed,
$2\mathfrak p_\land-\rho\geq\mathfrak p_\land$,
$1-4\mathfrak p_\land\geq1/2\geq\mathfrak p_\land$, and
$1-\mathfrak p_\land\geq\mathfrak p_\land$. Since $z^+$ and $z^-$
each contain a coordinate equal to $\mathfrak p_\land$, the minimum
positive transition probability is exactly $\mathfrak p_\land$.

Let $M_+$ and $M_-$ have kernels $P_+$ and $P_-$, respectively. The two kernels are identical at every state other than $0$. Specifically,
for every $\xi\in\{+,-\}$,
\begin{align*}
    P_\xi(\cdot\mid+)=z^+,
    \qquad
    P_\xi(\cdot\mid-)=z^-.
\end{align*}
When $\mathfrak m\geq1$, complete the deterministic chains by setting
\begin{align*}
    P_\xi(\cdot\mid c^\pm_k)
    &=e_{c^\pm_{k+1}},
    \qquad k\in\{1,\ldots,\mathfrak m-1\},\\
    P_\xi(\cdot\mid c^\pm_{\mathfrak m})
    &=e_0,
\end{align*}
where the first relation is void when $\mathfrak m=1$. At the decision
state $0$, the instances interchange the rows assigned to the two
actions:
\begin{align*}
    P_+(\cdot\mid0,a_1)&=q^+,
    &P_+(\cdot\mid0,a_2)&=q^-,\\
    P_-(\cdot\mid0,a_1)&=q^-,
    &P_-(\cdot\mid0,a_2)&=q^+.
\end{align*}

Finally, define
\begin{align*}
    \underline\gamma_\delta
    &:=
    \mathfrak p_\land-\sqrt{\delta/2},
    \qquad
    \overline\gamma_\delta
    :=
    \mathfrak p_\land+\sqrt{\delta/2}.
\end{align*}
The radius condition gives
$\sqrt{\delta/2}\leq\mathfrak p_\land/\sqrt{2\epsilon}
<\mathfrak p_\land/2$. Hence
$\underline\gamma_\delta>\mathfrak p_\land/2$ and, in particular,
$\underline\gamma_\delta\geq c_{\delta,\epsilon}>0$.

Thus, the two instances differ only in which action at state $0$
slightly favors the high-reward branch. When $\rho$ is small, they are
statistically difficult to distinguish, while choosing the wrong action
creates a robust gain gap governed by the local condition number.
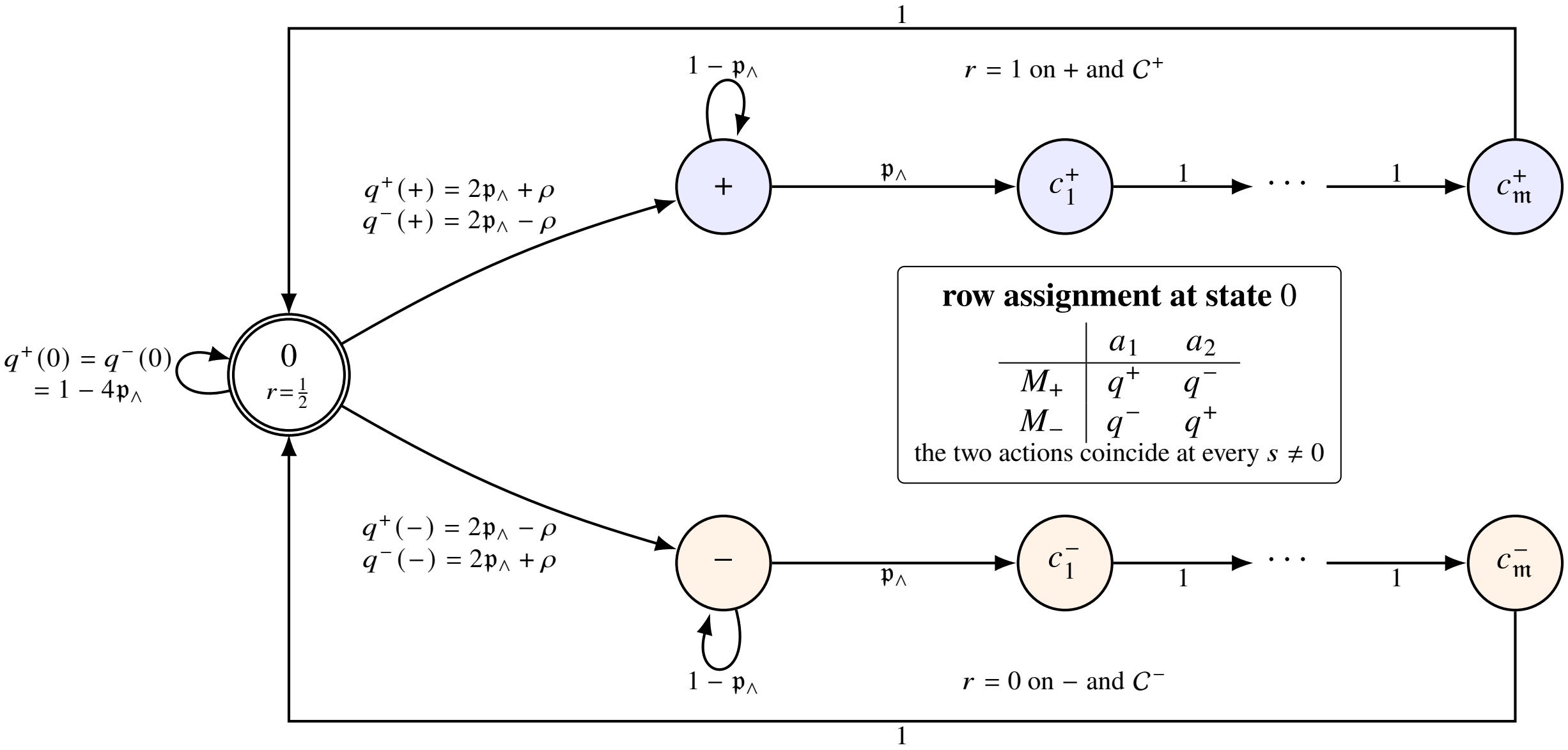
\begin{figure*}[t]
\centering
\resizebox{0.98\linewidth}{!}{\begin{tikzpicture}[
    x=1.65cm,
    y=1cm,
    >=Latex,
    state/.style={
        circle,
        draw,
        thick,
        minimum size=10mm,
        inner sep=1pt,
        font=\small
    },
    decision/.style={state, double, double distance=.7pt},
    high/.style={state, fill=blue!8},
    low/.style={state, fill=orange!10},
    trans/.style={->, thick},
    prob/.style={
        inner sep=1.2pt,
        font=\scriptsize,
        align=center
    },
    branchlabel/.style={font=\scriptsize, align=center},
    swapbox/.style={
        draw,
        rounded corners=2pt,
        inner sep=5pt,
        font=\small,
        align=center
    }
]
    \node[decision] (zero) at (0,0)
        {$\begin{array}{c}
            0\\[-2pt]
            \scriptstyle r=\frac12
        \end{array}$};

    \node[high] (plus) at (2.8,2.0) {$+$};
    \node[high] (cpone) at (5.0,2.0) {$c_1^+$};
    \node (pdots) at (6.45,2.0) {$\cdots$};
    \node[high] (cpm) at (7.9,2.0) {$c_{\mathfrak m}^+$};

    \node[low] (minus) at (2.8,-2.0) {$-$};
    \node[low] (cmone) at (5.0,-2.0) {$c_1^-$};
    \node (mdots) at (6.45,-2.0) {$\cdots$};
    \node[low] (cmm) at (7.9,-2.0) {$c_{\mathfrak m}^-$};

    \node[branchlabel, above=5mm of cpone]
        {$r=1$ on $+$ and $\mathcal C^+$};
    \node[branchlabel, below=5mm of cmone]
        {$r=0$ on $-$ and $\mathcal C^-$};

    \draw[trans] (zero) to[bend left=7] (plus);
    \node[prob] at (1.1,1.8)
        {$q^+(+)=2\mathfrak p_\land+\rho$\\
         $q^-(+)=2\mathfrak p_\land-\rho$};

    \draw[trans] (zero) to[bend right=7] (minus);
    \node[prob] at (1.1,-1.8)
        {$q^+(-)=2\mathfrak p_\land-\rho$\\
         $q^-(-)=2\mathfrak p_\land+\rho$};

    \draw[trans]
        (zero) edge[loop left, looseness=6]
        node[prob, left]
        {$q^+(0)=q^-(0)$\\
         $=1-4\mathfrak p_\land$}
        (zero);

    \draw[trans]
        (plus) edge[loop above]
        node[prob, above] {$1-\mathfrak p_\land$}
        (plus);

    \draw[trans]
        (plus) --
        node[prob, above] {$\mathfrak p_\land$}
        (cpone);

    \draw[trans]
        (cpone) --
        node[prob, above] {$1$}
        (pdots);

    \draw[trans]
        (pdots) --
        node[prob, above] {$1$}
        (cpm);

    \draw[trans]
        (minus) edge[loop below]
        node[prob, below] {$1-\mathfrak p_\land$}
        (minus);

    \draw[trans]
        (minus) --
        node[prob, below] {$\mathfrak p_\land$}
        (cmone);

    \draw[trans]
        (cmone) --
        node[prob, below] {$1$}
        (mdots);

    \draw[trans]
        (mdots) --
        node[prob, below] {$1$}
        (cmm);

    \coordinate (top-left) at ($(zero.north)+(0,3.05)$);
    \coordinate (top-right) at (cpm.north |- top-left);
    \draw[trans]
        (cpm.north) -- (top-right)
        -- node[prob, above] {$1$} (top-left)
        -- (zero.north);

    \coordinate (bottom-left) at ($(zero.south)-(0,3.05)$);
    \coordinate (bottom-right) at (cmm.south |- bottom-left);
    \draw[trans]
        (cmm.south) -- (bottom-right)
        -- node[prob, below] {$1$} (bottom-left)
        -- (zero.south);

    \node[swapbox] at (5.35,0) {
        \textbf{row assignment at state $0$}\\[2pt]
        \begin{tabular}{c|cc}
              & $a_1$ & $a_2$ \\ \hline
            $M_+$ & $q^+$ & $q^-$ \\
            $M_-$ & $q^-$ & $q^+$
        \end{tabular}\\[-1pt]
        {\scriptsize the two actions coincide at every $s\neq0$}
    };
\end{tikzpicture}}

\caption{The hard pair $M_+$ and $M_-$, shown for
$\mathfrak m\geq2$. The two instances have the same rewards and are
identical outside state $0$; they differ only in which action at $0$
uses $q^+$ or $q^-$. When $\mathfrak m=1$, identify
$c_1^\pm=c_{\mathfrak m}^\pm$ and omit the ellipses. When
$\mathfrak m=0$ (equivalently, $m_\land=2$), remove the chains and
replace each transition from $+$ or $-$ into its chain by a direct
transition to $0$ with probability $\mathfrak p_\land$.}
\label{fig:hard-mdp-pair}
\end{figure*}
\begin{lemma}
\label{lem:relaxed-support-construct}
    The minimum positive transition probability in $M_+$ and $M_-$ is
    $\mathfrak p_\land$, which is at least $\sqrt{\epsilon\delta}$. Moreover,
    for either $P=P_+$ or $P=P_-$, every $\pi\in\Pi_{\det}$, and all
    $s,s'\in\cS$,
    \begin{align*}
        P_\pi^{m_\land}(s,s')
        \geq
        \mathfrak p_\land^{\min\{3,m_\land\}}
        (1-\mathfrak p_\land)^{\max\{0,(m_\land-4)/2\}}.
    \end{align*}
    Consequently, Assumption~\ref{ass:2} holds with
    \begin{align*}
        p_\land^{\mathrm{hard}}
        &:=
        (m_\land+1)
        \mathfrak p_\land^{\min\{3,m_\land\}}
        (1-\mathfrak p_\land)^{\max\{0,(m_\land-4)/2\}}
        \in(0,1].
    \end{align*}
\end{lemma}

\begin{proof}
    Since $\rho\leq\mathfrak p_\land\leq1/8$,
    \[
        \min_{\substack{\xi\in\{+,-\},\,s,s',a:\\
        P_\xi(s'\mid s,a)>0}}
        P_\xi(s'\mid s,a)
        =
        \min\bigl\{
            \mathfrak p_\land,
            1-\mathfrak p_\land,
            1-4\mathfrak p_\land,
            2\mathfrak p_\land-\rho,
            2\mathfrak p_\land+\rho,
            1
        \bigr\}
        =\mathfrak p_\land.
    \]
    Moreover,
    $\delta\leq\mathfrak p_\land^2/\epsilon$ implies
    $\sqrt{\epsilon\delta}\leq\mathfrak p_\land$.

    For either kernel and every $\pi\in\Pi_{\det}$,
    \[
        P_\pi(b\mid0)\geq\mathfrak p_\land
        \quad\text{for }b\in\{+,-\},
        \qquad
        \sum_{b\in\{+,-\}}P_\pi(b\mid0)
        =4\mathfrak p_\land.
    \]

    If $m_\land=2$, then $\cS=\{0,+,-\}$, and every ordered pair
    $(s,s')$ admits an exact two-step path whose transition
    probabilities are at least $\mathfrak p_\land$. Hence
    \[
        P_\pi^2(s,s')\geq\mathfrak p_\land^2.
    \]

    Suppose now that $m_\land=2\mathfrak m+2\geq4$. For
    $b,b'\in\{+,-\}$ and $1\leq j\leq\mathfrak m$, padding at $b$
    and then routing through $0$ gives
    \[
        P_\pi^{m_\land}(b,s')
        \geq
        \begin{cases}
            \mathfrak p_\land
            (1-\mathfrak p_\land)^{\mathfrak m+1},
            &s'=0,\\[2pt]
            \mathfrak p_\land^2
            (1-\mathfrak p_\land)^{\mathfrak m},
            &s'=b',\\[2pt]
            \mathfrak p_\land^3
            (1-\mathfrak p_\land)^{\mathfrak m-j},
            &s'=c_j^{b'},
        \end{cases}
        \geq
        \mathfrak p_\land^3
        (1-\mathfrak p_\land)^{\mathfrak m-1}.
    \]

    Starting from $0$ or $c_i^b$, first follow the deterministic
    chain to $0$ and, when needed, make one complete excursion
    through either branch. Exact-$m_\land$ paths give
    \[
    \begin{aligned}
        P_\pi^{m_\land}(0,0)
        &\geq
        \mathfrak p_\land^2
        (1-\mathfrak p_\land)^{\mathfrak m}
        \geq
        \mathfrak p_\land^3
        (1-\mathfrak p_\land)^{\mathfrak m-1},\\
        P_\pi^{m_\land}(0,b')
        &\geq
        \mathfrak p_\land^3
        (1-\mathfrak p_\land)^{\mathfrak m-1},
    \end{aligned}
    \]
    and, for $1\leq i\leq\mathfrak m$,
    \[
        P_\pi^{m_\land}(c_i^b,0)
        \geq
        \mathfrak p_\land^2
        (1-\mathfrak p_\land)^{i-1}
        \geq
        \mathfrak p_\land^3
        (1-\mathfrak p_\land)^{\mathfrak m-1},
    \]
    while
    \[
        P_\pi^{m_\land}(c_i^b,b')
        \geq
        \begin{cases}
            \mathfrak p_\land
            (1-\mathfrak p_\land)^{\mathfrak m+1},
            &i=1,\\[2pt]
            \mathfrak p_\land^3
            (1-\mathfrak p_\land)^{i-2},
            &2\leq i\leq\mathfrak m,
        \end{cases}
        \geq
        \mathfrak p_\land^3
        (1-\mathfrak p_\land)^{\mathfrak m-1}.
    \]

    It remains to consider a target $c_j^{b'}$. The direct paths give
    \[
    \begin{aligned}
        P_\pi^{m_\land}(0,c_j^{b'})
        &\geq
        \mathfrak p_\land^2
        (1-\mathfrak p_\land)^{2\mathfrak m+1-j},\\
        P_\pi^{m_\land}(c_i^b,c_j^{b'})
        &\geq
        \mathfrak p_\land^2
        (1-\mathfrak p_\land)^{\mathfrak m+i-j}.
    \end{aligned}
    \]
    Since $(1-\mathfrak p_\land)^2\geq\mathfrak p_\land$, these
    bounds suffice when $j=\mathfrak m$ in the first line or
    $j\geq i-1$ in the second.

    If $1\leq j\leq\mathfrak m-1$, summing over the two possible
    excursion branches and the $\mathfrak m-j$ ways to split the
    remaining self-loops between the two branch visits gives
    \[
        P_\pi^{m_\land}(0,c_j^{b'})
        \geq
        \max\left\{
            \mathfrak p_\land^2
            (1-\mathfrak p_\land)^{2\mathfrak m+1-j},
            4(\mathfrak m-j)\mathfrak p_\land^4
            (1-\mathfrak p_\land)^{\mathfrak m-j-1}
        \right\}.
    \]
    Therefore,
    \[
        \frac{P_\pi^{m_\land}(0,c_j^{b'})}
        {\mathfrak p_\land^3
        (1-\mathfrak p_\land)^{\mathfrak m-1}}
        \geq
        \begin{cases}
            4(\mathfrak m-j)\mathfrak p_\land,
            &4(\mathfrak m-j)\mathfrak p_\land\geq1,\\[3pt]
            \displaystyle
            \frac{(1-\mathfrak p_\land)^{\mathfrak m-j+2}}
            {\mathfrak p_\land},
            &4(\mathfrak m-j)\mathfrak p_\land<1.
        \end{cases}
    \]
    The first quantity is at least $1$. In the second case,
    Bernoulli's inequality gives
    \[
        (1-\mathfrak p_\land)^{\mathfrak m-j+2}
        \geq
        1-(\mathfrak m-j+2)\mathfrak p_\land
        >\frac12
        \geq\mathfrak p_\land.
    \]

    Finally, if $1\leq j\leq i-2$, the corresponding direct and
    one-excursion paths give
    \[
        P_\pi^{m_\land}(c_i^b,c_j^{b'})
        \geq
        \max\left\{
            \mathfrak p_\land^2
            (1-\mathfrak p_\land)^{\mathfrak m+i-j},
            4(i-j-1)\mathfrak p_\land^4
            (1-\mathfrak p_\land)^{i-j-2}
        \right\}.
    \]
    Hence
    \[
        \frac{P_\pi^{m_\land}(c_i^b,c_j^{b'})}
        {\mathfrak p_\land^3
        (1-\mathfrak p_\land)^{\mathfrak m-1}}
        \geq
        \begin{cases}
            4(i-j-1)\mathfrak p_\land,
            &4(i-j-1)\mathfrak p_\land\geq1,\\[3pt]
            \displaystyle
            \frac{(1-\mathfrak p_\land)^{i-j+1}}
            {\mathfrak p_\land},
            &4(i-j-1)\mathfrak p_\land<1.
        \end{cases}
    \]
    Again, the first quantity is at least $1$, while in the second case
    \[
        (1-\mathfrak p_\land)^{i-j+1}
        \geq
        1-(i-j+1)\mathfrak p_\land
        >\frac12
        \geq\mathfrak p_\land.
    \]

    Combining the cases,
    \[
        P_\pi^{m_\land}(s,s')
        \geq
        \mathfrak p_\land^{\min\{3,m_\land\}}
        (1-\mathfrak p_\land)^{\max\{0,(m_\land-4)/2\}}
        =
        \frac{p_\land^{\mathrm{hard}}}{|\cS|}
        \qquad
        \forall s,s'\in\cS.
    \]
    Finally, for every fixed $s$,
    \[
        p_\land^{\mathrm{hard}}
        =
        \sum_{s'\in\cS}
        \frac{p_\land^{\mathrm{hard}}}{|\cS|}
        \leq
        \sum_{s'\in\cS}P_\pi^{m_\land}(s,s')
        =1.
    \]
\end{proof}

\begin{lemma}
\label{bias-sim}
    Let $\pi^\circ_+,\pi^\circ_-\in\Pi_{\det}$ satisfy
    $\pi^\circ_+(0)=a_1$ and $\pi^\circ_-(0)=a_2$. Their actions at every
    $s\neq0$ may be chosen arbitrarily. Then
    $\cL^\rob_{P_+,\pi^\circ_+}$ and
    $\cL^\rob_{P_-,\pi^\circ_-}$ are identical operators. Consequently,
    under the same normalization, they have the same robust gain-bias pair
    $(g,h)$.
\end{lemma}
\begin{proof}
    At state $0$, the selected nominal rows coincide because
    $P_+(\cdot\mid0,a_1)=q^+=P_-(\cdot\mid0,a_2)$, and the selected rewards
    are both $1/2$. At every $s\neq0$, the two actions have identical rewards
    and transition rows in both instances. Thus, at each state, the two
    policies select the same reward and the same nominal transition row.

    Since the uncertainty sets are state-action rectangular and have the
    common radius $\delta$, the statewise KL balls entering the two policy
    operators also coincide. The operators are therefore identical.
    The uniqueness of the gain and of the bias modulo additive constants,
    established in Theorem~\ref{robust-m-span}, then gives the same pair
    $(g,h)$ under a common normalization.
\end{proof}

\begin{lemma}
\label{lem:constructed-bias}
    Let $(g,h)$ denote the common gain-bias pair of
    $\cL^\rob_{P_+,\pi^\circ_+}$ and
    $\cL^\rob_{P_-,\pi^\circ_-}$. Then
    \begin{align*}
        h(+)\geq h(0)\geq h(-)
        \qquad\text{and}\qquad
        h(+)-h(-)\geq\frac{1}{\overline\gamma_\delta}+\mathfrak m.
    \end{align*}
\end{lemma}
    \begin{proof}
    If $\mathfrak m=0$, interpret $c_1^+$ and $c_1^-$ as state $0$.
    Let $x_+^*:=q_+^*(c_1^+)$ and $y_-^*:=q_-^*(c_1^-)$ denote the
    exit probabilities under adversarial optimizers for $z^+$ and
    $z^-$, respectively. Pinsker's inequality gives
    \[
        \left|x_+^*-\mathfrak p_\land\right|
        \leq
        \operatorname{TV}(q_+^*,z^+)
        \leq
        \sqrt{\frac{1}{2}D_{\mathrm{KL}}(q_+^*\|z^+)}
        \leq\sqrt{\frac{\delta}{2}},
    \]
    and similarly,
    \[
        \left|y_-^*-\mathfrak p_\land\right|
        \leq\sqrt{\frac{\delta}{2}}.
    \]
    Hence,
    $0<\underline\gamma_\delta\leq x_+^*,y_-^*
    \leq\overline\gamma_\delta$.

    Since all rewards lie in $[0,1]$, the gain satisfies $0\leq g\leq1$.
    The Bellman equations at $+$ and $-$ give
    \begin{align*}
        h(+)+g
        &=1+(1-x_+^*)h(+)+x_+^*h(c_1^+),\\
        h(-)+g
        &=(1-y_-^*)h(-)+y_-^*h(c_1^-).
    \end{align*}
    Therefore,
    \begin{align*}
        h(+)-h(c_1^+)
        &=\frac{1-g}{x_+^*}
        \geq\frac{1-g}{\overline\gamma_\delta},
        \qquad
        h(c_1^-)-h(-)
        =\frac{g}{y_-^*}\geq0.
    \end{align*}

    For any feasible exit probability $y$, the adversarial objective at
    state $-$ is
    $(1-y)h(-)+yh(c_1^-)
    =h(-)+y\bigl(h(c_1^-)-h(-)\bigr)$.
    It is therefore nondecreasing in $y$. We may consequently take
    $q_-^*$ to have the smallest feasible exit probability. Since the
    nominal row $z^-$ is feasible and has exit probability
    $\mathfrak p_\land$, we have $y_-^*\leq\mathfrak p_\land$, and hence
    \[
        h(c_1^-)-h(-)
        =\frac{g}{y_-^*}
        \geq\frac{g}{\mathfrak p_\land}.
    \]

    Along the deterministic chains, finite KL divergence forces every
    feasible adversarial transition to coincide with the corresponding
    nominal transition. Telescoping the Bellman equations along these
    chains yields
    \begin{align*}
        h(c_1^+)-h(0)&=\mathfrak m(1-g),\\
        h(0)-h(c_1^-)&=\mathfrak m g.
    \end{align*}
    All four successive gaps from $+$ to $-$ are nonnegative, proving
    $h(+)\geq h(0)\geq h(-)$. Adding these gaps and using
    $\mathfrak p_\land\leq\overline\gamma_\delta$ gives
    \begin{align*}
        h(+)-h(-)
        &\geq
        \mathfrak m+\frac{1-g}{\overline\gamma_\delta}
        +\frac{g}{\mathfrak p_\land}\\
        &\geq
        \mathfrak m+\frac{1}{\overline\gamma_\delta}.
    \end{align*}
\end{proof}

\begin{lemma}
\label{lem:stationary-mass}
    Fix $\xi\in\{+,-\}$, and let $\underline{\pi}_\xi$ denote the policy
    satisfying $\underline{\pi}_+(0)=a_2$ and
    $\underline{\pi}_-(0)=a_1$, with both policies agreeing at every state
    $s\neq0$. Thus,
    \[
        P_\xi(\cdot\mid0,\underline{\pi}_\xi(0))=q^-.
    \]
    Let $\widetilde Q$ be any policy-induced adversarial kernel satisfying
    \[
        D_{\KL}\!\left(
            \widetilde Q(\cdot\mid s)
            \middle\|
            P_\xi(\cdot\mid s,\underline{\pi}_\xi(s))
        \right)
        \leq\delta,
        \qquad s\in\mathcal S.
    \] Then the induced
    chain has a unique stationary distribution $\widetilde\nu$, and
    \begin{align*}
        \widetilde{\nu}(0)
        \geq
        \left[
            1
            +\frac{4\mathfrak{p}_\land+\sqrt{\delta/2}}
            {\mathfrak{p}_\land-\sqrt{\delta/2}}
            +\mathfrak{m}\bigl(4\mathfrak{p}_\land+\sqrt{\delta/2}\bigr)
        \right]^{-1}.
    \end{align*}
\end{lemma}
\begin{proof}
    Uniform ergodicity and uniqueness of the stationary distribution follow
    from Proposition~\ref{prop:relaxed-minorization}. If $\mathfrak m=0$,
    interpret $c_1^+$ and $c_1^-$ as state $0$.

    Let $b_\pm:=\widetilde Q(c_1^\pm\mid\pm)$ denote the probabilities of
    leaving the two branch states, let
    $\alpha_\pm:=\widetilde Q(\pm\mid0)$, and let
    $\beta:=\alpha_++\alpha_-$. Pinsker's inequality, applied to the
    corresponding singleton events at $+$ and $-$, gives
    \begin{align*}
        \left|b_+-\mathfrak p_\land\right|
        =
        \left|\widetilde Q(c_1^+\mid+)-z^+(c_1^+)\right|
        \leq
        \operatorname{TV}\!\left(\widetilde Q(\cdot\mid+),z^+\right)
        \leq
        \sqrt{\frac12
        D_{\KL}\!\left(\widetilde Q(\cdot\mid+)\middle\|z^+\right)}
        \leq\sqrt{\frac{\delta}{2}},
    \end{align*}
    and, similarly,
    \begin{align*}
        \left|b_--\mathfrak p_\land\right|
        =
        \left|\widetilde Q(c_1^-\mid-)-z^-(c_1^-)\right|
        \leq
        \operatorname{TV}\!\left(\widetilde Q(\cdot\mid-),z^-\right)
        \leq
        \sqrt{\frac12
        D_{\KL}\!\left(\widetilde Q(\cdot\mid-)\middle\|z^-\right)}
        \leq\sqrt{\frac{\delta}{2}}.
    \end{align*}
    Therefore,
    \[
        b_+,b_-
        \geq
        \mathfrak p_\land-\sqrt{\delta/2}
        =\underline\gamma_\delta>0.
    \]

    Similarly, the nominal row at state $0$ assigns probability
    $4\mathfrak{p}_\land$ to $\{+,-\}$, so Pinsker's inequality applied to
    this event gives
    \begin{align*}
        \beta\leq4\mathfrak{p}_\land+\sqrt{\delta/2}.
    \end{align*}

    The stationary flow from state $0$ into each branch must equal the flow
    leaving that branch. Hence
    $\widetilde\nu(\pm)b_\pm=\widetilde\nu(0)\alpha_\pm$. Once the chain
    leaves a branch state, the same flow passes through every state of the
    corresponding deterministic chain. Thus
    $\alpha_\pm/b_\pm$ accounts for the stationary mass at the branch state,
    relative to the mass at $0$, while $\mathfrak m\alpha_\pm$ accounts for
    the mass along its deterministic chain. Normalizing the stationary
    distribution therefore gives the exact identity
    \begin{align*}
        \widetilde\nu(0)
        &=
        \left[
            1+\frac{\alpha_+}{b_+}
            +\frac{\alpha_-}{b_-}
            +\mathfrak m\beta
        \right]^{-1} \\
        &\geq
        \left[
            1+\frac{\beta}{\underline\gamma_\delta}
            +\mathfrak m\beta
        \right]^{-1} \\
        &\geq
        \left[
            1
            +\frac{4\mathfrak{p}_\land+\sqrt{\delta/2}}
            {\mathfrak{p}_\land-\sqrt{\delta/2}}
            +\mathfrak m\bigl(4\mathfrak{p}_\land+\sqrt{\delta/2}\bigr)
        \right]^{-1}.
    \end{align*}
\end{proof}

\begin{lemma}
\label{row-gap}
    Let $h$ be the common robust bias function from
    Lemma~\ref{lem:constructed-bias}, and define
    \begin{align*}
        \omega_0
        :=
        \left[
            1
            +\frac{4\mathfrak{p}_\land+\sqrt{\delta/2}}
            {\mathfrak{p}_\land-\sqrt{\delta/2}}
            +\mathfrak m\bigl(4\mathfrak{p}_\land+\sqrt{\delta/2}\bigr)
        \right]^{-1}.
    \end{align*}
    For $\theta\in[-\rho,\rho]$, define
    \begin{align*}
        q^\theta
        :=
        (1-4\mathfrak{p}_\land)e_0
        +(2\mathfrak{p}_\land+\theta)e_+
        +(2\mathfrak{p}_\land-\theta)e_-,
    \end{align*}
    so that $q^\rho=q^+$ and $q^{-\rho}=q^-$. Let
    \begin{align*}
        \kappa_\rho(h)
        :=
        \inf_{\theta\in[-\rho,\rho]}
        \kappa_{\mathrm{loc}}(q^\theta,h,\delta).
    \end{align*}
    Define the four policies, all agreeing off state $0$, by
    \begin{align*}
        \pi^\circ_+(0)=a_1,\qquad
        \underline\pi_+(0)=a_2,\qquad
        \pi^\circ_-(0)=a_2,\qquad
        \underline\pi_-(0)=a_1.
    \end{align*}
    Thus $\pi^\circ_\xi$ and $\underline\pi_\xi$ induce $q^\rho$ and
    $q^{-\rho}$, respectively, under $P_\xi$. Then
    \begin{align*}
        g^{\pi_\xi^\circ}_{\rob}(P_\xi)
        -g^{\underline{\pi}_\xi}_{\rob}(P_\xi)
        \geq4\rho\omega_0\kappa_\rho(h).
    \end{align*}
\end{lemma}

\begin{proof}
    By symmetry, it suffices to consider $M_+$. Let
    $g:=g^{\pi_+^\circ}_{\rob}(P_+)$ and define
    \[
        g\mathbf 1+h=\cL^{\rob}_{P_+,\pi_+^\circ}h,
        \qquad
        \Delta_0:=\sigma_\delta(q^+,h)-\sigma_\delta(q^-,h).
    \]

    We first lower bound $\Delta_0$. By
    Lemma~\ref{lem:constructed-bias},
    $h(+)\geq h(0)\geq h(-)$ and, in fact, $h(+)>h(-)$. The rows $q^\theta$, $\theta\in[-\rho,\rho]$, all have the same support
    $\{0,+,-\}$. Indeed, the parameter restrictions
    $\rho\leq\mathfrak p_\land$ and $\mathfrak p_\land\leq1/8$ imply that
    $q^\theta(0)=1-4\mathfrak p_\land\geq1/2$ and
    $q^\theta(+),q^\theta(-)\geq\mathfrak p_\land>0$. Hence these rows lie in
    the relative interior of the fixed face supported on $\{0,+,-\}$.
    Moreover, finite divergence
    $D_{\KL}(p\|q^\theta)$ requires $p$ to be supported on the same face.
    Accordingly, $\kappa_{\mathrm{loc}}(q^\theta,h,\delta)$ is evaluated using
    only support-preserving perturbations within this face; in particular,
    the path $q^\theta$ varies in the direction $e_+-e_-$ and never assigns
    mass to states outside $\{0,+,-\}$.

    Because $h(+)>h(-)$, every unconstrained minimizer of
    $p^\top h$ over distributions supported on $\{0,+,-\}$ assigns zero
    probability to state $+$. Indeed, transferring any positive mass from $+$
    to $-$ would strictly decrease the objective. Applying the data-processing
    inequality to the binary partition $\{+\}$ and $\{0,-\}$, every such
    distribution $p$ satisfies
    \[
        D_{\KL}(p\|q^\theta)
        \geq
        D_{\KL}\!\left(
            (p(+),1-p(+))
            \,\middle\|\,
            (q^\theta(+),1-q^\theta(+))
        \right)
        =
        -\log\bigl(1-q^\theta(+)\bigr).
    \]
    Since $-\log(1-x)\geq x$ for $x\in[0,1)$,
    \[
        D_{\KL}(p\|q^\theta)
        \geq q^\theta(+)
        =2\mathfrak p_\land+\theta
        \geq2\mathfrak p_\land-\rho
        \geq\mathfrak p_\land
        >\delta,
    \]
    where we used $\rho\leq\mathfrak p_\land$. Thus no unconstrained minimizer
    is feasible. Since $q^\theta$ is strictly feasible, the constrained
    minimizer must lie on the boundary of the KL ball; hence the KL constraint
    is active.
    Since the nominal distribution $q^\theta$ is strictly feasible, a
    finite positive dual multiplier exists, and
    Lemma~\ref{lem:local-adversarial-sensitivity} applies on this face.

    Increasing $\theta$ transfers nominal probability from the lowest-bias
    state $-$ to the highest-bias state $+$. Correspondingly, the
    adversarial likelihood ratio is largest at $-$ and smallest at $+$.
    The local sensitivity formula therefore gives
    $\frac{d}{d\theta}\sigma_\delta(q^\theta,h)
    =2\kappa_{\mathrm{loc}}(q^\theta,h,\delta)$. Integrating along the
    segment from $q^-$ to $q^+$ yields
    \begin{align*}
        \Delta_0
        &=2\int_{-\rho}^{\rho}
        \kappa_{\mathrm{loc}}(q^\theta,h,\delta)\,d\theta
        \geq4\rho\kappa_\rho(h).
    \end{align*}

    For each state $s$, compactness of the rowwise KL ball ensures that
    there exists a distribution $q_s^*$ attaining
    \[
        \sigma_\delta\!\left(
            P_+(\cdot\mid s,\underline\pi_+(s)),h
        \right)
        =
        \min_{\substack{q\in\Delta(\cS):\\
        D_{\KL}(q\|P_+(\cdot\mid s,\underline\pi_+(s)))\leq\delta}}
        q^\top h.
    \]
    Because the uncertainty set is state-action rectangular, these rowwise
    minimizers can be selected independently and assembled into a single
    feasible policy-induced kernel by setting
    $\widetilde Q(\cdot\mid s):=q_s^*$ for every $s\in\cS$. For every $s\neq0$, the policies $\pi_+^\circ$ and
    $\underline\pi_+$ select the same action. Hence they have the same reward and
    nominal transition row at $s$. Because $\widetilde Q(\cdot\mid s)$ attains the
    corresponding robust backup of $h$, the Bellman equation for
    $\pi_+^\circ$ gives
    \[
        r(s,\underline\pi_+(s))
        +\widetilde Q(\cdot\mid s)^\top h
        =g+h(s),
        \qquad s\neq0.
    \]
    At state $0$, the two actions have the same reward, while
    $\pi_+^\circ$ and $\underline\pi_+$ induce the nominal rows $q^+$ and
    $q^-$, respectively. Therefore,
    \begin{align*}
        r(0,\underline\pi_+(0))
        +\widetilde Q(\cdot\mid0)^\top h
        &=r(0,a_2)+\sigma_\delta(q^-,h)\\
        &=r(0,a_1)+\sigma_\delta(q^+,h)-\Delta_0\\
        &=g+h(0)-\Delta_0.
    \end{align*}
    Combining the two cases yields
    \[
        r(s,\underline\pi_+(s))
        +\widetilde Q(\cdot\mid s)^\top h
        =
        g+h(s)-\Delta_0\1\{s=0\},
        \qquad s\in\cS.
    \]

    By Lemma~\ref{lem:stationary-mass}, the induced chain has a unique
    stationary distribution $\widetilde\nu$ satisfying
    $\widetilde\nu(0)\geq\omega_0$. Multiplying the preceding identity by
    $\widetilde\nu$ and summing over states, stationarity cancels the bias
    terms and gives
    $g_{\widetilde Q}^{\underline\pi_+}
    =g-\widetilde\nu(0)\Delta_0$. Since $\widetilde Q$ is feasible,
    \begin{align*}
        g_{\rob}^{\pi_+^\circ}(P_+)
        -g_{\rob}^{\underline\pi_+}(P_+)
        &\geq\widetilde\nu(0)\Delta_0
        \geq4\rho\omega_0\kappa_\rho(h).
    \end{align*}
    The proof for $M_-$ is identical, with the roles of the two actions
    at state $0$ interchanged.
\end{proof}

\begin{repthm}{thm:relaxed-support-regret-lower}
    Fix an even integer $m_\land\geq2$, let
    $\mathfrak m:=m_\land/2-1$, and fix
    $\mathfrak p_\land\in(0,1/8]$ and $\epsilon>2$. For every integer
    $T\geq1/(16\mathfrak p_\land)$ and every
    $0<\delta\leq\mathfrak p_\land^2/\epsilon$, set
    $\rho_T:=\sqrt{\mathfrak p_\land}/(4\sqrt T)$ and let $M_+$ and $M_-$
    be the instances constructed above with this choice of $\rho_T$.
    The minimum positive entry among the nominal transition rows of each
    instance is $\mathfrak p_\land$. Moreover, under every
    $\pi\in\Pi_{\det}$, the corresponding nominal policy-induced kernel
    satisfies Assumption~\ref{ass:2} with
    $(m_\land,p_\land^{\mathrm{hard}})$ and the
uniform reference distribution. Here $p_\land^{\mathrm{hard}}$ is given in Lemma~\ref{lem:relaxed-support-construct}. Then every possibly randomized and history-dependent learning algorithm
    that selects a deterministic stationary policy at the beginning of each
    episode satisfies
    \begin{align*}
        \max_{\xi\in\{+,-\}}
        \E_\xi[\operatorname{Reg}(T)]
        \geq
        \frac{1-1/\sqrt{12}}{4}\,
        \omega_0\kappa_{\rho_T}(h)\sqrt{\mathfrak p_\land T},
    \end{align*}
    where
    \begin{align*}
        \omega_0
        :=
        \left[
            1
            +\frac{4\mathfrak p_\land+\sqrt{\delta/2}}
            {\mathfrak p_\land-\sqrt{\delta/2}}
            +\mathfrak m\bigl(4\mathfrak p_\land+\sqrt{\delta/2}\bigr)
        \right]^{-1},
    \end{align*}
    and
    \begin{align*}
        \kappa_{\rho_T}(h)
        :=
        \inf_{\theta\in[-\rho_T,\rho_T]}
        \kappa_{\mathrm{loc}}(q^\theta,h,\delta).
    \end{align*}
\end{repthm}

\begin{proof}
    The condition $T\geq1/(16\mathfrak p_\land)$ implies
    $\rho_T\leq\mathfrak p_\land$. Hence the positive entries
    $2\mathfrak p_\land\pm\rho_T$ and
    $1-4\mathfrak p_\land$ in the decision rows are all at least
    $\mathfrak p_\land$. The remaining positive entries in the construction
    are $\mathfrak p_\land$, $1-\mathfrak p_\land$, or $1$, so the minimum
    positive nominal entry is exactly $\mathfrak p_\land$.  Moreover, under every deterministic stationary policy, any state can
    reach any other state through state $0$ in at most
    $m_\land=2\mathfrak m+2$ steps. Shorter paths can be padded using a
    self-loop, and every edge along the resulting path has probability at
    least $\mathfrak p_\land$. Therefore,
    $P_{\xi,\pi}^{m_\land}(s'\mid s)\geq
    \mathfrak p_\land^{m_\land}
    =(m_\land+1)\mathfrak p_\land^{m_\land}\psi(s')$ for the uniform
    distribution $\psi$. Lemma~\ref{lem:relaxed-support-construct} gives the sharper coefficient $p_\land^{\mathrm{hard}}$ used in the theorem. Notice also
    that $\sqrt{\delta/2}<\mathfrak p_\land/2$, so $\omega_0$ is well defined.

    Let $\mathbb P_\xi^T$ denote the law under $M_\xi$ of the complete
    length-$T$ interaction history, including the learner's internal
    randomization, selected episode policies and boundaries, and the
    state-action trajectory. The two instances have the same initial
    distribution, rewards, and learner decision rule. Their transition rows
    agree away from state $0$; at state $0$, action $a_1$ compares $q^+$ under
    $M_+$ with $q^-$ under $M_-$, while action $a_2$ compares these rows in
    the reverse order.

    For $x=\rho_T/(2\mathfrak p_\land)\leq1/2$, the inequality
    $\log((1+x)/(1-x))\leq2x/(1-x^2)\leq8x/3$ gives
    \begin{align*}
        D_{\KL}(q^+\|q^-)
        =D_{\KL}(q^-\|q^+)
        =2\rho_T
        \log\frac{1+\rho_T/(2\mathfrak p_\land)}
        {1-\rho_T/(2\mathfrak p_\land)}
        \leq\frac{8\rho_T^2}{3\mathfrak p_\land}.
    \end{align*}
    The learner-generated components contribute no KL divergence because
    their conditional laws are identical in both instances. Thus the chain
    rule for adaptive histories gives
    \begin{align*}
        D_{\KL}(\mathbb P_+^T\|\mathbb P_-^T)
        &=
        \E_+\left[
            \sum_{t=0}^{T-1}
            D_{\KL}\left(
                P_+(\cdot\mid S_t,A_t)
                \middle\|
                P_-(\cdot\mid S_t,A_t)
            \right)
        \right]\\
        &\leq
        \frac{8T\rho_T^2}{3\mathfrak p_\land}
        =\frac16.
    \end{align*}

    Lemma~\ref{row-gap} provides the common policy-gap lower bound
    $\Delta_{\rob}:=
    4\rho_T\omega_0\kappa_{\rho_T}(h)$ in both instances. Because all
    rewards and transition rows agree across actions away from state $0$,
    every deployed deterministic stationary policy is behaviorally
    equivalent to either $\pi_\xi^\circ$ or $\underline\pi_\xi$. Moreover,
    the optimal robust gain is at least that of $\pi_\xi^\circ$. Therefore,
    every episode using the action induced by $\underline\pi_\xi$ contributes
    at least its duration times $\Delta_{\rob}$ to the robust policy regret.

    Define
    \begin{align*}
        W_+(T)
        &:=
        \sum_{k=1}^{K(T)}
        \bar\tau_k(T)\1\{\pi_k(0)=a_1\},\\
        W_-(T)
        &:=
        \sum_{k=1}^{K(T)}
        \bar\tau_k(T)\1\{\pi_k(0)=a_2\}.
    \end{align*}
    These quantities measure how long each type of policy is deployed, not
    how often state $0$ is visited. Since the truncated episode lengths
    partition the $T$ time steps, $W_+(T)+W_-(T)=T$. Let
    $A:=\{W_+(T)\geq W_-(T)\}$. Under $M_+$,
    $\operatorname{Reg}(T)\geq\Delta_{\rob}W_-(T)$, whereas under $M_-$,
    $\operatorname{Reg}(T)\geq\Delta_{\rob}W_+(T)$. Hence
    \begin{align*}
        \E_+[\operatorname{Reg}(T)]
        +\E_-[\operatorname{Reg}(T)]
        \geq
        \frac{T}{2}\Delta_{\rob}
        \left(
            \mathbb P_+^T(A^c)+\mathbb P_-^T(A)
        \right).
    \end{align*}

    Pinsker's inequality now yields
    \begin{align*}
        \mathbb P_+^T(A^c)+\mathbb P_-^T(A)
        &\geq
        1-\operatorname{TV}(\mathbb P_+^T,\mathbb P_-^T)\\
        &\geq
        1-\sqrt{\frac12
        D_{\KL}(\mathbb P_+^T\|\mathbb P_-^T)}
        \geq1-\frac1{\sqrt{12}}.
    \end{align*}
    Consequently,
    \begin{align*}
        \max_{\xi\in\{+,-\}}
        \E_\xi[\operatorname{Reg}(T)]
        &\geq
        \frac12\left(
            \E_+[\operatorname{Reg}(T)]
            +\E_-[\operatorname{Reg}(T)]
        \right)\\
        &\geq
        \frac{T}{4}
        \left(1-\frac1{\sqrt{12}}\right)\Delta_{\rob}
        =
        \frac{1-1/\sqrt{12}}{4}\,
        \omega_0\kappa_{\rho_T}(h)
        \sqrt{\mathfrak p_\land T}.
    \end{align*}
\end{proof}

\begin{lemma}
\label{lem:hard-instance-kappa-lower}
    Consider the hard instances in
    Theorem~\ref{thm:relaxed-support-regret-lower}. Suppose
    $0<\delta\leq\mathfrak p_\land^2/\epsilon$ for some $\epsilon>2$ and
    $T\geq1/(16\mathfrak p_\land)$. Then
    \begin{align*}
        \kappa_{\rho_T}(h)
        \geq
        \frac12
        \sqrt{1-\frac1{\sqrt{2\epsilon}}}
        \left[
            \frac{1}
            {\mathfrak p_\land(1+1/\sqrt{2\epsilon})}
            +\mathfrak m
        \right]
        \geq
        \frac{c_\epsilon}{\mathfrak p_\land},
        \qquad
        c_\epsilon
        :=
        \frac12
        \frac{1-1/\sqrt{2\epsilon}}
        {1+1/\sqrt{2\epsilon}}.
    \end{align*}
\end{lemma}

\begin{proof}
    Fix $\theta\in[-\rho_T,\rho_T]$. The condition
    $T\geq1/(16\mathfrak p_\land)$ implies
    $\rho_T\leq\mathfrak p_\land$. Consequently, the row
    \[
        q^\theta
        =
        (1-4\mathfrak p_\land)e_0
        +(2\mathfrak p_\land+\theta)e_+
        +(2\mathfrak p_\land-\theta)e_-
    \]
    has support $\{0,+,-\}$, with
    $q^\theta(+),q^\theta(-)\geq\mathfrak p_\land$.
    All likelihood ratios and spans below are understood relative to this
    common support.

    Lemma~\ref{lem:constructed-bias} gives
    \[
        h(+)\geq h(0)\geq h(-),
        \qquad
        h(+)-h(-)
        \geq
        \frac{1}{\mathfrak p_\land+\sqrt{\delta/2}}+\mathfrak m>0.
    \]
    We first verify that the KL constraint is active. Every unconstrained
    minimizer of the expectation of $h$ assigns zero probability to state
    $+$. By data processing on the partition $\{+\},\{0,-\}$, every such
    distribution $p$ satisfies
    \[
        D_{\KL}(p\|q^\theta)
        \geq
        -\log\bigl(1-q^\theta(+)\bigr)
        \geq q^\theta(+)
        \geq\mathfrak p_\land
        >\delta.
    \]
    Thus no unconstrained minimizer is feasible. Since $q^\theta$ is strictly
    feasible, the constrained optimizer has a finite positive dual multiplier
    $\lambda_\theta^*$.

    Let $q_\theta^*$ be the adversarial optimizer and define
    $\ell_\theta^*(x):=q_\theta^*(x)/q^\theta(x)$. Feasibility and Pinsker's
    inequality give
    \[
        \ell_\theta^*(+)
        \geq
        1-\frac{\sqrt{\delta/2}}{q^\theta(+)}
        \geq
        1-\frac{\sqrt{\delta/2}}
        {2\mathfrak p_\land-\rho_T}
        \geq
        1-\frac1{\sqrt{2\epsilon}}.
    \]
    The exponential tilt assigns larger likelihood ratios to states with
    smaller bias. Hence
    $\ell_\theta^*(-)\geq\ell_\theta^*(0)\geq\ell_\theta^*(+)$.
    Moreover, because
    $\sum_xq^\theta(x)\ell_\theta^*(x)=1$, we have
    $\ell_\theta^*(+)\leq1\leq\ell_\theta^*(-)$, and
    \[
        \log\frac{\ell_\theta^*(-)}{\ell_\theta^*(+)}
        =
        \frac{h(+)-h(-)}{\lambda_\theta^*}.
    \]
    Using
    $(u-v)/(\log u-\log v)\geq\sqrt{uv}$ for $u>v>0$, we obtain
    \begin{align*}
        \kappa_{\mathrm{loc}}(q^\theta,h,\delta)
        &=
        \frac{h(+)-h(-)}{2}
        \frac{\ell_\theta^*(-)-\ell_\theta^*(+)}
        {\log\ell_\theta^*(-)-\log\ell_\theta^*(+)} \\
        &\geq
        \frac{h(+)-h(-)}{2}
        \sqrt{\ell_\theta^*(-)\ell_\theta^*(+)}
        \geq
        \frac{h(+)-h(-)}{2}\sqrt{\ell_\theta^*(+)}.
    \end{align*}
    Combining the preceding bounds yields
    \begin{align*}
        \kappa_{\mathrm{loc}}(q^\theta,h,\delta)
        &\geq
        \frac12
        \sqrt{1-\frac{\sqrt{\delta/2}}
        {2\mathfrak p_\land-\rho_T}}
        \left(
            \frac{1}{\mathfrak p_\land+\sqrt{\delta/2}}
            +\mathfrak m
        \right) \\
        &\geq
        \frac12
        \sqrt{1-\frac1{\sqrt{2\epsilon}}}
        \left[
            \frac{1}
            {\mathfrak p_\land(1+1/\sqrt{2\epsilon})}
            +\mathfrak m
        \right].
    \end{align*}
    This bound is uniform over $\theta\in[-\rho_T,\rho_T]$, so taking the
    infimum proves the claim.
\end{proof}

\end{document}